%% file: main.tex
\documentclass{article} % For LaTeX2e
\usepackage{iclr2027_conference,times}

\input{math_commands.tex}

\usepackage{adjustbox}
\usepackage{hyperref}
\usepackage{url}
\usepackage{graphicx}
\usepackage{comment}
\usepackage{booktabs}
\usepackage{soul}
\usepackage{wrapfig}
\usepackage{subcaption}
\usepackage{caption}
\usepackage{multirow}
\usepackage{xcolor}
\usepackage[table]{xcolor}
\definecolor{StateColor}{RGB}{0,114,178}      % blue
\definecolor{ContinuousColor}{RGB}{230,85,13} % orange
\definecolor{DynamicColor}{RGB}{0,158,115}    % green

\newcommand{\Sw}{\textcolor{StateColor}{\textbf{S}}}
\newcommand{\Cw}{\textcolor{ContinuousColor}{\textbf{C}}}
\newcommand{\Dw}{\textcolor{DynamicColor}{\textbf{D}}}

\newif\ifhighlightchanges
\highlightchangesfalse
\definecolor{revcolor}{RGB}{0,72,186}
\ifhighlightchanges
  \newcommand{\rev}[1]{{\color{revcolor}#1}}
  \newenvironment{revblock}{\color{revcolor}}{}
  
  \newcommand{\revnote}[1]{{\color{revcolor}[#1]}}
\else
  \newcommand{\rev}[1]{#1}
  \newenvironment{revblock}{}{}
  
  \newcommand{\revnote}[1]{}
\fi

\title{Characterizing the Geometric \\and Temporal Organization of Emotion \\in Neural Representation Spaces}

\author{
Agampreet Saini$^{1}$,
Bayan Abusalameh$^{2}$,
Rahul Kumar Singh$^{1}$,
Erik Cambria$^{3}$ \\
$^{1}$UPES, Dehradun, India 
$^{2}$National University of Singapore \\
$^{3}$Nanyang Technological University,
$^{2,3}$Singapore \\
\texttt{agampreet@sentic.net},
\texttt{e1320766@u.nus.edu}, 
\texttt{rk.singh@ddn.upes.ac.in} \\
\texttt{cambria@ntu.edu.sg}
}

\iclrfinalcopy
\usepackage{fancyhdr}
\begin{document}

\maketitle

\begin{abstract}
\rev{Emotion is encoded in the internal representations of language models, yet how it is organized and what shapes its structure remain poorly understood. We investigate whether different views of emotion give rise to distinct representational geometries and how these structures evolve through conversation. We train BERT, DistilBERT, MiniLM, and RoBERTa under three complementary objectives: discrete categories (State), continuous affective dimensions (Continuous), and conversational context (Dynamic), evaluating them across five datasets against pretrained and non-affective baselines. We find that emotional information is broadly accessible through linear decoding, with tuned nonlinear probes yielding only a marginal average gain of 0.006 macro-F1. However, accessibility does not imply uniform geometry. Training compresses pretrained representations (intrinsic dimensionality 18.6) to varying degrees: State (6.4), Dynamic (8.1), and Continuous (11.2), with Continuous consistently retaining higher dimensionality than State. Non-affective dialogue-act supervision produces comparable compactness, suggesting that compression is not emotion-specific, while emotional content remains distinguishable (0.345 versus 0.220 macro-F1 at similar dimensionality). Finally, conversational representations exhibit reproducible temporal drift, but this organization is more closely associated with dialogue position than emotional change. Together, these findings show how representation objectives shape the geometry of learned representations while distinguishing general structural properties from the emotional information they encode.}
\end{abstract}

\section{Introduction}

\begin{figure}[t]
    \centering
    \includegraphics[width=\linewidth]{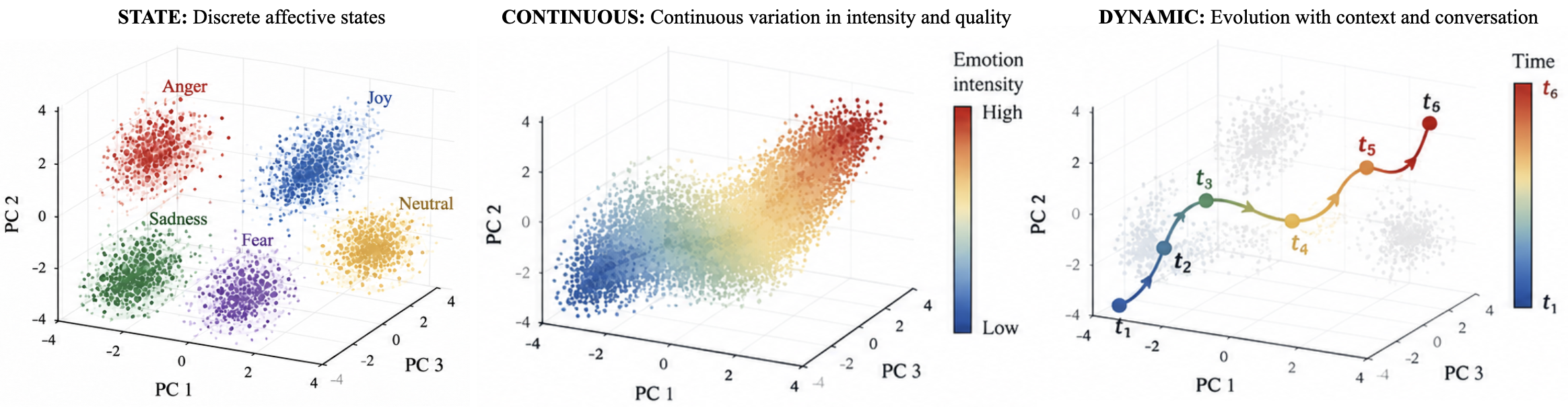}
    \caption{\textbf{Three complementary views of emotion in representation space.} The figure illustrates discrete states, continuous variation, and context-dependent trajectories in a 3D latent space.}
    \label{fig:representations}
\end{figure}

Emotion can be modeled as discrete affective states~\citep{ekman1992argument, demszky-etal-2020-goemotions}, represented through continuous variation in intensity and quality~\citep{russell1980circumplex, buechel2017emobank, cowen2017self}, or understood as evolving with contextual and conversational dynamics~\citep{poria-etal-2019-meld, barrett2017theory} as illustrated in Figure~\ref{fig:representations}. Understanding how these properties are organized within language model representations is therefore central to determining what those representations encode about emotion and how that information is structured~\citep{zhang2025decodingemotiondeepsystematic, sofroniew2026emotion}.
However, current evaluation methods focus on downstream performance, including emotion recognition, conversational modeling, and benchmark prediction~\citep{fu2025laercsimprovingllmbasedemotion, sabour2024emobench}. Such evaluations establish what emotional concepts can be recovered from a representation, but they provide limited insight into how that information is organized within the underlying latent space. This distinction is important because representations with similar task performance may encode emotional concepts through fundamentally different geometric and temporal structures.
Recent work on representation geometry has shown that concepts can be recovered along linear directions~\citep{3692070.3693675}, organized into structured and hierarchical subspaces~\citep{park2025geometry}, and expressed through manifolds whose separability changes across model depth~\citep{cohen2020separability, mamou2020emergenceseparablemanifoldsdeep}. Intrinsic dimensionality has likewise been shown to vary systematically across layers and representations~\citep{3666122.3668352, cheng2025emergence}. 

In parallel, affective representation studies have identified low dimensional and steerable emotional subspaces~\citep{reichman2026emotions, sun2026valence, saini-etal-2026-learning, zhang2024senticvec}, supporting broader accounts of emotion as a continuous and structured space rather than a collection of isolated categories~\citep{russell1980circumplex, susanto2020hourglass}.
Despite these advances, the two perspectives remain largely disconnected. Geometric studies rarely examine emotional representations specifically, while affective studies often focus on individual geometric properties, leaving unclear how accessible, compact, structured, and temporally organized emotional concepts are  across representation objectives and encoder architectures. Further, the extent to which such structure is genuinely linear remains contested~\citep{engels2025not}, and existing work provides limited characterization of how emotional representations evolve across conversational time~\citep{fumero2026navigating}.
\rev{We address these gaps with a controlled comparison: the same encoders are trained under State, Continuous, and Dynamic objectives and analyzed with the same measures of information accessibility, latent geometry, and temporal organization~\citep{huh2024platonicrepresentationhypothesis}. Every finding is tested against a pretrained-encoder baseline, non-affective controls~\citep{hewitt2019designing}, and confidence intervals. Our analyses show that emotional information is largely linearly accessible; that training induces compact geometries whose dimensionality is set by the form of supervision rather than by emotion per se; that emotional content within these spaces is target-specific; and that the temporal regularity of conversational trajectories reflects discourse position rather than affective dynamics, with no evidence for a universal directional transition mechanism~\citep{chun2026emergentmanifoldseparabilityreasoning}.} 

\rev{Our contributions are as follows: (1) A controlled comparison of State, Continuous, and Dynamic training objectives across four Transformer encoders and five affective datasets, evaluated against a pretrained-encoder baseline, non-affective probing controls, and a matched model trained on a non-affective objective. (2) Evidence that the resulting geometry is induced rather than inherited: training compresses the pretrained encoder by an objective-dependent amount, with a consistent ordering across encoders that persists when all objectives are trained on the same data. (3) A separation of geometry from content: compactness is shared with a non-affective objective and with dimensional labels trained as discrete classes, and linear accessibility holds for affective and non-affective labels alike, whereas emotional content is target-specific. (4) A falsification test for affective readings of conversational trajectories, showing that the observed drift tracks discourse position independently of emotion.} The remainder of the paper covers: Section \ref{sec:literature} reviews prior work on representation geometry and affective representation learning. Section \ref{sec:methodology-main} describes the representation objectives, datasets, experimental tasks, and evaluation metrics. Section \ref{sec:res} presents the empirical results across information accessibility, geometric structure, state and process organization, and temporal dynamics. Section \ref{sec:conclusion} concludes with the implications and limitations of the findings.

\section{Related Work}
\label{sec:literature}
Recent studies of neural representations increasingly examine hidden spaces through properties such as dimensionality, local geometry, and organization across layers. Intrinsic dimensionality varies non-monotonically with depth and can peak in early to middle layers~\citep{viswanathan2026intrinsicdimensionpromptsinternal, ruppik2026less}, while intermediate representations can retain more usable structure than final layers~\citep{skean2024does}. 

This structure is also shaped by how representations are learned: next-token optimization can induce semantic organization~\citep{zhao2025geometry}, while analyses of representation manifolds suggest that their geometry has identifiable origins rather than arising solely from projection artifacts~\citep{modell2025origins}. Such work builds on classical manifold learning, where geodesic distances recover nonlinear low-dimensional structure~\citep{tenenbaum2000global}, providing a basis for examining neural spaces beyond downstream performance.
This perspective has more recently been extended to emotion. Emotional concepts exhibit a defined internal geometry that changes with model scale and depth~\citep{zhang2025decodingemotiondeepsystematic}, while emotion categories display hierarchical rather than purely flat organization~\citep{okawa2025emergence}. Other work suggests that emotion concepts participate functionally in model computation~\citep{sofroniew2026emotion}, with causal analyses tracing emotion inference to identifiable internal mechanisms~\citep{tak2025mechanistic, 11498402}. These findings align with broader evidence that high-level model behavior can be mediated by individual directions in representation space~\citep{arditi2024refusal}. Prediction-trained language models have also been shown to recover aspects of human-like conceptual organization~\citep{xu2025revealing}, while surveys of affective language modeling identify rigid categorical treatment of emotion as an important limitation~\citep{plaza2024emotion}. 

\rev{Among closely related studies, \citet{reichman2026emotions} characterize a low-dimensional, steerable emotional manifold in LLM hidden states \citet{choi2026latentstructureaffectiverepresentations} report emotion representations aligned with valence and arousal that are nonlinear but well approximated linearly \citet{maheswaran2026unified} show that emotion directions transfer across datasets and \citet{yamauchi2026mapping} impose a circumplex geometry through hyperspherical contrastive learning and report a trade-off between psychologically grounded geometry and performance. These studies characterize or construct geometry within a single modeling choice instead we compare training objectives derived from different views of emotion against a shared pretrained baseline and non-affective controls.}
Despite this progress, these lines of work remain fragmented across individual geometric or functional properties. Limited attention has been given to how emotional structure varies across representation objectives and encoder architectures, or to how it is organized over conversational time. Our work brings these perspectives together by jointly examining information accessibility, geometric structure, state and process organization, and temporal dynamics across multiple representation objectives and encoder backbones~\citep{10.1016/j.eswa.2025.126924}. We therefore characterize not only whether \rev{emotional concepts are present, but how they are organized and evolve} within the latent space.

\section{Methodology}
\label{sec:methodology-main}
\begin{figure*}[t]
    \centering
    \includegraphics[width=0.98\textwidth, trim=18 315 19 148, clip]{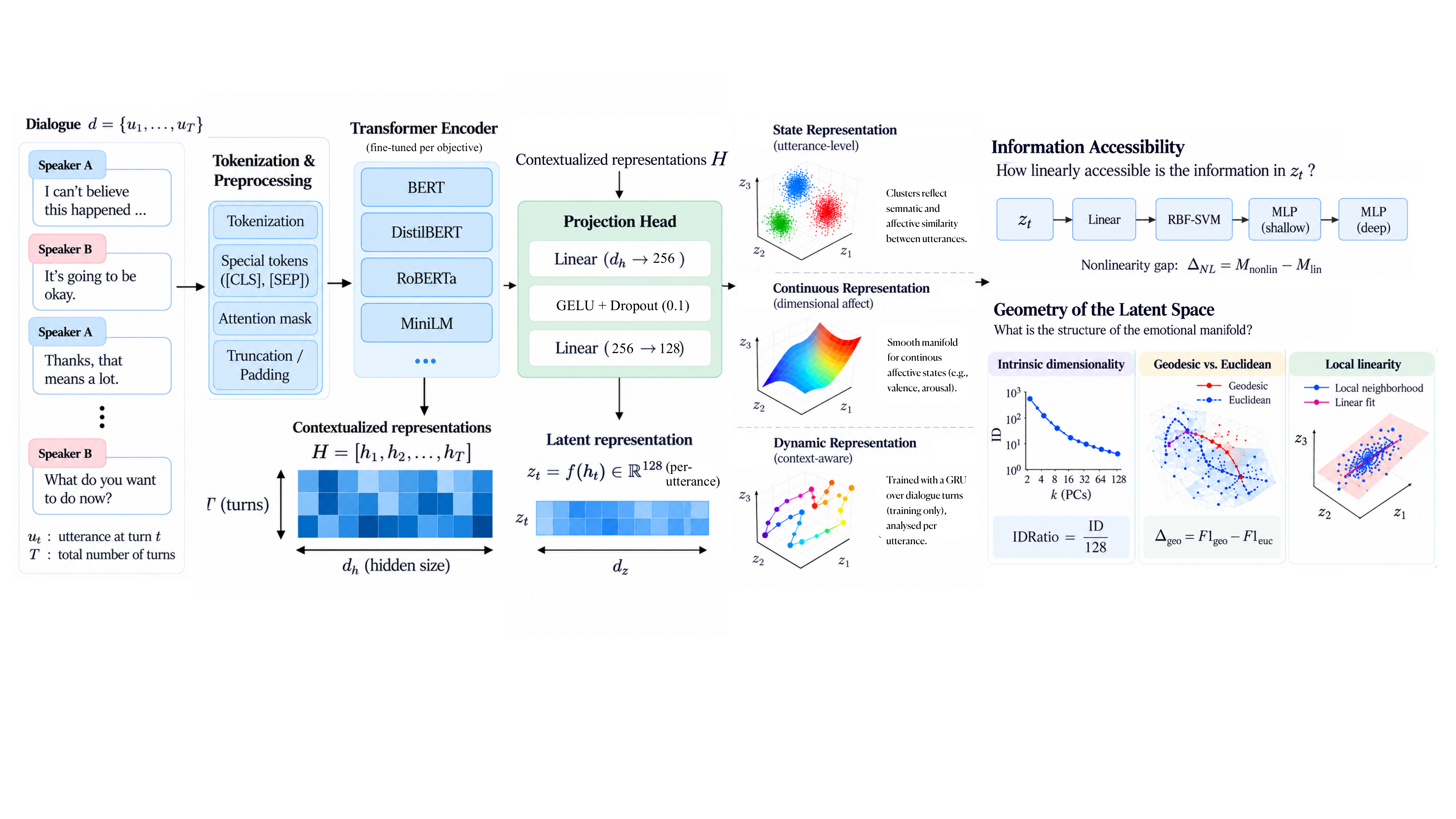}
    \caption{\textbf{Overview of the \rev{experimental setup}.} Dialogue utterances are tokenized and encoded using four \rev{pretrained transformer backbones (fine-tuned separately for each objective)}, then projected \rev{by objective-specific heads into 128-dimensional latent spaces} to construct State, Continuous, and Dynamic representations. These representations are evaluated for information accessibility, latent geometry, and conversational organization.}
    \label{fig:methodology}
\end{figure*}

We study emotion representations through a controlled comparison of three representation objectives across four \rev{pretrained transformer encoders, each fine-tuned separately for every objective}. The analysis separates four questions: what affective information is accessible, how it is geometrically organized, whether it exhibits state or process structure, and whether it evolves systematically over conversational time. All representations are mapped to a common 128-dimensional space, enabling direct comparison of task performance and geometric properties. 
\rev{This experimental setup} is illustrated in Figure~\ref{fig:methodology}, providing a common basis for comparing how different representation objectives organize affective information.

\subsection{Representation Construction}

Let $u_i$ denote an utterance and $E_{\theta}$ a \rev{pretrained Transformer encoder. Each objective fine-tunes its own copy of $E_{\theta}$: the encoder is frozen for the first two epochs and trained jointly with the heads for the remaining four (Appendix~\ref{app:rep-details}).} We first obtain its contextual representation
\begin{equation}
h_i = E_{\theta}(u_i),
\qquad
h_i \in \mathbb{R}^{D},
\label{eq:encoder}
\end{equation}
and project it into a common latent space,
\begin{equation}
z_i = P_{\phi}(h_i),
\qquad
z_i \in \mathbb{R}^{128}.
\label{eq:latent}
\end{equation}
All geometric analyses are performed in the projected space $z_i$, unless otherwise stated. 

\rev{To separate geometry inherited from pretraining from geometry induced by each objective, we apply the same measurements to the encoder representation $h_i$ before fine-tuning (pretrained, with [CLS] and mean pooling) and after fine-tuning, and to two width-matched 128-dimensional baselines built from the pretrained $h_i$: its top 128 principal components and the output of the projection architecture with random, untrained weights.}
\begin{wraptable}{6}{0.45\columnwidth}
\centering
\tiny
\setlength{\tabcolsep}{2pt}
\renewcommand{\arraystretch}{0.88}
\setlength{\abovecaptionskip}{1pt}
\setlength{\belowcaptionskip}{2pt}
\setlength{\intextsep}{3pt}
\caption{\rev{\textbf{Training data and supervision for each objective.} Other objective--dataset pairs use frozen latents and a linear probe.}}
\label{tab:objectives}
\begin{tabular}{@{}p{0.17\linewidth}p{0.23\linewidth}p{0.52\linewidth}@{}}
\toprule
Objective & Training data & Labels and loss \\
\midrule
State & GoEmotions & 28 labels; binary cross-entropy \\
Continuous & EmoBank & Valence, arousal, dominance; MSE \\
Dynamic & MELD dialogues & 7 labels; GRU with cross-entropy \\
\bottomrule
\end{tabular}
\end{wraptable}

We construct three representations that impose different assumptions about affect. The \emph{State} representation models emotion as a discrete property of the current utterance,
\begin{equation}
z_i^{S}=f_S(h_i).
\label{eq:state}
\end{equation}
The \emph{Continuous} representation instead organizes affect along continuous dimensions,
\begin{equation}
z_i^{C}=f_C(h_i),
\qquad
a_i \approx g_C(z_i^{C}),
\label{eq:continuous}
\end{equation}
where $a_i$ denotes the available dimensional affective targets. This formulation follows Russell's circumplex model~\citep{russell1980circumplex, cowen2021semantic, cowen2017self} and prior work on dimensional affective representations~\citep{sun2026valence}. \begin{revblock}Finally, the \emph{Dynamic} representation is trained with dialogue context: projected utterance vectors are passed through a single-layer unidirectional GRU, and the emotion of turn $t$ is predicted from the GRU state,
\begin{equation}
z_t^{D}=f_D(h_t),
\qquad
\hat{y}_t = g_D\!\left(\mathrm{GRU}\!\left(z_1^{D},\ldots,z_t^{D}\right)\right).
\label{eq:dynamic}
\end{equation}
The GRU is used only during training. The latent analyzed throughout the paper is the per-utterance projection $z_t^{D}$, whose parameters are shaped by the contextual objective, no recurrence is applied at analysis time.\end{revblock}
This follows contextual emotion modeling in dialogue systems~\citep{ghosal2020cosmic, fu2025laercsimprovingllmbasedemotion, 10.1016/j.neucom.2024.127370}. 
The three objectives therefore provide controlled \rev{categorical, dimensional, and context-trained} views of affect. \rev{Table~\ref{tab:objectives} lists the data and labels used to train each objective, every other objective dataset combination is a transfer evaluation, in which the trained model is frozen and a linear probe is fit on the target dataset's own labels.} We evaluate these objectives on GoEmotions, MELD, DailyDialog, IEMOCAP, and EmoBank using BERT, DistilBERT, MiniLM, and RoBERTa. Dialogue identity and turn order are retained for conversational analyses, while splits are performed at the dialogue level where applicable. 
\rev{IEMOCAP has no official training split; in the main experiments it is evaluated with stratified 5-fold cross-validation (Appendix~\ref{app:representation_task}).} Primary BERT experiments are evaluated across three random seeds, while all cross-backbone comparisons use seed 42 for a controlled like-for-like comparison. \rev{Each table and figure caption states which of the two applies.}

\subsection{Information Accessibility}

We assess the computational affordances of each representation across complementary tasks: classification (macro-F1), dimensional affect prediction ($R^2$), next-turn forecasting (macro-F1), \rev{editing (steerability), and ambiguity (entropy on ambiguous instances). Editing is motivated by evidence that high-level attributes can be mediated by directions in activation space~\citep{arditi2024refusal, 3692070.3693675}; steerability measures how early along the straight path from a latent to a target-class centroid a frozen linear probe first predicts the target (Appendix~\ref{app:representation_task}).}
To separate absent information from information that is difficult to decode, we evaluate a probe ladder comprising a linear probe, RBF-SVM, shallow MLP, and deep MLP. \rev{Because an untuned kernel probe can understate nonlinear accessibility, the RBF-SVM ($C$, $\gamma$) and the linear probe ($C$) are also tuned by 3-fold inner cross-validation (Appendix~\ref{app:rep-details}).} For task score $M$, we define the nonlinearity gap as:
\begin{equation}
\Delta_{\mathrm{NL}}
=
M_{\mathrm{nonlin}}-M_{\mathrm{lin}},
\label{eq:nonlinearity}
\end{equation}
where $M_{\mathrm{nonlin}}$ is the strongest nonlinear probe score. A near-zero gap indicates that linear decoding captures most accessible information, whereas a positive gap indicates additional nonlinear accessibility~\citep{3692070.3693675, engels2025not}. 
\begin{wrapfigure}{r}{0.30\columnwidth}
    \centering
    \includegraphics[width=0.30\columnwidth]{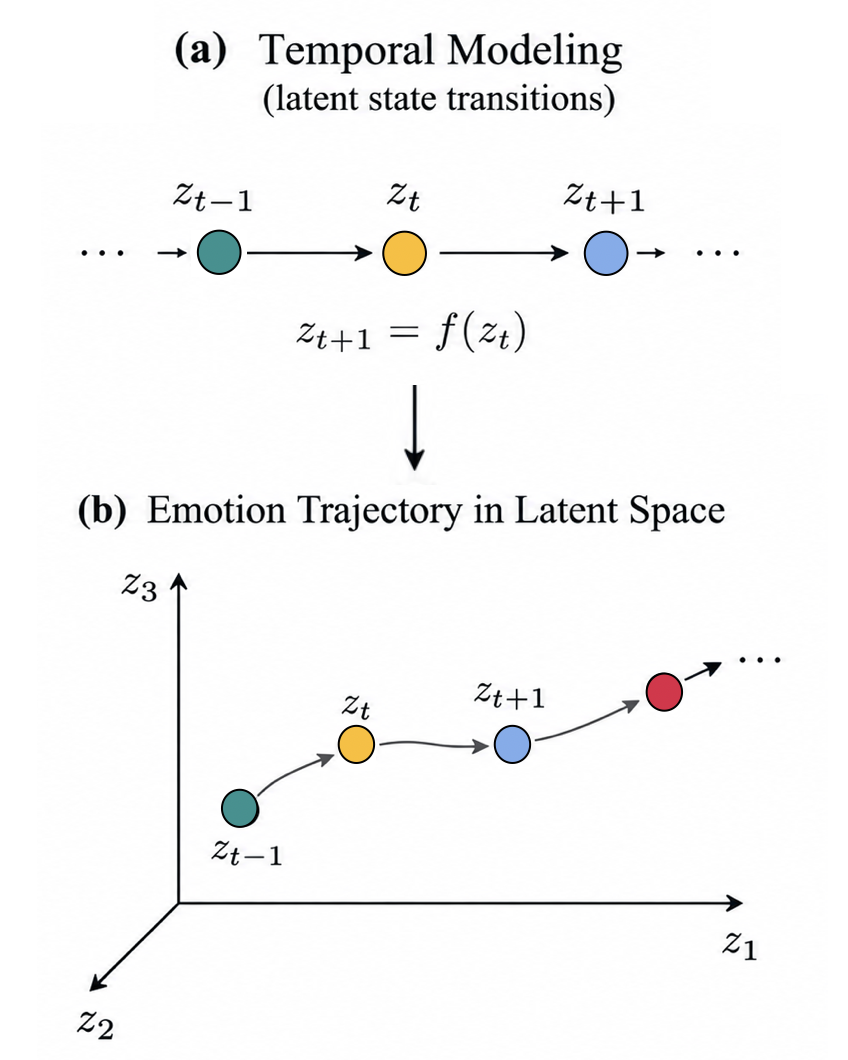}
    \caption{Successive latent states and their resulting conversational trajectories.}
    \label{fig:geometry_temporal}
\end{wrapfigure}
\rev{To test whether these properties are specific to emotion, we repeat every probe on the same rows with non-affective targets: dialogue act (DailyDialog), speaker (MELD main characters; IEMOCAP speaker gender), a control task that gives each unique utterance a random label drawn from the emotion distribution~\citep{hewitt2019designing}, and permuted labels; selectivity is the macro-F1 of a probe on emotion minus the macro-F1 of the same probe on the control task, computed on the same test utterances, with a paired bootstrap interval. We also train the State architecture on DailyDialog dialogue acts and, separately, on DailyDialog emotions (the same 43{,}390 utterances). Finally, to separate each objective from its training corpus, we train all three objectives, and the State architecture on discretized valence--arousal labels, on the same IEMOCAP utterances (Appendix~\ref{app:rebuttal_samedata}).}

\subsection{Geometry and Temporal Structure}
\label{sec:geometry_temporal}
We characterize the latent spaces independently of probe complexity, first measuring their intrinsic geometry and then, for conversational data, their organization over time.
For conversational data, Figure~\ref{fig:geometry_temporal} illustrates this temporal view through latent-state transitions and emotion trajectories in the latent space.
\rev{Intrinsic dimensionality (ID) is estimated with the TwoNN estimator \mbox{\citep{facco2017estimating}} after removing duplicate vectors (Appendix~\ref{app:rep-details}) and} normalized by the ambient dimensionality of the corresponding representation:
\begin{equation}
\mathrm{IDRatio} = \frac{\mathrm{ID}}{D},
\end{equation}

where \rev{$D$ is the encoder width for $h$ (768, or 384 for MiniLM)} and $D=128$ for the projected representation $z$.
We further compare Euclidean and \rev{geodesic $k$NN classification with the same number of voting neighbors ($k=15$), where geodesic distances are shortest paths on a 10-nearest-neighbor graph of the training points,} with
\begin{equation}
\Delta_{\mathrm{geo}}
=
F1_{\mathrm{geo}}-F1_{\mathrm{euc}},
\label{eq:geodesic}
\end{equation}

measuring whether manifold-aware neighborhoods recover structure missed by Euclidean distance~\citep{tenenbaum2000global, modell2025origins}. Local linearity provides a complementary measure of neighborhood structure~\citep{cohen2020separability, mamou2020emergenceseparablemanifoldsdeep, chun2026emergentmanifoldseparabilityreasoning}. We also retain the leading principal components for $k\in\{2,4,8,16,32,64,128\}$ and track intrinsic dimensionality, task performance, and explained variance to assess how rapidly useful structure saturates.
For conversational data, we treat each dialogue as an ordered latent trajectory~\citep{fumero2026navigating}. For consecutive states, the displacement is: 
\begin{equation}
\Delta z_t=z_{t+1}-z_t.
\label{eq:temporal_displacement}
\end{equation}

We evaluate chronological direction using a forward-versus-backward probe and a within-dialogue shuffled null that preserves utterances and dialogue identity while removing temporal order. Directional coherence measures the alignment of successive displacements,
\begin{equation}
C_{\mathrm{dir}}
=
\frac{1}{T-2}
\sum_{t=1}^{T-2}
\cos\!\left(\Delta z_t,\Delta z_{t+1}\right),
\label{eq:directional_coherence}
\end{equation}
while latent drift measures displacement as a function of intervening turns,
\begin{equation}
D(\delta)
=
\mathbb{E}_{t}
\left[
\left\|z_{t+\delta}-z_t\right\|_2
\right].
\label{eq:latent_drift}
\end{equation}
Because consecutive displacements share $z_{t+1}$, directional coherence can have a negative expectation under the shuffled null. We therefore interpret it relative to this matched null rather than against zero.
To separate temporal structure from general dialogue similarity, we compare adjacent pairs with non-adjacent pairs from the same dialogue and with cross-dialogue pairs. The non-adjacent condition controls for dialogue, speaker, and broader context while removing immediate adjacency. Forward and backward displacement probes test directional asymmetry, while antecedent--emotion analysis measures the predictive gain from the preceding emotional state relative to a matched control~\citep{cowen2017self}. \rev{To test whether trajectory structure is affective, we relate held-out projections on the forward-versus-backward probe's weight vector to turn position, emotion, and dialogue act (Section~\ref{sec:temporal_geometry}).} Together, these analyses characterize latent geometry, temporal organization, and directed emotion transitions. \rev{Unless stated otherwise, intervals are 95\% bootstrap intervals (1{,}000 resamples, by dialogue for MELD, DailyDialog, and IEMOCAP; paired for differences).}

\subsection{Representation-Level Indices}
We complement task-specific scores with representation-level indices that capture properties not exposed by any single downstream task. The Information Preservation Index (IPI) quantifies how much affective information remains linearly accessible across the evaluated affective facets, the Representation Agreement Score (RAS) measures agreement between representation views on the same instances, and the Task Affordance Score (TAS) normalizes performance within each task to compare the relative computational strengths of the representations. The State--Dynamics Index (SDI) further characterizes whether emotion-specific information is more strongly recoverable from the current State representation or the Dynamic representation. Full definitions and derivations of all representation-level indices are provided in Appendix~\ref{app:derivations}. All indices are computed independently for BERT, DistilBERT, MiniLM, and RoBERTa using the same preprocessing, splits, latent dimensionality, and evaluation procedures, enabling representation-level comparisons without changing the experimental conditions across architectures.

\section{Experiments and Results}
\label{sec:res}
We evaluate the three representation objectives from complementary perspectives, moving from downstream task affordances to information accessibility, latent geometry, and temporal organization. \rev{In brief, the three views of emotion leave distinct signatures. The categorical objective yields the most compressed space (mean latent ID 6.4, down from 18.6 in the pretrained encoder). The dimensional objective retains more graded structure (ID 11.2, above State in all 16 encoder--dataset settings) and gives the best VAD regression and held-out IEMOCAP classification in all four encoders, although with the training data held fixed these advantages disappear while its higher ID remains (Section~\ref{sec:geometry}). The contextual objective adds no affect-specific temporal structure: the dialogue regularity we observe is a discourse-position signal shared by all three objectives.}

\subsection{Task Affordances and Information Accessibility}
\label{sec:task_affordances}

\begin{figure}[t]
    \centering
    \includegraphics[width=0.90\textwidth]{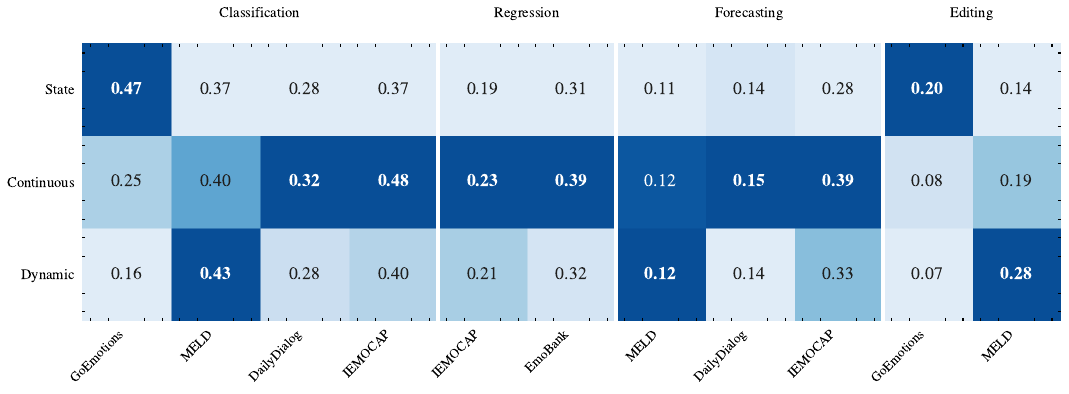}
    \caption{\rev{\textbf{Representation--task matrix (BERT, mean over three seeds).} Primary score for each task and dataset: macro-F1 for classification and forecasting, $R^2$ for regression, and steerability for editing. Color is normalized within each column because tasks use different metrics; bold marks the best representation.}}
    \label{fig:representation_task}
\end{figure}

\begin{figure}[t]
    \centering
    \includegraphics[width=0.90\textwidth]{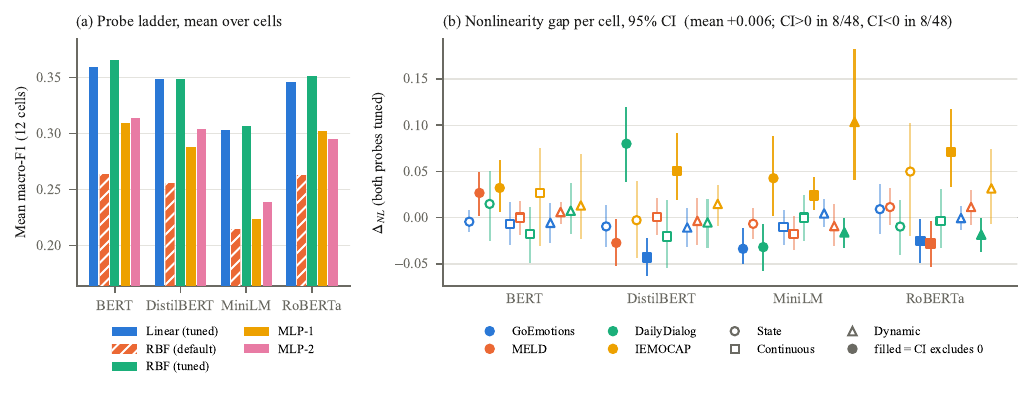}
    \caption{\rev{\textbf{Probe complexity and information accessibility (seed 42).} (a) Mean macro-F1 over the 12 representation--dataset settings of each encoder for the tuned linear probe, the default and tuned RBF-SVM, and the shallow and deep MLPs. (b) Nonlinearity gap per setting with both probes tuned, with 95\% paired bootstrap intervals; filled markers exclude zero.}}
    \label{fig:probe_ladder}
\end{figure}

We first examine whether the three representation objectives support the same downstream computations. Figure~\ref{fig:representation_task} shows a clear task- and dataset-dependent pattern rather than a universal winner. State is strongest for GoEmotions classification ($0.4693$ macro-F1) and editing (\rev{steerability $0.1979$}). Continuous is strongest for classification on DailyDialog and IEMOCAP, both regression tasks, and forecasting on DailyDialog and IEMOCAP. Dynamic is strongest for classification ($0.4261$), forecasting ($0.1242$), and editing (\rev{$0.2778$}) on MELD. \rev{Not all of these winners are statistically separable (Section~\ref{sec:cross_backbone}).} The winning representation therefore depends on the task and dataset rather than following a single performance hierarchy. Detailed performance values for all representation--task pairs are reported in Appendix~\ref{app:ras_tas}.
We next ask whether the information exposed by these representations requires nonlinear decoding. \rev{With fixed probe hyperparameters (Appendix~\ref{app:nonlinearity}),} the mean nonlinearity gap is $-0.0200$ for BERT, $-0.0192$ for DistilBERT, $-0.0270$ for MiniLM, and $-0.0204$ for RoBERTa\rev{, but the untuned RBF-SVM is the weakest probe. Tuning it (Figure~\ref{fig:probe_ladder}) raises its macro-F1 by $0.094$ on average and makes it the strongest nonlinear probe in 41 of 48 settings, yet it exceeds the equally tuned linear probe by only $0.004$. With both probes tuned, the mean gap is $+0.006$ (BERT $+0.008$, DistilBERT $+0.002$, MiniLM $+0.004$, RoBERTa $+0.008$); its 95\% interval includes zero in 32 of 48 settings, lies above zero in 8, six of them on IEMOCAP (largest $+0.103$, MiniLM Dynamic), and below zero in 8. Emotional information is therefore linearly accessible on average, with a modest nonlinear advantage concentrated on IEMOCAP. The same near-zero gap holds for non-affective targets (Section~\ref{sec:geometry}), so linear accessibility is a property of these spaces rather than of emotion specifically.}

\subsection{Low-Dimensional and Structured Geometry}
\label{sec:geometry}

Linear accessibility does not imply geometrically trivial representations. We therefore characterize the latent spaces independently of probe performance. Although all representations occupy a 128-dimensional ambient space, their intrinsic dimensionality remains substantially lower across encoder backbones, with mean ID values of 9.69 for BERT, 9.39 for DistilBERT, 6.19 for MiniLM, and 8.75 for RoBERTa \rev{(Table~\ref{tab:cross_backbone})}. The largest observed ID is 15.76, only 12.3\% of the ambient dimensionality. \rev{The ordering is consistent: Continuous has a higher ID than State in all 16 encoder--dataset settings with non-overlapping 95\% intervals, and State has the lowest ID in 14 of 16 (e.g., BERT on GoEmotions: State 7.15 [6.90, 7.39], Continuous 15.76 [15.08, 16.14]; Appendix~\ref{app:rebuttal_ci}).}

\rev{\textbf{Inherited or induced?} We measure the same utterances in the pretrained encoder and in width-matched baselines (Table~\ref{tab:inherited}, Appendix~\ref{app:rebuttal_inherited}). The pretrained encoder has a mean ID of 18.6 (19.0 with mean pooling), and the projection architecture with random weights leaves it at 17.4, so the projector alone does not produce compactness. Training compresses the space by an objective-dependent amount, to 6.4 (State), 8.1 (Dynamic), and 11.2 (Continuous) in the latent space and to 10.0, 15.2, and 14.9 in the fine-tuned encoder. Because the pretrained space is identical for all objectives, the ordering cannot be inherited; Continuous exceeds State in all 20 encoder--dataset settings in both spaces. IEMOCAP is the exception: its pretrained space is already low-dimensional (7.5) and changes little. Training can also discard transferable information: on held-out IEMOCAP, BERT's pretrained [CLS] decodes emotion better (0.453 macro-F1) than any fine-tuned latent (0.317--0.412).}

\rev{\textbf{Is the geometry specific to emotion?} ID does not depend on probe labels, so we compare it across training objectives (Table~\ref{tab:controls}, Appendix~\ref{app:rebuttal_controls}). A State-architecture model trained on non-affective dialogue acts has ID 6.6--9.9, close to the emotion classifiers (5.2--8.6) and below Continuous (8.1--15.8): compactness reflects categorical supervision rather than emotion per se. Emotional content, by contrast, is target-specific: on the same DailyDialog utterances and at similar ID (8.09 vs.\ 7.53), the emotion-trained model decodes emotion far better than the act-trained model (0.345 vs.\ 0.220 macro-F1), and emotion exceeds the control task in all 48 settings (mean selectivity $+0.207$; every interval above zero). The nonlinearity gap is near zero for every target (emotion $-0.022$, dialogue act $+0.001$, speaker $+0.021$, control task $+0.002$, fixed probes).}
\begin{table}[t]
\centering
\scriptsize
\caption{\rev{\textbf{Cross-backbone accessibility and geometry statistics (seed 42).} $\Delta_{\mathrm{NL}}$ (fixed), $\max|\Delta_{\mathrm{NL}}|$, and the near-zero fraction use the fixed-hyperparameter probes of Appendix~\ref{app:nonlinearity}. $\Delta_{\mathrm{NL}}$ (tuned) tunes the RBF-SVM and the linear probe by inner cross-validation; CI$>$0\,/\,CI$<$0 count the settings (of 12) whose 95\% paired interval for the tuned gap excludes zero. Mean ID is averaged over three objectives and four datasets.}}
\label{tab:cross_backbone}
\begin{tabular}{lcccccc}
\toprule
Backbone & $\Delta_{\mathrm{NL}}$ (fixed) & $\max|\Delta_{\mathrm{NL}}|$ & Near-zero & \rev{$\Delta_{\mathrm{NL}}$ (tuned)} & \rev{CI$>$0\,/\,CI$<$0} & Mean ID \\
\midrule
BERT       & $-0.0200$ & $0.0928$ & $0.833$ & \rev{$+0.0077$} & \rev{2\,/\,0} & $9.691$ \\
DistilBERT & $-0.0192$ & $0.0805$ & $0.750$ & \rev{$+0.0019$} & \rev{2\,/\,2} & $9.388$ \\
MiniLM     & $-0.0270$ & $0.0866$ & $0.917$ & \rev{$+0.0041$} & \rev{3\,/\,3} & $6.187$ \\
RoBERTa    & $-0.0204$ & $0.0703$ & $0.667$ & \rev{$+0.0083$} & \rev{1\,/\,3} & $8.745$ \\
\bottomrule
\end{tabular}
\end{table}

\textbf{Effect of training data:} Retraining all three objectives on identical IEMOCAP utterances (Sessions 1--4; Appendix~\ref{app:rebuttal_samedata}) preserves the ordering on held-out Session 5 (ID: State 7.22, Dynamic 9.38, Continuous 9.64), with Dynamic and Continuous above State on all four evaluation sets. A State model trained on discretized valence--arousal classes stays near State (7.80): compactness follows discrete supervision, not label content. State decodes emotion best (F1 0.518); VAD is decoded comparably by all ($R^2$ 0.27--0.31).

\textbf{Manifold-aware neighborhoods:} With voting neighbors matched ($k=15$), geodesic $k$NN is below Euclidean $k$NN on every dataset ($\Delta_{\mathrm{geo}}$ $-0.009$ to $-0.020$; below zero in 25/48 settings, above in none). The earlier geodesic probe reduced to Euclidean 1-NN (Appendix~\ref{app:rebuttal_geo}). Performance, ID, and explained variance saturate well before 128 dimensions (Appendix~\ref{app:geometry_sweeps}), so compactness is not an artifact of the fixed latent size.

\subsection{\rev{Two-Dimensional Views of the Latent Spaces}}
\label{sec:manifold_density}

\begin{figure}[t]
    \centering
    \includegraphics[width=0.80\linewidth]{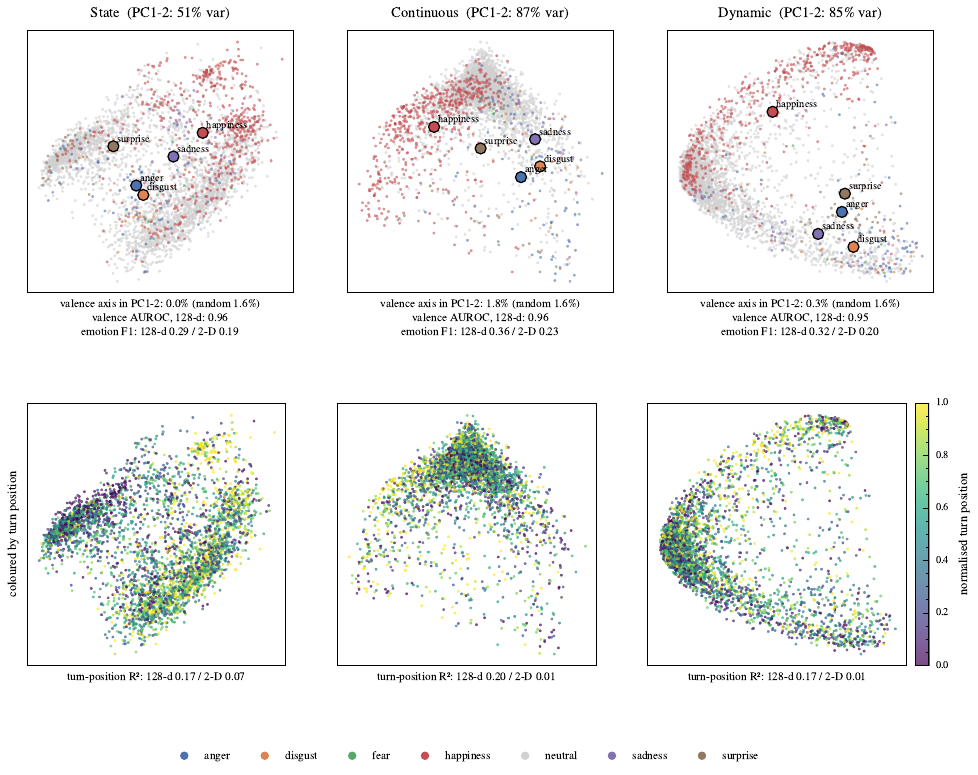}
    \caption{\rev{\textbf{BERT latents on DailyDialog in their first two principal components (seed 42).} Top: points colored by emotion (neutral in grey) with class centroids. Bottom: points colored by normalized turn position. Under each panel: share of the EmoBank-fitted valence axis lying in PC1--2 (a random direction gives 1.6\%), valence AUROC in the full 128-dimensional space, emotion macro-F1 in 128 dimensions vs.\ PC1--2, and $R^2$ for turn position.}}
    \label{fig:manifold_density_bert}
\end{figure}

\rev{Figure~\ref{fig:manifold_density_bert} shows BERT latents on DailyDialog in their first two principal components, colored by emotion (top) and turn position (bottom). Such views are illustrative only. A valence axis fitted on EmoBank and transferred into each space separates positive from negative emotions in the full space (AUROC 0.71--0.97 across 18 encoder--dataset--objective settings), yet only 0.0--1.8\% of its energy lies in the first two components, no more than for a random direction (1.6\%). Probes restricted to these components lose 26--61\% of emotion macro-F1, and turn position, decodable in 128 dimensions ($R^2$ 0.10--0.20 on DailyDialog), is almost invisible in them ($R^2 \le 0.07$). The plotted shapes therefore reflect each objective's leading variance directions rather than the organization of emotion, and all claims in this paper rest on full-space statistics (Appendix~\ref{app:rebuttal_2d}; density surfaces in Appendix~\ref{app:manifold_density}).}

\subsection{Robustness Across Encoder Backbones}
\label{sec:cross_backbone}

We next assess whether the representation--task specializations persist across encoder architectures. 
\begin{wraptable}{r}{0.5\columnwidth}
\centering
\scriptsize
\setlength{\tabcolsep}{2pt}
\caption{\textbf{Representation--task winners across encoder backbones \rev{(seed 42)}.}
Each entry denotes the representation achieving the highest primary score for the corresponding task--dataset pair. S, C, and D denote State, Continuous, and Dynamic, respectively. \rev{$^{\circ}$ marks winners whose 95\% interval overlaps the runner-up's (statistical ties); editing has no item-level interval.}}
\label{tab:cross_backbone_winners}
\begin{tabular}{llcccc}
\toprule
Task & Dataset & BERT & DistilBERT & MiniLM & RoBERTa \\
\midrule
\multirow{4}{*}{Classification}
  & GoEmotions  & \Sw & \Sw & \Sw & \Sw \\
  & MELD        & \Dw\rev{$^{\circ}$} & \Dw\rev{$^{\circ}$} & \Dw\rev{$^{\circ}$} & \Cw\rev{$^{\circ}$} \\
  & DailyDialog & \Cw\rev{$^{\circ}$} & \Cw\rev{$^{\circ}$} & \Cw\rev{$^{\circ}$} & \Cw\rev{$^{\circ}$} \\
  & IEMOCAP     & \Cw & \Cw & \Cw & \Cw \\
\midrule
\multirow{2}{*}{Regression}
  & EmoBank     & \Cw\rev{$^{\circ}$} & \Cw\rev{$^{\circ}$} & \Cw & \Cw \\
  & IEMOCAP     & \Cw\rev{$^{\circ}$} & \Cw\rev{$^{\circ}$} & \Cw\rev{$^{\circ}$} & \Cw \\
\midrule
\multirow{3}{*}{Forecasting}
  & MELD        & \Dw\rev{$^{\circ}$} & \Dw\rev{$^{\circ}$} & \Cw\rev{$^{\circ}$} & \Cw\rev{$^{\circ}$} \\
  & DailyDialog & \Cw\rev{$^{\circ}$} & \Cw\rev{$^{\circ}$} & \Cw\rev{$^{\circ}$} & \Cw \\
  & IEMOCAP     & \Cw & \Cw & \Cw & \Cw \\
\midrule
\multirow{2}{*}{Editing}
  & MELD        & \Dw & \Dw & \rev{\Dw} & \Dw \\
  & GoEmotions  & \Sw & \Sw & \Sw & \Sw \\
\bottomrule
\end{tabular}
\end{wraptable}

Table~\ref{tab:cross_backbone_winners} compares the winning representation for each of the \rev{11} task--dataset pairs across BERT, DistilBERT, MiniLM, and RoBERTa. The overall pattern is stable: DistilBERT matches BERT on all \rev{11} pairs, MiniLM on \rev{10 ($90.9\%$)}, and RoBERTa on \rev{9 ($81.8\%$)}. The disagreements are \rev{confined to MELD}, while \rev{GoEmotions,} DailyDialog\rev{,} and IEMOCAP classification, both regression settings, DailyDialog and IEMOCAP forecasting, and \rev{both editing settings} retain the same winner across all four backbones.
\rev{Winners are not all statistically separable: only 16 of the 36 classification, regression, and forecasting winners lie above the runner-up with non-overlapping 95\% intervals (a conservative criterion),}
\rev{and every MELD classification and forecasting comparison is a tie. The separations that hold in all four encoders are State on GoEmotions classification and Continuous on IEMOCAP classification and forecasting.}
This consistency indicates that the observed representation specializations are not artifacts of a particular encoder. At the same time, the MELD-specific deviations show that these preferences are not architecture-invariant, supporting a view of representation specialization as a robust tendency rather than a fixed specialization pattern.

\subsection{Temporal Structure in Dialogue Trajectories}
\label{sec:temporal_geometry}
We examine whether latent representations exhibit systematic conversational drift by treating each dialogue as a trajectory through latent space. Figure~\ref{fig:temporal_trajectories} \rev{(Appendix~\ref{app:transition_diagnostics})} illustrates representative trajectories, while Table~\ref{tab:temporal_cross_backbone} summarizes the effect on DailyDialog. Temporal direction is recoverable above the within-dialogue-shuffled control on DailyDialog across all four backbones, with $\Delta$ ranging from $+0.077$ to $+0.086$. In contrast, MELD and IEMOCAP show substantially weaker effects. The complete dataset-level results are reported in Appendix~\ref{app:temporal}.
The DailyDialog effect is comparable for State ($+0.079$) and Dynamic ($+0.078$)\rev{; since the analyzed Dynamic latents are per-utterance projections (Section~\ref{sec:methodology-main}), the drift cannot originate from the GRU.}

\rev{To test whether this drift is affective, we take the forward--backward probe's weight vector, fitted on training dialogues, as a drift direction and project held-out utterances onto it (Appendix~\ref{app:rebuttal_drift}). On DailyDialog, the projection tracks turn position (within-dialogue Spearman $\rho=0.36$--$0.47$ in all 12 encoder--objective settings, vs.\ $0.01$--$0.08$ for a direction fitted on shuffled dialogues; $p=0.005$, the minimum attainable, against 200 random directions). The association persists on neutral utterances only ($\rho=0.34$--$0.44$) and after partialling out emotion and dialogue act ($0.23$--$0.37$), and the direction is no more aligned with the transferred valence axis than a random one ($|\cos|\le 0.16$). Because topic is fixed within a DailyDialog dialogue, these within-dialogue correlations also hold topic constant. The effect is equally strong for State, Continuous, and Dynamic (mean $\rho$ 0.40, 0.44, 0.40) and weak on MELD (0.02--0.15) and IEMOCAP (0.07--0.21).} We therefore interpret the result as \rev{discourse-position drift} within structured dialogue rather than evidence that affect itself is temporally organized.

\subsection{Representation-Level Metrics}
\label{sec:representation_metrics}

We quantify representation-level properties that are not captured by downstream task performance alone. For BERT at seed 42, the Information Preservation Index (IPI) varies across representation objectives and datasets: State is highest on GoEmotions ($0.461$), Continuous on EmoBank ($0.321$) and IEMOCAP ($0.318$), and Dynamic on MELD ($0.390$). The State--Dynamics Index (SDI) reveals emotion-specific organization rather than a uniform state--process structure, with the direction and magnitude of the effect varying across emotions, datasets, and encoder backbones.
\begin{wraptable}{r}{0.4\columnwidth}
\centering
\scriptsize
\setlength{\tabcolsep}{4.3pt}
\caption{\textbf{Temporal drift on DailyDialog.} $\Delta$ denotes chronological minus within-dialogue-shuffled accuracy.}
\label{tab:temporal_cross_backbone}
\begin{tabular}{lcccc}
\toprule
 & BERT & DistilBERT & MiniLM & RoBERTa \\
\midrule
$\Delta$ & $+0.086$ & $+0.084$ & $+0.079$ & $+0.077$ \\
\bottomrule
\end{tabular}
\end{wraptable}
The capacity-corrected Representation Complementarity Score ($RCS^*$) is positive in 15 of the 16 backbone--dataset settings \rev{(seed 42; Appendix~\ref{app:rcs}). However, $RCS^*$ controls for probe width, not for ensembling: three BERT models trained with the same objective and different seeds are at least as complementary as the three objectives (difference, objectives minus best same-objective ensemble: GoEmotions $-0.060$ $[-0.092, -0.027]$, MELD $-0.023$ $[-0.048, +0.005]$, DailyDialog $-0.021$ $[-0.064, +0.045]$, IEMOCAP $-0.059$ $[-0.117, -0.003]$). The gains therefore reflect combining differently trained models rather than distinct emotional information carried by each objective.}

\textbf{Limitations and Future Work:} \rev{Our analyses use encoder-only models fine-tuned on English text datasets; other model families, languages, and modalities remain to be tested. The analyzed Dynamic latents are per-utterance projections trained with a recurrent objective, so recurrent state representations are not tested directly. The temporal effects we observe are dominated by DailyDialog and reflect discourse position. The non-affective control and same-data models were trained for BERT only, and cross-backbone comparisons use a single seed.}

\section{Conclusion} 
\label{sec:conclusion}
\rev{Understanding emotion in neural representations requires examining not only what can be decoded, but how it is learned. Across four encoders and five datasets, we find that emotional information is largely linearly accessible, while representational compression varies systematically with the objective. This ordering persists under matched training data, implicating supervision format rather than label content alone. Our controls show that compactness and linear accessibility are not emotion-specific, whereas emotional information remains target-specific. Objectives show different task-level strengths, though many differences are not statistically significant. Finally, temporal drift primarily reflects dialogue position rather than emotional dynamics. Together, these findings distinguish general effects of supervision from properties specific to emotional information.}

%%----end sections and subsections (without heading number)---%%
\subsection*{Ethics Statement}

This work uses publicly available datasets for emotion and dialogue analysis and does not involve the collection of new data from human participants, human-subject experimentation, or interaction with individuals. We use the datasets solely for research purposes and follow the usage conditions and licenses specified by their respective sources. The pretrained transformer encoders used in our experiments are \rev{fine-tuned on these public datasets}, and no additional personal or sensitive information is collected or inferred beyond the information contained in the datasets.
Because the study analyzes emotional representations, we acknowledge potential concerns regarding bias and the interpretation of emotion labels. Emotion categories and annotations may reflect cultural, linguistic, and annotator-specific biases and should not be interpreted as definitive measurements of an individual's internal emotional state. Our analyses concern patterns in model representations and do not make clinical or psychological diagnoses. We report the experimental methodology and limitations to support reproducibility and responsible interpretation of the findings. The authors take responsibility for the ethical use and reporting of the data and methods presented in this work.

\subsection*{Reproducibility Statement}

We provide detailed descriptions of the representation construction, experimental protocols, evaluation metrics, and temporal analyses in the main paper and Appendix~\ref{app:rep-details}. The datasets, preprocessing procedures, encoder architectures, representation objectives, training settings, and evaluation protocols are documented in the corresponding sections and appendices. Additional implementation details, complete experimental results, ablation analyses, and statistical procedures are provided in the appendices. The theoretical formulation and derivation of the Representation Complementarity Score are provided in Appendix~\ref{app:derivations}. \rev{The controls and additional analyses in Appendix~\ref{app:rebuttal} use the same splits, seeds, and evaluation code as the main results, which they reproduce exactly; the same-data comparison (Appendix~\ref{app:rebuttal_samedata}) instead trains new models on a session-based IEMOCAP split described there.} Source code and supplementary materials will be made available upon acceptance to facilitate reproduction of the reported results.

% Acknowledgments (optional):
%\subsubsection*{Acknowledgments}
%Use unnumbered third level headings for the acknowledgments. All acknowledgments, including those to funding agencies, go at the end of the paper.

\bibliography{iclr2027_conference}
\bibliographystyle{iclr2027_conference}

\appendix
\section*{Appendix}

\subsection*{AI Use Statement}

In this work, we used generative AI tools for tasks under the recommended disclosure category, including editing the manuscript for readability and grammar correction, assisting with code debugging and identifying implementation errors in author-developed code, and minor visual cleanup of selected scientific figures. For the figures, the underlying content, architecture, and scientific design were created by the authors.
Generative AI tools were not used for tasks requiring disclosure, including developing the research ideas or conceptual framework, formulating hypotheses, designing the methodology or experiments, formulating mathematical claims, interpreting experimental results, or developing the scientific conclusions and claims. The research methodology, experimental design, analyses, and scientific decisions were developed by the authors.
All AI-assisted text, code corrections, and figure modifications were reviewed by the authors. Code changes were tested and verified for correctness, and AI-assisted manuscript edits were checked against the underlying experiments and results. The authors take responsibility for the final content of this work, including the text, code, figures, claims, analyses, and scientific conclusions.

\section{Reproducibility Details}
\label{app:rep-details}

\textbf{Datasets:} We evaluate the representations across five emotion datasets, chosen to cover discrete emotion recognition, continuous affect, and conversational dynamics.

\begin{itemize}
    \item \textbf{DailyDialog~\citep{li2017dailydialog}:} A multi-turn conversational dataset with utterance-level emotion annotations. We use its predefined train, validation, and test splits for emotion classification and temporal forecasting.
    
    \item \textbf{EmoBank~\citep{buechel2017emobank}:} A sentence-level affective dataset annotated along three continuous dimensions: valence, arousal, and dominance (VAD). We retain its original train/dev/test split for continuous affect prediction.
    
    \item \textbf{GoEmotions~\citep{demszky-etal-2020-goemotions}:}  A fine-grained emotion dataset containing 27 emotion categories plus neutral. We remove examples marked as ``very unclear'' and retain an emotion label when selected by at least two annotators. The resulting data are split 80/10/10 into train, validation, and test sets.
    
    \item \textbf{MELD~\citep{poria-etal-2019-meld}:} A multi-party conversational dataset with utterance-level emotion and speaker annotations. Its dialogue structure is used for classification and temporal analyses, with utterances ordered by dialogue and turn index.
    
    \item \textbf{IEMOCAP~\citep{busso2008iemocap} :} A multi-session emotional dialogue dataset providing categorical emotion labels together with continuous VAD annotations. It is used as an external validation set, with the canonical mapping used for cross-dataset comparisons and ambiguous labels excluded from the categorical analysis. \rev{Because it has no training split, categorical and forecasting probes on IEMOCAP use stratified 5-fold cross-validation (Appendix~\ref{app:representation_task}).}
\end{itemize}

\textbf{Architectures:} The primary experiments use BERT, with additional pretrained backbones used to assess whether the observed properties generalize across architectures.

\begin{itemize}
    \item \textbf{BERT:} We use \texttt{bert-base-uncased} and extract the final-layer \texttt{[CLS]} representation (768 dimensions). A projection head \rev{with the same architecture for every objective (but separate parameters)} maps this representation to a 128-dimensional latent space using a $768\rightarrow256\rightarrow128$ architecture with GELU activation and 0.1 dropout.
    
    \item \textbf{DistilBERT:} A compact distilled Transformer backbone evaluated under the same representation-learning and downstream evaluation framework.
    
    \item \textbf{MiniLM:} A lightweight Transformer backbone included to test the consistency of the representation-level analyses under a smaller pretrained architecture.
    
    \item \textbf{RoBERTa:} A pretrained Transformer backbone evaluated using the same latent dimensionality and downstream evaluation protocol as the other architectures.
\end{itemize}

For all representation types, the latent dimensionality is fixed to 128 to ensure that differences in downstream behavior are not attributable to dimensionality. The State, Continuous, and Dynamic representations therefore share the same backbone \rev{architecture} and projection configuration\rev{, but no parameters: each objective fine-tunes its own copy of the encoder. State uses a linear classifier over 28 GoEmotions labels with binary cross-entropy; Continuous a linear regressor over valence, arousal, and dominance with mean squared error; and Dynamic a single-layer, unidirectional GRU (hidden size 128) over the sequence of projected utterance vectors of a dialogue, followed by a linear classifier over 7 MELD emotions with cross-entropy. The GRU is used only during training: latents for all objectives and datasets are extracted from the projection, one utterance at a time.}

\textbf{Training and preprocessing:} Models are trained using AdamW with a learning rate of $2\times10^{-5}$, weight decay of 0.01, and six training epochs. The encoder is frozen for the first two epochs and jointly fine-tuned thereafter\rev{, and the checkpoint with the best validation score is retained (lowest loss for State and Continuous, highest utterance accuracy for Dynamic)}. We use linear warm-up with a 0.1 warm-up ratio and gradient clipping at 1.0. The Dynamic representation uses a batch size of 2 dialogues, while the other training procedures use a batch size of 16.

\textbf{Seeds and evaluation protocol:} The primary BERT experiments use seeds 42, 256, and 512. Analyses for which three runs are available report the corresponding three-seed results. For uniformity and fairness in cross-architecture comparison tables, results are reported using the common seed-42 evaluation protocol, since seed 42 is available for all evaluated architectures. The fixed seeds are also used for downstream evaluation and statistical procedures as specified by each experiment.

\textbf{Downstream evaluation:} All downstream probes use fixed hyperparameters across representations. Classification uses logistic regression with $C=1.0$, the LBFGS solver, and a maximum of 2000 iterations, while regression uses ridge regression with $\alpha=1.0$. Latent representations are standardized using statistics fitted on the training set only. Classification is evaluated primarily using macro-F1, with micro-F1 and accuracy as auxiliary measures.
Regression uses $R^2$, with MAE and RMSE as auxiliary measures. Forecasting uses macro-F1 and accuracy. \rev{For the tuned probe ladder, the RBF-SVM is tuned over $C\in\{0.1,1,10,10^2,10^3,10^4\}$ and $\gamma\in\{0.1,0.3,1,3,10\}/d$, and the linear probe over $C\in\{0.01,0.1,1,10,100\}$, by 3-fold stratified cross-validation on a 3{,}000-point subsample of the 8{,}000-point ladder training set; the selected model is refit on the full ladder training set and evaluated once on the test set.}

\textbf{Statistical analysis:} Confidence intervals are estimated using 1,000 bootstrap iterations with a 95\% confidence level and bootstrap seed 42. Geometry and nonlinearity analyses use fixed subsampling limits and neighborhood sizes across representations to maintain comparable computational budgets. In particular, geometry measures use $k=10$ nearest neighbors and at most 4,000 points, while the nonlinearity analyses use fixed training and manifold subsampling limits. \rev{Intrinsic dimensionality uses the TwoNN estimator on at most 3{,}000 points after duplicate removal (DailyDialog and MELD contain 18.2\% and 10.6\% duplicate utterances), discarding the largest 10\% of distance ratios; its interval uses 20 subsamples without replacement, because resampling with replacement would introduce duplicates. For the controls and additional analyses (Appendix~\ref{app:rebuttal}), bootstrap intervals resample whole dialogues for MELD, DailyDialog, and IEMOCAP, and differences are computed on paired resamples.}

Each analysis is run on the datasets whose annotations support it i.e. dataset–analysis combinations that are not applicable are omitted rather than reporting them as failures.

\begin{table}[t]
\centering
\small
\caption{\textbf{Abbreviations used in the paper.}}
\label{tab:abbreviations}
\begin{tabular}{ll}
\toprule
\textbf{Abbreviation} & \textbf{Meaning} \\
\midrule
\Sw & State \\
\Cw & Continuous \\
\Dw & Dynamic \\
GoEmo & GoEmotions \\
MELD & Multimodal Emotion Lines Dataset \\
DailyD & Daily Dialog \\
IEMO &  Interactive Emotional Dyadic Motion Capture  \\
\bottomrule
\end{tabular}
\end{table}

%\paragraph{Software and hardware:}
%Experiments were conducted using Python 3.12.10, PyTorch 2.12.0, Transformers 5.3.0, scikit-learn 1.8.0, NumPy 2.3.2, SciPy 1.17.1, and pandas 2.3.1. The reported runs were executed on an Apple Silicon system using MPS acceleration; CUDA was unavailable.

\section{Derivations}
\label{app:derivations}

\subsection{Derivation of the Representation Complementarity Score}
\label{app:rcs_derivation}

Let $z^{(1)},\ldots,z^{(K)}$ denote $K$ representation views of the same instances, and let $\Phi(S)$ denote the best population macro-F1 attainable by the fixed linear probe family using the representations indexed by $S$. We seek a scalar measure of the label-relevant information that becomes linearly accessible only when multiple views are considered jointly.

\paragraph{Joint representation:}
We form the joint representation by concatenation,
\[
z^{(1)} \oplus \cdots \oplus z^{(K)}.
\tag{1}
\]
A linear probe on the concatenated representation can reproduce any single-view linear probe. In particular,
\begin{equation}
w^\top
\left(z^{(1)} \oplus \cdots \oplus z^{(K)}\right)
=
\sum_{i=1}^{K} w_i^\top z^{(i)}.
\tag{2}
\end{equation}
Setting the weights associated with all but one view to zero recovers the corresponding single-view probe. Hence,
\begin{equation}
\Phi\!\left(z^{(1)} \oplus \cdots \oplus z^{(K)}\right)
\geq
\max_i \Phi\!\left(z^{(i)}\right).
\tag{3}
\end{equation}
Concatenation therefore provides the lossless linear union of the available representation views without imposing additional pooling or weight-sharing constraints.

\paragraph{Redundancy baseline:}
The joint representation is compared against the strongest individual representation,
\begin{equation}
\Phi_{\max}
=
\max_i \Phi\!\left(z^{(i)}\right).
\tag{4}
\end{equation}
This baseline is zero whenever the joint representation provides no additional linearly recoverable information beyond the best individual view. In particular, if all representation views are linearly redundant, concatenation cannot improve upon the strongest view.
Using the mean of the individual scores would instead produce a positive gain whenever one representation is stronger than another, even if the weaker representation contributes no complementary information. The maximum therefore provides the appropriate redundancy baseline.

\paragraph{Gain operator:}
Let
\begin{equation}
u =
\Phi\!\left(z^{(1)} \oplus \cdots \oplus z^{(K)}\right),
\qquad
a =
\max_i \Phi\!\left(z^{(i)}\right).
\tag{5}
\end{equation}
The complementarity measure should quantify the additional performance of the joint representation relative to the strongest individual view. We therefore use the additive gain $u-a$. This difference is invariant to a common additive shift in both scores,
\begin{equation}
(u+\delta)-(a+\delta)=u-a,
\tag{6}
\end{equation}
whereas ratio-based alternatives depend on the absolute score level and can become unstable when $a$ is small.

The resulting population definition is
\begin{equation}
\boxed{
\mathrm{RCS}
=
\Phi\!\left(
z^{(1)} \oplus \cdots \oplus z^{(K)}
\right)
-
\max_i \Phi\!\left(z^{(i)}\right)
}.
\tag{7}
\end{equation}

Because the joint probe can reproduce the strongest individual probe, the population quantity satisfies
\begin{equation}
\mathrm{RCS}\geq 0.
\tag{8}
\end{equation}
Consequently, negative empirical values should be interpreted as finite-sample or regularization effects rather than as evidence of negative complementarity.

\paragraph{Empirical estimator:}
In experiments, RCS is estimated using the same train/test split and identical linear-probe protocol for the individual and joint representations:
\begin{equation}
\widehat{\mathrm{RCS}}
=
F_1^{M}
\!\left(
z^{(1)} \oplus \cdots \oplus z^{(K)}
\right)
-
\max_i
F_1^{M}\!\left(z^{(i)}\right).
\tag{9}
\end{equation}
All representation views are aligned by instance before concatenation so that the comparison measures complementary information rather than differences in sample composition.

\paragraph{Finite-sample capacity control:}
The population capacity-neutrality property does not hold exactly for a finite-sample regularized probe. Concatenating multiple representation views increases the number of probe parameters and can therefore produce a spurious performance gain even when the additional dimensions are label-independent. We therefore introduce a dimension-matched control to estimate the gain attributable solely to the increased probe width.
Let $i^\ast$ denote the strongest individual representation and let $\eta$ denote a label-independent control block with dimensionality matched to the additional representation dimensions introduced by concatenation. The control block is paired with the same instances and evaluated using the same train/test split, probe architecture, regularization, and optimization procedure as the corresponding joint representation. Because $\eta$ carries no label-dependent information, any improvement obtained from $z^{(i^\ast)} \oplus \eta$ over $z^{(i^\ast)}$ estimates the finite-sample capacity effect associated with increasing the probe width.
The resulting corrected complementarity score is
\begin{equation}
\mathrm{RCS}^{\ast}
=
\left[
F_1^M
\!\left(
z^{(1)}\oplus\cdots\oplus z^{(K)}
\right)
-
F_1^M\!\left(z^{(i^\ast)}\right)
\right]
-
\left[
F_1^M\!\left(z^{(i^\ast)}\oplus\eta\right)
-
F_1^M\!\left(z^{(i^\ast)}\right)
\right].
\tag{10}
\end{equation}
The second bracket therefore serves as a width-matched null estimate, separating performance gains attributable to finite-sample probe capacity from gains attributable to complementary information in the additional representation views. \rev{It does not separate complementary information from the gain obtained by combining any differently trained models; Appendix~\ref{app:rcs} adds that control (Table~\ref{tab:rcs_seed}).}

\subsection{Derivation of the State--Dynamics Index}
\label{app:sdi_derivation}

For each emotion class $c$, we seek a scalar measure of whether that emotion is more strongly recoverable from the Dynamic representation or from the State representation. The index provides a per-emotion coordinate on a state--process spectrum: positive values indicate greater recoverability from the Dynamic representation, while negative values indicate greater recoverability from the State representation.

\paragraph{Design requirements:}
Let $R_c^{\mathrm{dyn}}$ and $R_c^{\mathrm{stat}}$ denote the per-class recall obtained from the Dynamic and State representations, respectively. The index should (i) be defined separately for each emotion, (ii) measure recoverability of the target class directly, (iii) be independent of class prevalence for a fixed decision rule, (iv) be bounded and sign-interpretable, and (v) reverse sign when the two representations are exchanged.

\paragraph{Choice of per-class functional:}
For a fixed class $c$, standard per-class candidates include precision, recall, and $F_1$. Writing the corresponding confusion counts as $(TP_c,FN_c,FP_c)$,
\begin{equation}
R_c
=
\frac{TP_c}{TP_c+FN_c},
\qquad
P_c
=
\frac{TP_c}{TP_c+FP_c},
\qquad
F_{1,c}
=
\frac{2P_cR_c}{P_c+R_c}.
\label{eq:sdi_candidates}
\end{equation}

Recall is used because it depends only on instances belonging to the target class:
\begin{equation}
R_c
=
\frac{1}{N_c}
\sum_{i:y_i=c}
\mathbb{1}[\hat{y}_i=c].
\label{eq:sdi_recall}
\end{equation}

Unlike precision and $F_1$, recall does not depend on false positives from other emotion classes. It therefore provides a direct measure of how reliably instances of emotion $c$ are recovered. In population form,
\begin{equation}
R_c
=
\Pr(\hat{Y}=c\mid Y=c),
\label{eq:sdi_population_recall}
\end{equation}
which is independent of the class prior for a fixed decision rule.

\paragraph{Representation-specific recalls:}
Let $z_t^{\mathrm{stat}}$ and $z_t^{\mathrm{dyn}}$ denote the State and Dynamic representations associated with an utterance at turn $t$. Their corresponding class-specific recalls are
\begin{equation}
R_c^{\mathrm{stat}}
=
\Pr(\hat{Y}_c^{\mathrm{stat}}=c\mid Y=c),
\qquad
R_c^{\mathrm{dyn}}
=
\Pr(\hat{Y}_c^{\mathrm{dyn}}=c\mid Y=c).
\label{eq:sdi_conditions}
\end{equation}

The State representation provides the state-oriented reference, whereas the Dynamic representation incorporates sequential information and therefore provides the process-oriented reference. SDI compares these two representations directly rather than attempting to isolate a causal contribution of conversational context.

\paragraph{Choice of contrast:}
Consider the candidate contrasts
\begin{equation}
D=u-a,
\qquad
Q=\frac{u}{a},
\qquad
L=\log\frac{u}{a},
\qquad
G=\frac{u-a}{1-a},
\label{eq:sdi_contrasts}
\end{equation}
where $u$ and $a$ denote the recalls under the two representations. Ratio-based forms are undefined when $a=0$ and do not provide a bounded signed difference. The ceiling-normalized gain $G$ can also become unstable as $a$ approaches one. In contrast, subtraction is defined for all recall values, is antisymmetric,
\begin{equation}
D(a,u)=-D(u,a),
\label{eq:sdi_antisymmetry}
\end{equation}
and, since $u,a\in[0,1]$,
\begin{equation}
-1\leq D(u,a)\leq 1.
\label{eq:sdi_bounds}
\end{equation}

Subtraction therefore provides a bounded and directly interpretable contrast between the Dynamic and State representations.

The resulting State--Dynamics Index is
\begin{equation}
\boxed{
\mathrm{SDI}(c)
=
R_c^{\mathrm{dyn}}
-
R_c^{\mathrm{stat}}
}.
\label{eq:sdi_ideal}
\end{equation}

A positive value indicates that emotion $c$ is more reliably recovered from the Dynamic representation, whereas a negative value indicates greater recoverability from the State representation. A value near zero indicates similar class-specific recall in the two representations.

The extreme values have direct interpretations:
\begin{equation}
\mathrm{SDI}(c)=1
\iff
\left(R_c^{\mathrm{dyn}},R_c^{\mathrm{stat}}\right)=(1,0),
\label{eq:sdi_positive_extreme}
\end{equation}
and
\begin{equation}
\mathrm{SDI}(c)=-1
\iff
\left(R_c^{\mathrm{dyn}},R_c^{\mathrm{stat}}\right)=(0,1).
\label{eq:sdi_negative_extreme}
\end{equation}

\paragraph{Empirical estimator:}
For each emotion $c$, the empirical per-class recall is
\begin{equation}
\widehat{R}_c
=
\frac{1}{N_c}
\sum_{i:y_i=c}
\mathbb{1}[\hat{y}_i=c].
\label{eq:sdi_empirical_recall}
\end{equation}

The empirical State--Dynamics Index is consequently
\begin{equation}
\boxed{
\widehat{\mathrm{SDI}}(c)
=
\widehat{R}_c^{\mathrm{dyn}}
-
\widehat{R}_c^{\mathrm{stat}}
}.
\label{eq:sdi_empirical}
\end{equation}

We report the index separately for each emotion to preserve heterogeneity in state--process organization across affective categories and datasets. Because recall estimates for rare emotions can have substantial sampling variance, confidence intervals are obtained by bootstrap resampling within each emotion class.

\subsection{Derivation of the Information Preservation Index}
\label{app:ipi_derivation}

The Information Preservation Index (IPI) summarizes how much affective information remains linearly accessible from a representation across the affective facets supported by each dataset. Let $\mathcal{F}_D$ denote the set of evaluated affective facets available for dataset $D$. For each facet $f \in \mathcal{F}_D$, we define a bounded evaluation score $f(r,D)$ and average the scores across the available facets.

\paragraph{Design requirements:}
The facet-level scores should (i) lie in a common bounded range, (ii) equal one under perfect prediction, and (iii) preserve the relative ordering of representations within a fixed dataset and facet. Because categorical and continuous affect are evaluated using different native metrics, their scores are mapped to a common $[0,1]$ range before aggregation.

\paragraph{Categorical affective information:}
For categorical emotion prediction, let $F_1^M(r,D)$ denote the macro-F1 obtained from the linear probe. The implementation uses the raw macro-F1 directly, without chance correction or baseline subtraction:
\begin{equation}
f_{\mathrm{cat}}(r,D)
=
F_1^M(r,D).
\label{eq:ipi_categorical}
\end{equation}

Since macro-F1 lies in $[0,1]$, the categorical score is already bounded and satisfies
\begin{equation}
F_1^M(r,D)=1
\quad\Longrightarrow\quad
f_{\mathrm{cat}}(r,D)=1.
\label{eq:ipi_cat_perfect}
\end{equation}

Thus, higher $f_{\mathrm{cat}}$ indicates greater categorical affective information accessible through the linear probe. Because the score is not chance-corrected, it should be interpreted as a task-level accessibility measure rather than as an absolute estimate of information above chance.

\paragraph{Continuous affective information:}
For continuous affect prediction, let $R^2(r,D)$ denote the coefficient of determination obtained from the linear probe. Because $R^2$ can take negative values, we truncate non-positive values at zero:
\begin{equation}
f_{\mathrm{cont}}(r,D)
=
\max\left(0,R^2(r,D)\right).
\label{eq:ipi_continuous}
\end{equation}

This transformation places the continuous score on the same bounded scale as macro-F1. It also treats non-positive $R^2$ as zero accessible continuous affective information under the evaluated linear probe, while retaining positive $R^2$ values unchanged. Perfect prediction satisfies
\begin{equation}
R^2(r,D)=1
\quad\Longrightarrow\quad
f_{\mathrm{cont}}(r,D)=1.
\label{eq:ipi_cont_perfect}
\end{equation}

\paragraph{Aggregation across affective facets:}
The IPI averages the facet-level scores available for each dataset, giving equal weight to each evaluated facet:
\begin{equation}
\boxed{
\mathrm{IPI}(r,D)
=
\frac{1}{|\mathcal{F}_D|}
\sum_{f\in\mathcal{F}_D}
f(r,D)
}.
\label{eq:ipi}
\end{equation}

For datasets with both categorical and continuous affective evaluations, this becomes
\begin{equation}
\mathrm{IPI}(r,D)
=
\frac{1}{2}
\left[
f_{\mathrm{cat}}(r,D)
+
f_{\mathrm{cont}}(r,D)
\right].
\label{eq:ipi_two_facets}
\end{equation}

For datasets supporting only one affective facet, IPI reduces to that facet-level score. Thus, the index does not introduce a missing-facet value or impute an unevaluated modality.

Because every facet-level score lies in $[0,1]$, the aggregate index is also bounded:
\begin{equation}
0
\leq
\mathrm{IPI}(r,D)
\leq
1.
\label{eq:ipi_bounds}
\end{equation}

\paragraph{Empirical estimation:}
In the reported experiments, the facet-level scores are computed using the same representation splits, linear-probe settings, and evaluation protocols as the corresponding representation--task experiments. The empirical IPI is therefore
\begin{equation}
\widehat{\mathrm{IPI}}(r,D)
=
\frac{1}{|\mathcal{F}_D|}
\sum_{f\in\mathcal{F}_D}
\widehat{f}(r,D),
\label{eq:ipi_empirical}
\end{equation}
where $\widehat{f}_{\mathrm{cat}}$ is the observed raw macro-F1 and $\widehat{f}_{\mathrm{cont}}=\max(0,\widehat{R}^2)$.

The facet-level results are retained in the complete representation--task evaluation so that the aggregate IPI can be interpreted together with the individual categorical and continuous affective scores.

\section{Complete Nonlinearity and Probe-Ladder Results}
\label{app:nonlinearity}

We evaluate four probe families: a linear probe, RBF-SVM, shallow MLP (MLP-S), and deep MLP (MLP-D). The nonlinearity gap $\Delta_{\mathrm{NL}}$ is defined as the performance difference between the strongest nonlinear probe and the linear probe under the implemented evaluation. All encoder backbones are evaluated at seed 42 for a controlled cross-backbone comparison, as shown in Table~\ref{tab:probe_ladder_full}. Across encoder backbones, the mean gap remains small or negative, with occasional positive deviations in individual settings. Overall, the probe ladder provides no systematic evidence that increasing decoder complexity improves access to affective information. \rev{These probes use fixed hyperparameters, under which the RBF-SVM is under-tuned; Appendix~\ref{app:rebuttal_ladder} reports the ladder with the RBF-SVM and the linear probe tuned.}

\begin{table*}[t]
\centering
\small
\caption{\textbf{Complete probe-ladder results across encoder backbones.}
Scores for linear, RBF-SVM, shallow MLP (MLP-S), and deep MLP (MLP-D) probes. $\Delta_{\mathrm{NL}}$ denotes the difference between the strongest nonlinear probe and the linear probe. All backbones are evaluated at seed 42 for a controlled like-for-like comparison. Within each representation--dataset combination, the highest probe score is highlighted in light green. For $\Delta_{\mathrm{NL}}$, the value closest to zero is highlighted, corresponding to the smallest nonlinear advantage or disadvantage relative to the linear probe.}
\label{tab:probe_ladder_full}
\begin{tabular*}{\textwidth}{@{\extracolsep{\fill}}llcccccc}
\toprule
Backbone & Rep. & Dataset & Linear & RBF & MLP-S & MLP-D & $\Delta_{\mathrm{NL}}$ \\
\midrule

% ==================== BERT ====================

\multirow{12}{*}{BERT}
& \Sw & GoEmo
& \cellcolor{green!10}\textbf{0.444} & 0.411 & 0.440 & 0.437 & \cellcolor{green!10}\textbf{-0.003} \\
& \Sw & MELD
& 0.354 & 0.319 & 0.353 & \cellcolor{green!10}\textbf{0.375} & \cellcolor{green!10}\textbf{+0.022} \\
& \Sw & DailyD
& \cellcolor{green!10}\textbf{0.266} & 0.202 & 0.251 & 0.212 & -0.015 \\
& \Sw & IEMO
& \cellcolor{green!10}\textbf{0.352} & 0.256 & 0.317 & 0.312 & -0.035 \\

& \Cw & GoEmo
& \cellcolor{green!10}\textbf{0.292} & 0.155 & 0.249 & 0.268 & \cellcolor{green!10}\textbf{-0.024} \\
& \Cw & MELD
& \cellcolor{green!10}\textbf{0.393} & 0.352 & 0.389 & 0.372 & -0.004 \\
& \Cw & DailyD
& \cellcolor{green!10}\textbf{0.340} & 0.212 & 0.263 & 0.259 & -0.078 \\
& \Cw & IEMO
& \cellcolor{green!10}\textbf{0.412} & 0.284 & \cellcolor{green!10}\textbf{0.412} & 0.410 & \cellcolor{green!10}\textbf{-0.001} \\

& \Dw & GoEmo
& \cellcolor{green!10}\textbf{0.216} & 0.064 & 0.121 & 0.123 & -0.093 \\
& \Dw & MELD
& 0.410 & 0.397 & 0.393 & \cellcolor{green!10}\textbf{0.409} & \cellcolor{green!10}\textbf{-0.001} \\
& \Dw & DailyD
& \cellcolor{green!10}\textbf{0.284} & 0.266 & 0.253 & 0.274 & -0.011 \\
& \Dw & IEMO
& 0.317 & 0.248 & 0.274 & \cellcolor{green!10}\textbf{0.320} & \cellcolor{green!10}\textbf{+0.003} \\

\midrule

% ==================== DistilBERT ====================

\multirow{12}{*}{DistilBERT}
& \Sw & GoEmo
& \cellcolor{green!10}\textbf{0.457} & 0.414 & 0.443 & 0.447 & -0.010 \\
& \Sw & MELD
& \cellcolor{green!10}\textbf{0.363} & 0.302 & 0.337 & 0.329 & -0.026 \\
& \Sw & DailyD
& \cellcolor{green!10}\textbf{0.248} & 0.200 & 0.218 & 0.212 & -0.030 \\
& \Sw & IEMO
& 0.288 & 0.246 & 0.281 & \cellcolor{green!10}\textbf{0.339} & \cellcolor{green!10}\textbf{+0.052} \\

& \Cw & GoEmo
& \cellcolor{green!10}\textbf{0.313} & 0.135 & 0.246 & 0.201 & -0.067 \\
& \Cw & MELD
& 0.375 & 0.331 & 0.325 & \cellcolor{green!10}\textbf{0.380} & \cellcolor{green!10}\textbf{+0.004} \\
& \Cw & DailyD
& \cellcolor{green!10}\textbf{0.294} & 0.205 & 0.260 & 0.273 & -0.021 \\
& \Cw & IEMO
& 0.387 & 0.280 & 0.357 & \cellcolor{green!10}\textbf{0.411} & \cellcolor{green!10}\textbf{+0.023} \\

& \Dw & GoEmo
& \cellcolor{green!10}\textbf{0.225} & 0.085 & 0.108 & 0.145 & -0.081 \\
& \Dw & MELD
& \cellcolor{green!10}\textbf{0.409} & 0.380 & 0.378 & 0.389 & -0.020 \\
& \Dw & DailyD
& \cellcolor{green!10}\textbf{0.270} & 0.265 & 0.251 & 0.259 & -0.005 \\
& \Dw & IEMO
& \cellcolor{green!10}\textbf{0.319} & 0.222 & 0.252 & 0.270 & -0.049 \\

\midrule

% ==================== MiniLM ====================

\multirow{12}{*}{MiniLM}
& \Sw & GoEmo
& \cellcolor{green!10}\textbf{0.400} & 0.371 & 0.363 & 0.373 & -0.027 \\
& \Sw & MELD
& \cellcolor{green!10}\textbf{0.324} & 0.282 & 0.305 & 0.319 & -0.004 \\
& \Sw & DailyD
& 0.221 & 0.196 & \cellcolor{green!10}\textbf{0.223} & 0.203 & \cellcolor{green!10}\textbf{+0.002} \\
& \Sw & IEMO
& \cellcolor{green!10}\textbf{0.266} & 0.204 & 0.220 & 0.217 & -0.046 \\

& \Cw & GoEmo
& \cellcolor{green!10}\textbf{0.192} & 0.068 & 0.099 & 0.106 & -0.087 \\
& \Cw & MELD
& \cellcolor{green!10}\textbf{0.344} & 0.314 & 0.323 & 0.334 & -0.011 \\
& \Cw & DailyD
& \cellcolor{green!10}\textbf{0.260} & 0.203 & 0.205 & 0.215 & -0.045 \\
& \Cw & IEMO
& \cellcolor{green!10}\textbf{0.288} & 0.183 & 0.219 & 0.282 & \cellcolor{green!10}\textbf{-0.006} \\

& \Dw & GoEmo
& \cellcolor{green!10}\textbf{0.095} & 0.032 & 0.033 & 0.053 & -0.042 \\
& \Dw & MELD
& \cellcolor{green!10}\textbf{0.360} & 0.337 & 0.318 & 0.345 & -0.015 \\
& \Dw & DailyD
& \cellcolor{green!10}\textbf{0.243} & 0.199 & 0.198 & 0.220 & -0.023 \\
& \Dw & IEMO
& \cellcolor{green!10}\textbf{0.217} & 0.181 & 0.179 & 0.196 & -0.021 \\

\midrule

% ==================== RoBERTa ====================

\multirow{12}{*}{RoBERTa}
& \Sw & GoEmo
& \cellcolor{green!10}\textbf{0.464} & 0.428 & 0.456 & 0.443 & -0.009 \\
& \Sw & MELD
& 0.362 & 0.341 & 0.357 & \cellcolor{green!10}\textbf{0.374} & \cellcolor{green!10}\textbf{+0.011} \\
& \Sw & DailyD
& 0.273 & 0.210 & \cellcolor{green!10}\textbf{0.282} & 0.241 & \cellcolor{green!10}\textbf{+0.009} \\
& \Sw & IEMO
& 0.307 & 0.258 & 0.308 & \cellcolor{green!10}\textbf{0.326} & \cellcolor{green!10}\textbf{+0.020} \\

& \Cw & GoEmo
& \cellcolor{green!10}\textbf{0.324} & 0.157 & 0.253 & 0.219 & -0.070 \\
& \Cw & MELD
& \cellcolor{green!10}\textbf{0.429} & 0.358 & 0.395 & 0.354 & -0.034 \\
& \Cw & DailyD
& \cellcolor{green!10}\textbf{0.325} & 0.244 & 0.235 & 0.266 & -0.059 \\
& \Cw & IEMO
& 0.351 & 0.262 & 0.351 & \cellcolor{green!10}\textbf{0.381} & \cellcolor{green!10}\textbf{+0.030} \\

& \Dw & GoEmo
& \cellcolor{green!10}\textbf{0.160} & 0.040 & 0.097 & 0.054 & -0.063 \\
& \Dw & MELD
& \cellcolor{green!10}\textbf{0.413} & 0.393 & 0.401 & 0.397 & -0.012 \\
& \Dw & DailyD
& \cellcolor{green!10}\textbf{0.269} & 0.242 & 0.252 & 0.249 & -0.017 \\
& \Dw & IEMO
& \cellcolor{green!10}\textbf{0.294} & 0.220 & 0.238 & 0.242 & -0.052 \\

\bottomrule
\end{tabular*}
\end{table*}

\section{Detailed Geometric Analysis}
\label{app:geometry}

All representations occupy a 128-dimensional ambient space. Before intrinsic-dimensionality estimation, duplicate latent vectors are removed to mitigate bias from repeated points produced by the deterministic encoder. Across backbones, the resulting spaces remain substantially lower-dimensional: mean intrinsic dimensionality is 9.691 for BERT, 9.388 for DistilBERT, 6.186 for MiniLM, and 8.745 for RoBERTa, with maximum observed values of 15.756, 14.710, 8.983, and 14.441, respectively. The largest observed value therefore uses only 12.3\% of the ambient dimensionality.

\begin{table*}[t]
\centering
\small
\caption{\textbf{Complete geometric analysis across encoder backbones.}
Intrinsic dimensionality (ID), ID ratio, local linearity, Euclidean $k$NN F1\rev{ ($k=15$), 1-NN F1 (reported as geodesic F1 in an earlier version, to which the earlier geodesic probe reduces), and corrected geodesic $k$NN F1 ($k=15$ vote on a 10-NN graph)} for each representation and dataset. ID Ratio = ID / 128. All backbones are evaluated at seed 42. Best values across encoder backbones for each representation--dataset combination are highlighted in light blue.}
\label{tab:geometry_full}
\setlength{\tabcolsep}{2pt}
\begin{tabular*}{\textwidth}{@{\extracolsep{\fill}}llccccccc}
\toprule
Backbone & \rev{Rep.} & Dataset & ID & ID Ratio & Local Lin. & $k$NN F1 & \rev{1-NN F1} & \rev{Geo. $k$NN F1} \\
\midrule

% ==================== BERT ====================

\multirow{12}{*}{BERT}
& \Sw& GoEmotions
& 7.147 & 0.0558 & 0.607 & 0.431 & 0.355 & \rev{0.402} \\
& \Sw& MELD
& 7.453 & 0.0582 & 0.628 & 0.344 & 0.279 & \rev{0.300} \\
& \Sw& DailyDialog
& 7.216 & 0.0564 & 0.605 & 0.210 & 0.282 & \rev{0.202} \\
& \Sw& IEMOCAP
& 5.145 & 0.0402 & 0.638 & 0.324 & 0.382 & \rev{0.282} \\

& \Cw & GoEmotions
& 15.756 & 0.1231 & 0.430 & 0.151 & 0.134 & \rev{0.113} \\
& \Cw & MELD
& 13.407 & 0.1047 & 0.489 & 0.362 & 0.307 & \rev{0.342} \\
& \Cw & DailyDialog
& 13.625 & 0.1064 & 0.437 & 0.235 & 0.260 & \rev{0.218} \\
& \Cw & IEMOCAP
& 8.122 & 0.0635 & 0.486 & 0.314 & 0.390 & \rev{0.287} \\

& \Dw & GoEmotions
& 10.448 & 0.0816 & 0.575 & 0.118 & 0.110 & \rev{0.103} \\
& \Dw & MELD
& 8.919 & 0.0697 & 0.642 & 0.404 & 0.360 & \rev{0.397} \\
& \Dw & DailyDialog
& 10.692 & 0.0835 & 0.545 & 0.272 & 0.272 & \rev{0.283} \\
& \Dw & IEMOCAP
& 8.365 & 0.0654 & 0.617 & 0.272 & 0.346 & \rev{0.272} \\

\midrule

% ==================== DistilBERT ====================

\multirow{12}{*}{DistilBERT}
& \Sw& GoEmotions
& 7.678 & 0.0600 & 0.596 & 0.421 & 0.361 & \rev{0.396} \\
& \Sw& MELD
& 7.762 & 0.0606 & 0.617 & 0.321 & 0.295 & \rev{0.302} \\
& \Sw& DailyDialog
& 7.118 & 0.0556 & 0.595 & 0.205 & 0.289 & \rev{0.198} \\
& \Sw& IEMOCAP
& 5.112 & 0.0399 & 0.634 & 0.285 & 0.365 & \rev{0.266} \\

& \Cw & GoEmotions
& 14.710 & 0.1149 & 0.459 & 0.155 & 0.131 & \rev{0.126} \\
& \Cw & MELD
& 12.185 & 0.0952 & 0.517 & 0.327 & 0.285 & \rev{0.314} \\
& \Cw & DailyDialog
& 12.482 & 0.0975 & 0.463 & 0.221 & 0.278 & \rev{0.200} \\
& \Cw & IEMOCAP
& 7.822 & 0.0611 & 0.513 & 0.263 & 0.367 & \rev{0.284} \\

& \Dw & GoEmotions
& 10.190 & 0.0796 & 0.588 & 0.120 & 0.105 & \rev{0.101} \\
& \Dw & MELD
& 8.684 & 0.0678 & 0.646 & 0.394 & 0.344 & \rev{0.390} \\
& \Dw & DailyDialog
& 10.222 & 0.0799 & 0.573 & 0.265 & 0.271 & \rev{0.259} \\
& \Dw & IEMOCAP
& 8.689 & 0.0679 & 0.619 & 0.261 & 0.321 & \rev{0.224} \\

\midrule

% ==================== MiniLM ====================

\multirow{12}{*}{MiniLM}
& \Sw& GoEmotions
& 5.432 & 0.0424 & \cellcolor{blue!8}\textbf{0.683} & 0.376 & 0.324 & \rev{0.359} \\
& \Sw& MELD
& 5.641 & 0.0441 & \cellcolor{blue!8}\textbf{0.704} & 0.317 & 0.264 & \rev{0.295} \\
& \Sw& DailyDialog
& 5.267 & 0.0411 & \cellcolor{blue!8}\textbf{0.684} & 0.210 & 0.282 & \rev{0.196} \\
& \Sw& IEMOCAP
& 4.805 & 0.0375 & \cellcolor{blue!8}\textbf{0.719} & 0.265 & 0.319 & \rev{0.261} \\

& \Cw & GoEmotions
& 8.519 & 0.0666 & \cellcolor{blue!8}\textbf{0.701} & 0.095 & 0.098 & \rev{0.082} \\
& \Cw & MELD
& 7.961 & 0.0622 & \cellcolor{blue!8}\textbf{0.719} & 0.312 & 0.269 & \rev{0.308} \\
& \Cw & DailyDialog
& 8.983 & 0.0702 & \cellcolor{blue!8}\textbf{0.637} & 0.212 & 0.246 & \rev{0.208} \\
& \Cw & IEMOCAP
& 7.123 & 0.0557 & \cellcolor{blue!8}\textbf{0.688} & 0.234 & 0.314 & \rev{0.249} \\

& \Dw & GoEmotions
& 4.994 & 0.0390 & \cellcolor{blue!8}\textbf{0.866} & 0.071 & 0.074 & \rev{0.070} \\
& \Dw & MELD
& 5.046 & 0.0394 & \cellcolor{blue!8}\textbf{0.821} & 0.342 & 0.299 & \rev{0.324} \\
& \Dw & DailyDialog
& 5.645 & 0.0441 & \cellcolor{blue!8}\textbf{0.761} & 0.228 & 0.239 & \rev{0.217} \\
& \Dw & IEMOCAP
& 4.821 & 0.0377 & \cellcolor{blue!8}\textbf{0.846} & 0.203 & 0.290 & \rev{0.197} \\

\midrule

% ==================== RoBERTa ====================

\multirow{12}{*}{RoBERTa}
& \Sw& GoEmotions
& 7.216 & 0.0564 & 0.629 & \cellcolor{blue!8}\textbf{0.434} & \cellcolor{blue!8}\textbf{0.370} & \rev{0.419} \\
& \Sw& MELD
& 6.934 & 0.0542 & 0.636 & \cellcolor{blue!8}\textbf{0.341} & \cellcolor{blue!8}\textbf{0.296} & \rev{0.315} \\
& \Sw& DailyDialog
& 6.495 & 0.0507 & 0.624 & \cellcolor{blue!8}\textbf{0.228} & \cellcolor{blue!8}\textbf{0.288} & \rev{0.207} \\
& \Sw& IEMOCAP
& 4.856 & 0.0379 & \cellcolor{blue!8}\textbf{0.644} & \cellcolor{blue!8}\textbf{0.266} & \cellcolor{blue!8}\textbf{0.342} & \rev{0.267} \\

& \Cw & GoEmotions
& 14.441 & 0.1128 & 0.481 & \cellcolor{blue!8}\textbf{0.156} & \cellcolor{blue!8}\textbf{0.158} & \rev{0.132} \\
& \Cw & MELD
& 12.640 & 0.0988 & 0.536 & \cellcolor{blue!8}\textbf{0.353} & \cellcolor{blue!8}\textbf{0.320} & \rev{0.353} \\
& \Cw & DailyDialog
& 12.370 & 0.0966 & 0.473 & \cellcolor{blue!8}\textbf{0.237} & \cellcolor{blue!8}\textbf{0.271} & \rev{0.228} \\
& \Cw & IEMOCAP
& 7.595 & 0.0593 & 0.530 & \cellcolor{blue!8}\textbf{0.341} & \cellcolor{blue!8}\textbf{0.372} & \rev{0.287} \\

& \Dw & GoEmotions
& 8.173 & 0.0639 & 0.651 & \cellcolor{blue!8}\textbf{0.103} & \cellcolor{blue!8}\textbf{0.096} & \rev{0.090} \\
& \Dw & MELD
& 7.665 & 0.0599 & 0.698 & \cellcolor{blue!8}\textbf{0.399} & \cellcolor{blue!8}\textbf{0.345} & \rev{0.393} \\
& \Dw & DailyDialog
& 9.246 & 0.0722 & 0.602 & \cellcolor{blue!8}\textbf{0.252} & \cellcolor{blue!8}\textbf{0.271} & \rev{0.250} \\
& \Dw & IEMOCAP
& 7.310 & 0.0571 & 0.673 & \cellcolor{blue!8}\textbf{0.288} & \cellcolor{blue!8}\textbf{0.328} & \rev{0.250} \\

\bottomrule
\end{tabular*}
\end{table*}

Table~\ref{tab:geometry_full} reports the complete geometric analysis across representation objectives, datasets, and encoder backbones. The updated intrinsic-dimensionality estimates remain substantially below the 128-dimensional ambient space across all settings. \rev{The 1-NN column is the score reported as geodesic F1 in an earlier version: that probe attached each test point to its nearest training point and returned the label of the training point closest to it in graph distance, which is the attachment point itself, so it is identical to Euclidean 1-NN classification in all 48 settings. With the vote size matched to the Euclidean probe ($k=15$), geodesic F1 is below Euclidean $k$NN F1 on average in every dataset (Appendix~\ref{app:rebuttal_geo}), so manifold-aware neighborhoods provide no benefit in these spaces.}

\section{Detailed Temporal Structure Across Encoder Backbones}
\label{app:temporal_geometry}

We evaluate temporal structure using chronological-direction accuracy, within-dialogue shuffled controls, reversed trajectories, directional coherence, latent displacement--position association, and next-step forecasting. Across all four backbones, the clearest chronological signal occurs on DailyDialog, where accuracy remains approximately $0.56$--$0.60$ across representation objectives while shuffled controls remain near chance. MELD and IEMOCAP show substantially weaker directional separation. Directional coherence is consistently negative, while displacement--position associations and forecasting gains vary across datasets and representations. The complete results are reported in Table~\ref{tab:temporal_full}.

\begin{table*}[t]
\centering
\small
\caption{\textbf{Complete temporal structure analysis across encoder backbones.}
Chron. denotes chronological-direction accuracy. Shuffle denotes the within-dialogue shuffled control. Rev. denotes the reversed-trajectory condition. $\Delta_{\mathrm{chance}}$ denotes chronological accuracy above chance. Coherence measures local directional alignment. $\rho$ measures the association between latent displacement and chronological position. Forecast denotes next-step forecasting performance, and $\Delta_{\mathrm{forecast}}$ denotes the difference between real and shuffled forecasting performance. Best values across encoder backbones for each representation--dataset combination are highlighted in light pink. For Shuffle and Rev., values closest to chance are highlighted. \rev{Rev.\ closely matches Chron.\ in every setting, so it is not informative as a null; the within-dialogue shuffle is the appropriate control.}}
\label{tab:temporal_full}
\resizebox{\textwidth}{!}{%
\begin{tabular}{lllrrrrrrrr}
\toprule
Backbone & Representation & Dataset &
Chron. & Shuffle & Rev. & $\Delta_{\mathrm{chance}}$ &
Coherence & $\rho$ & Forecast & $\Delta_{\mathrm{forecast}}$ \\
\midrule

% ==================== BERT ====================

\multirow{9}{*}{BERT}
& \Sw& MELD
& 0.5022 & \cellcolor{purple!8}\textbf{0.5023} & \cellcolor{purple!8}\textbf{0.5011} & 0.0022
& -0.4601 & 0.0540 & 0.1222 & 0.0098 \\
& \Sw& DailyDialog
& 0.5825 & \cellcolor{purple!8}\textbf{0.5032} & 0.5836 & 0.0825
& -0.5440 & 0.0367 & 0.1426 & 0.0075 \\
& \Sw& IEMOCAP
& 0.5031 & \cellcolor{purple!8}\textbf{0.5009} & \cellcolor{purple!8}\textbf{0.5044} & 0.0031
& -0.4934 & 0.0393 & 0.2423 & 0.0503 \\
& \Cw & MELD
& 0.5068 & \cellcolor{purple!8}\textbf{0.4906} & \cellcolor{purple!8}\textbf{0.5048} & 0.0068
& -0.4109 & 0.0857 & 0.1524 & 0.0283 \\
& \Cw & DailyDialog
& \cellcolor{purple!8}\textbf{0.5992} & \cellcolor{purple!8}\textbf{0.4994} & 0.5988 & \cellcolor{purple!8}\textbf{0.0992}
& -0.4411 & \cellcolor{purple!8}\textbf{0.0834} & \cellcolor{purple!8}\textbf{0.1616} & 0.0011 \\
& \Cw & IEMOCAP
& \cellcolor{purple!8}\textbf{0.5160} & \cellcolor{purple!8}\textbf{0.4935} & 0.5159 & \cellcolor{purple!8}\textbf{0.0160}
& -0.4345 & 0.0386 & \cellcolor{purple!8}\textbf{0.3288} & \cellcolor{purple!8}\textbf{0.1039} \\
& \Dw & MELD
& 0.5035 & \cellcolor{purple!8}\textbf{0.5009} & \cellcolor{purple!8}\textbf{0.5002} & 0.0035
& -0.3987 & 0.0880 & 0.1346 & 0.0188 \\
& \Dw & DailyDialog
& 0.5856 & 0.5081 & 0.5848 & 0.0856
& -0.4501 & 0.0685 & 0.1436 & 0.0118 \\
& \Dw & IEMOCAP
& 0.5104 & \cellcolor{purple!8}\textbf{0.4982} & 0.5099 & 0.0104
& -0.4487 & 0.0308 & 0.2802 & 0.0735 \\

\midrule

% ==================== DistilBERT ====================

\multirow{9}{*}{DistilBERT}
& \Sw & MELD
& 0.4881 & 0.5063 & 0.4853 & -0.0119
& -0.4603 & 0.0443 & 0.1329 & 0.0109 \\
& \Sw & DailyDialog
& \cellcolor{purple!8}\textbf{0.5857} & 0.4963 & 0.5862 & \cellcolor{purple!8}\textbf{0.0857}
& -0.5421 & 0.0410 & 0.1407 & 0.0048 \\
& \Sw& IEMOCAP
& \cellcolor{purple!8}\textbf{0.5118} & 0.4919 & 0.5122 & \cellcolor{purple!8}\textbf{0.0118}
& -0.4881 & \cellcolor{purple!8}\textbf{0.0476} & 0.2340 & 0.0430 \\
& \Cw & MELD
& 0.5119 & 0.5147 & 0.5133 & 0.0119
& -0.3972 & 0.0699 & 0.1401 & 0.0122 \\
& \Cw & DailyDialog
& 0.5843 & 0.5007 & 0.5853 & 0.0843
& -0.4309 & 0.0736 & 0.1580 & 0.0065 \\
& \Cw & IEMOCAP
& 0.5100 & 0.4979 & \cellcolor{purple!8}\textbf{0.5070} & 0.0100
& -0.4228 & 0.0396 & 0.2881 & 0.0636 \\
& \Dw & MELD
& \cellcolor{purple!8}\textbf{0.5077} & 0.4839 & 0.5063 & \cellcolor{purple!8}\textbf{0.0077}
& -0.4070 & 0.0864 & 0.1387 & \cellcolor{purple!8}\textbf{0.0344} \\
& \Dw & DailyDialog
& 0.5833 & \cellcolor{purple!8}\textbf{0.5047} & 0.5823 & 0.0833
& -0.4637 & \cellcolor{purple!8}\textbf{0.0702} & 0.1349 & -0.0013 \\
& \Dw & IEMOCAP
& \cellcolor{purple!8}\textbf{0.5115} & 0.4946 & 0.5096 & \cellcolor{purple!8}\textbf{0.0115}
& -0.4474 & 0.0370 & 0.2462 & 0.0378 \\

\midrule

% ==================== MiniLM ====================

\multirow{9}{*}{MiniLM}
& \Sw& MELD
& 0.5244 & 0.4895 & 0.5216 & 0.0244
& \cellcolor{purple!8}\textbf{-0.4458} & 0.0342 & 0.1047 & 0.0093 \\
& \Sw& DailyDialog
& 0.5823 & 0.5061 & \cellcolor{purple!8}\textbf{0.5813} & 0.0823
& \cellcolor{purple!8}\textbf{-0.5314} & 0.0350 & 0.1361 & \cellcolor{purple!8}\textbf{-0.0000} \\
& \Sw& IEMOCAP
& 0.5051 & 0.4961 & 0.5047 & 0.0051
& \cellcolor{purple!8}\textbf{-0.4780} & 0.0293 & 0.1871 & 0.0223 \\
& \Cw & MELD
& 0.5105 & 0.5105 & 0.5189 & 0.0105
& \cellcolor{purple!8}\textbf{-0.3735} & 0.0777 & 0.1095 & 0.0004 \\
& \Cw & DailyDialog
& 0.5877 & 0.4993 & \cellcolor{purple!8}\textbf{0.5848} & 0.0877
& \cellcolor{purple!8}\textbf{-0.3985} & 0.0737 & 0.1511 & 0.0105 \\
& \Cw & IEMOCAP
& 0.5156 & 0.5036 & 0.5111 & 0.0156
& \cellcolor{purple!8}\textbf{-0.3974} & 0.0271 & 0.2270 & 0.0321 \\
& \Dw & MELD
& 0.4895 & 0.5077 & 0.4881 & -0.0105
& \cellcolor{purple!8}\textbf{-0.3723} & 0.0865 & 0.0925 & 0.0013 \\
& \Dw & DailyDialog
& 0.5602 & 0.4865 & \cellcolor{purple!8}\textbf{0.5607} & 0.0602
& -0.4101 & 0.0566 & 0.1306 & -0.0003 \\
& \Dw & IEMOCAP
& 0.5017 & 0.5021 & \cellcolor{purple!8}\textbf{0.5017} & 0.0017
& -0.4045 & 0.0096 & 0.1456 & 0.0109 \\

\midrule

% ==================== RoBERTa ====================

\multirow{9}{*}{RoBERTa}
& \Sw& MELD
& \cellcolor{purple!8}\textbf{0.5398} & 0.4867 & 0.5356 & \cellcolor{purple!8}\textbf{0.0398}
& -0.4587 & 0.0458 & 0.1297 & 0.0002 \\
& \Sw& DailyDialog
& 0.5843 & 0.5012 & 0.5833 & 0.0843
& -0.5409 & \cellcolor{purple!8}\textbf{0.0484} & 0.1397 & 0.0077 \\
& \Sw& IEMOCAP
& 0.5085 & 0.4961 & 0.5081 & 0.0085
& -0.4988 & 0.0422 & 0.2177 & 0.0327 \\
& \Cw & MELD
& \cellcolor{purple!8}\textbf{0.5230} & 0.5091 & 0.5203 & \cellcolor{purple!8}\textbf{0.0230}
& -0.4048 & 0.0821 & 0.1616 & \cellcolor{purple!8}\textbf{0.0286} \\
& \Cw & DailyDialog
& 0.5848 & 0.5057 & \cellcolor{purple!8}\textbf{0.5848} & \cellcolor{purple!8}\textbf{0.0848}
& -0.4531 & 0.0726 & 0.1533 & 0.0067 \\
& \Cw & IEMOCAP
& 0.5107 & 0.4994 & 0.5133 & 0.0107
& -0.4406 & \cellcolor{purple!8}\textbf{0.0419} & \cellcolor{purple!8}\textbf{0.2897} & 0.0684 \\
& \Dw & MELD
& 0.4979 & 0.4839 & 0.4937 & -0.0021
& -0.3765 & \cellcolor{purple!8}\textbf{0.0904} & 0.1163 & -0.0055 \\
& \Dw & DailyDialog
& 0.5656 & \cellcolor{purple!8}\textbf{0.4958} & 0.5646 & 0.0656
& -0.4298 & 0.0522 & \cellcolor{purple!8}\textbf{0.1516} & 0.0100 \\
& \Dw & IEMOCAP
& 0.4946 & 0.5032 & 0.4994 & -0.0054
& -0.4258 & 0.0200 & 0.2164 & 0.0254 \\

\bottomrule
\end{tabular}%
}
\end{table*}

Furthermore the reversed-trajectory condition is a diagnostic rather than an independent temporal null. Because trajectory reversal changes each displacement from $\Delta z_t$ to $-\Delta z_t$, the directional probe and coherence statistic preserve their attainable structure under reversal. Thus, agreement between chronological and reversed conditions should not be interpreted as evidence for an absolute past-to-future orientation.

\subsection{Transition Structure and Antecedent--Emotion Analysis}
\label{app:transition_structure}

We compare adjacent, non-adjacent within-dialogue, and cross-dialogue latent pairs, together with forward and backward displacement predictability. Adjacent pairs are generally closer than non-adjacent and cross-dialogue pairs for Continuous and Dynamic representations, with the clearest local contraction on MELD and IEMOCAP. Directional predictability is weak on MELD and DailyDialog and strongest on IEMOCAP, while forward--backward asymmetries remain small ($0.009$--$0.017$). Antecedent--emotion gains over the matched control are likewise modest, providing evidence for local transition structure without a strong universal directional encoding.

\begin{table}[t]
\centering
\scriptsize
\setlength{\tabcolsep}{3.5pt}
\caption{\textbf{Latent transition structure across representations and datasets.}
Adj. and Non-adj. denote within-dialogue adjacent and non-adjacent latent distances. Cross denotes cross-dialogue distance. Fwd. and Bwd. measure directional predictability, and Asym. is their difference.}
\label{tab:transition_geometry}
\begin{tabular}{llrrrrrr}
\toprule
Rep. & Dataset & Adj. & Non-adj. & Cross & Fwd. & Bwd. & Asym. \\
\midrule
\Sw& MELD & 16.674 & 17.355 & 17.897 & -0.022 & -0.032 & 0.010 \\
\Sw& DailyDialog & \cellcolor{green!10}$\mathbf{17.613}$ & \cellcolor{green!10}$\mathbf{16.992}$ & \cellcolor{green!10}$\mathbf{17.931}$ & 0.001 & -0.002 & \cellcolor{green!10}$\mathbf{0.003}$ \\
\Sw& IEMOCAP & \cellcolor{green!10}$\mathbf{16.970}$ & 17.457 & 18.038 & \cellcolor{green!10}$\mathbf{0.086}$ & \cellcolor{green!10}$\mathbf{0.077}$ & 0.009 \\
\midrule
\Cw & MELD & \cellcolor{green!10}$\mathbf{1.404}$ & \cellcolor{green!10}$\mathbf{1.551}$ & \cellcolor{green!10}$\mathbf{1.610}$ & -0.043 & -0.039 & -0.004 \\
\Cw & DailyDialog & 1.061 & 1.140 & 1.265 & -0.008 & -0.007 & \cellcolor{green!10}$\mathbf{0.000}$ \\
\Cw & IEMOCAP & 1.239 & 1.319 & 1.373 & \cellcolor{green!10}$\mathbf{0.122}$ & \cellcolor{green!10}$\mathbf{0.105}$ & 0.017 \\
\midrule
\Dw & MELD & 12.206 & 13.442 & 13.781 & -0.016 & -0.016 & \cellcolor{green!10}$\mathbf{-0.000}$ \\
\Dw & DailyDialog & \cellcolor{green!10}$\mathbf{8.933}$ & \cellcolor{green!10}$\mathbf{9.335}$ & \cellcolor{green!10}$\mathbf{10.379}$ & -0.003 & -0.002 & -0.002 \\
\Dw & IEMOCAP & 11.128 & 11.677 & 12.113 & \cellcolor{green!10}$\mathbf{0.097}$ & \cellcolor{green!10}$\mathbf{0.080}$ & 0.017 \\
\bottomrule
\end{tabular}
\end{table}

\subsection{Transition and Temporal Diagnostics}
\label{app:transition_diagnostics}

\begin{figure}[t]
    \centering
    \includegraphics[width=\columnwidth]{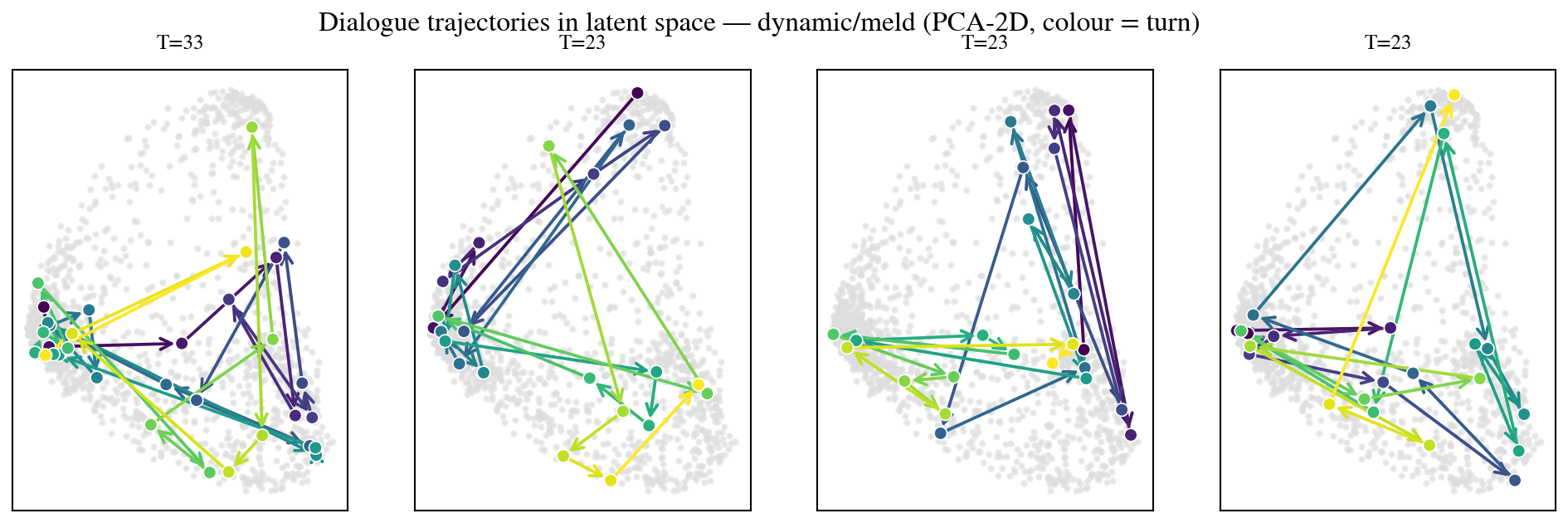}
    \caption{\textbf{Latent dialogue trajectories.} Representative Dynamic trajectories from BERT on MELD, projected onto the first two principal components, with arrows indicating conversational progression. \rev{Like Figure~\ref{fig:manifold_density_bert}, this two-dimensional view is illustrative only.}}
    \label{fig:temporal_trajectories}
\end{figure}

\begin{figure}[t]
    \centering
    \begin{subfigure}[t]{0.48\columnwidth}
        \centering
        \includegraphics[width=\linewidth]{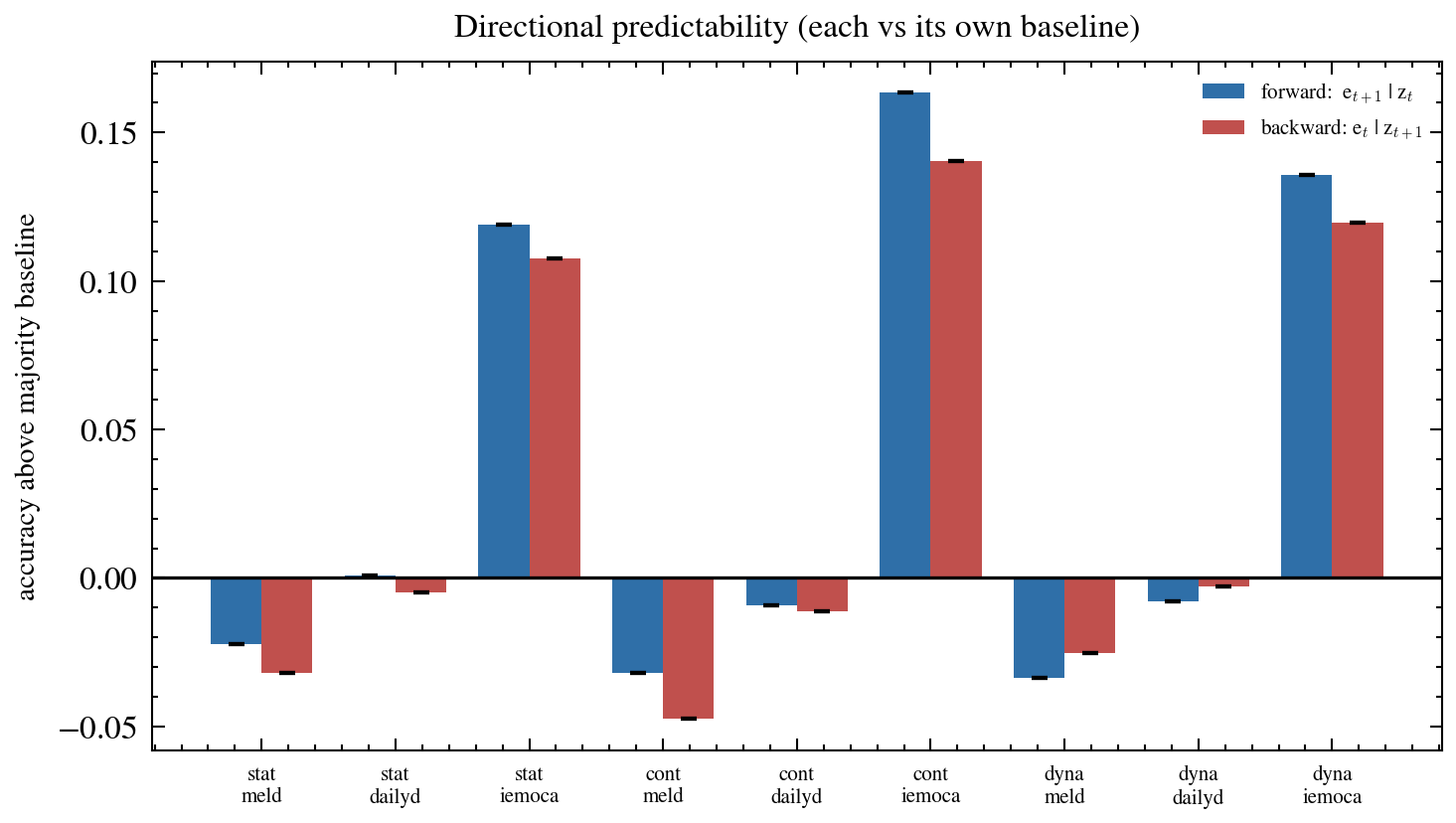}
        \caption{Directional predictability.}
        \label{fig:app_directional_predictability}
    \end{subfigure}
    \hfill
    \begin{subfigure}[t]{0.48\columnwidth}
        \centering
        \includegraphics[width=\linewidth]{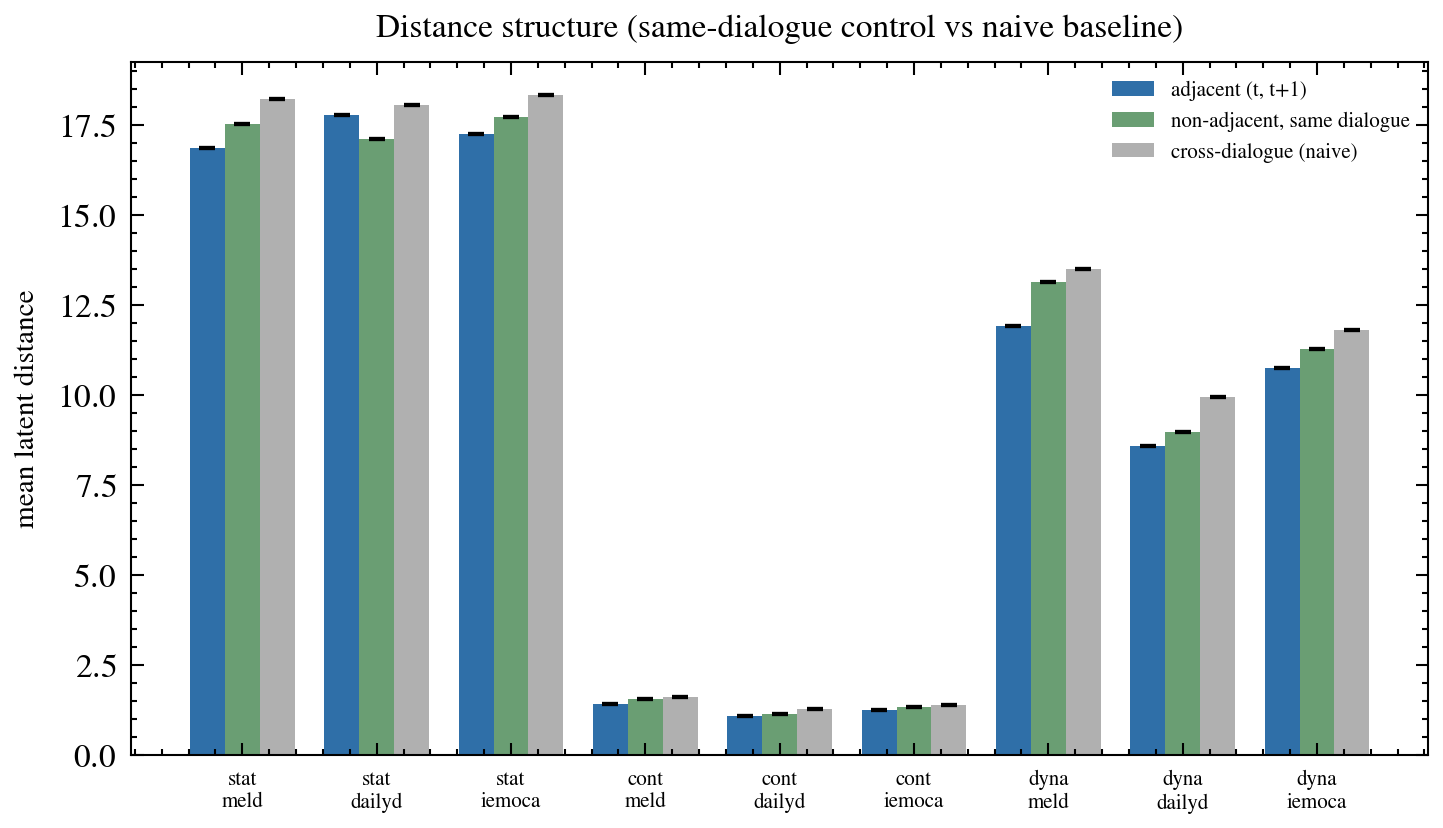}
        \caption{Distance structure.}
        \label{fig:app_distance_structure}
    \end{subfigure}
    \caption{\textbf{Transition diagnostics.}
    Directional predictability and latent-distance structure across representation objectives and dialogue datasets.}
    \label{fig:transition_diagnostics}
\end{figure}

\begin{wrapfigure}{r}{0.32\columnwidth}
    \centering
    \includegraphics[width=0.32\columnwidth]{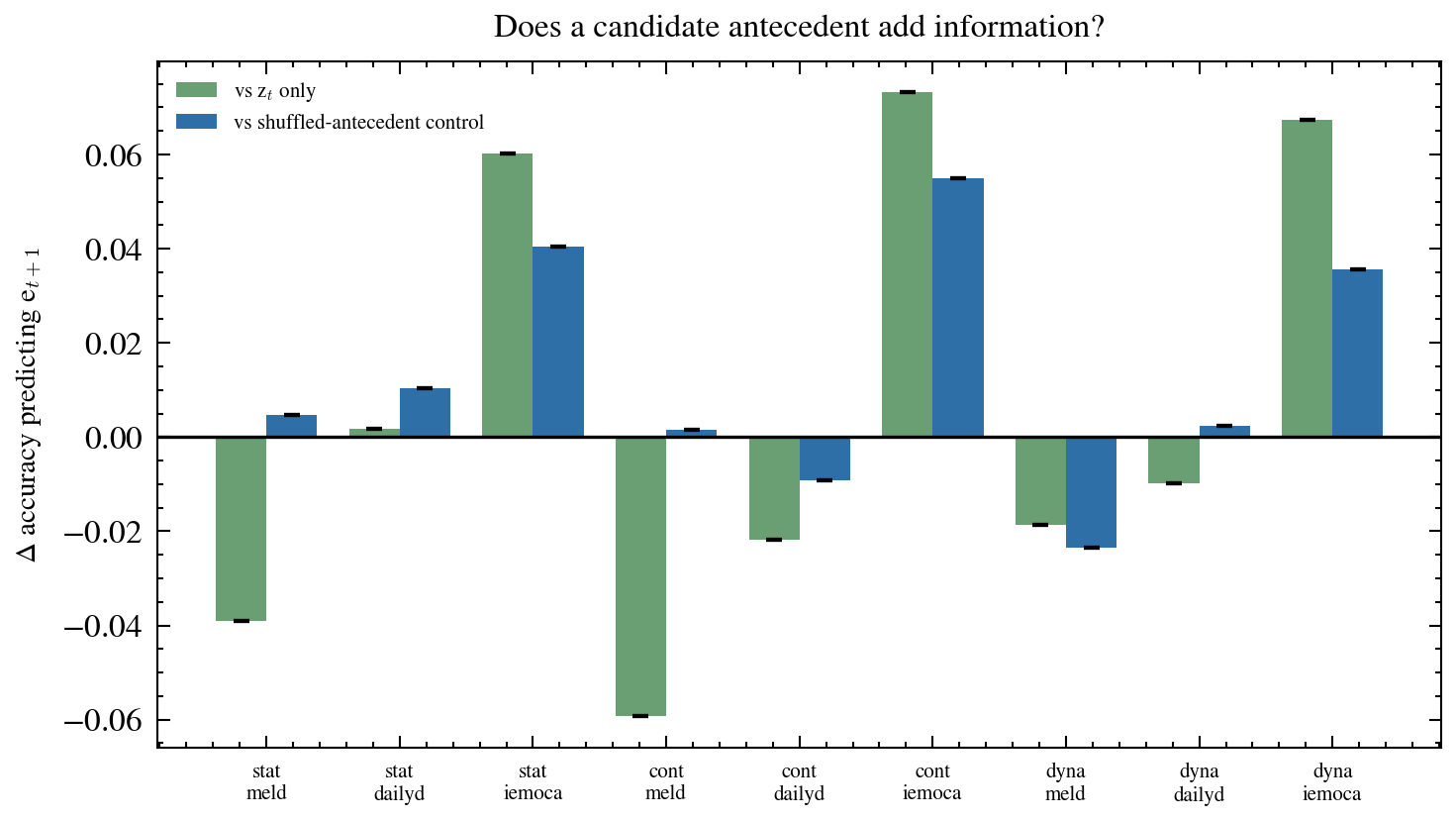}
    \caption{Transition antecedent gain for BERT.}
    \label{fig:app_antecedent_gain}
\end{wrapfigure}

\begin{figure}[t]
    \centering
    \includegraphics[width=\linewidth]{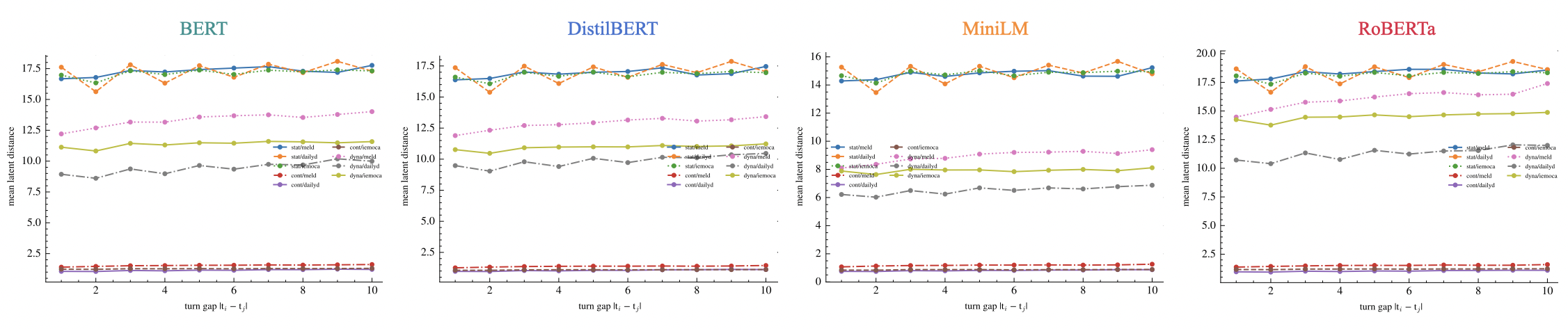}
    \caption{Latent drift across all models.}
    \label{fig:app_latent_drift}
\end{figure}

We use complementary diagnostics to distinguish local latent structure from directional and antecedent-specific effects. Figure~\ref{fig:transition_diagnostics} summarizes directional predictability and distance structure, while Figure~\ref{fig:app_antecedent_gain} shows antecedent gains for BERT and Figure \ref{fig:app_latent_drift} shows latent drift across all models.

Directional predictability is strongest on IEMOCAP, while MELD and DailyDialog remain close to their within-setting baselines. Forward-backward asymmetries are small, indicating that predictive transition structure is largely symmetric rather than strongly directional. Adjacent utterances are generally closer than non-adjacent same-dialogue pairs, although this ordering is not universal. Cross-dialogue distances are consistently larger but provide a weaker control because they do not preserve dialogue context.

Antecedent information provides its clearest incremental gain on IEMOCAP, with gains of approximately $+0.043$, $+0.050$, and $+0.038$ for State, Continuous, and Dynamic, respectively. On MELD, negative raw gains largely disappear under the shuffled-antecedent control, indicating that they should not be interpreted as evidence against antecedent information. Latent distance also varies systematically with conversational separation, supporting structured temporal organization. However, raw distances are not directly comparable across representations because their latent scales differ.

Together, these diagnostics support local and temporally structured latent organization, with modest antecedent contributions and limited evidence for directional asymmetry. The results therefore favor an interpretation in terms of persistence and structured temporal variation rather than a universal directed mechanism.

\begin{comment}
\begin{figure}[t]
    \centering
    \begin{subfigure}[t]{0.48\columnwidth}
        \centering
        \includegraphics[width=\linewidth]{figs/transition_antecedent_gain_bert.png}
        \caption{Antecedent contribution.}
        \label{fig:app_antecedent_gain}
    \end{subfigure}
    \hfill
    \begin{subfigure}[t]{0.48\columnwidth}
        \centering
        \includegraphics[width=\linewidth]{figs/distance_vs_gap_bert.png}
        \caption{Latent drift.}
        \label{fig:app_latent_drift}
    \end{subfigure}
    \caption{\textbf{Antecedent and temporal diagnostics.}
    Incremental antecedent information and latent distance as a function of conversational separation.}
    \label{fig:temporal_diagnostics}
\end{figure}
\end{comment}

\subsection{Dimensionality and Variance Compression}
\label{app:geometry_sweeps}

\begin{figure}[t]
    \centering
    \includegraphics[width=0.80\columnwidth]{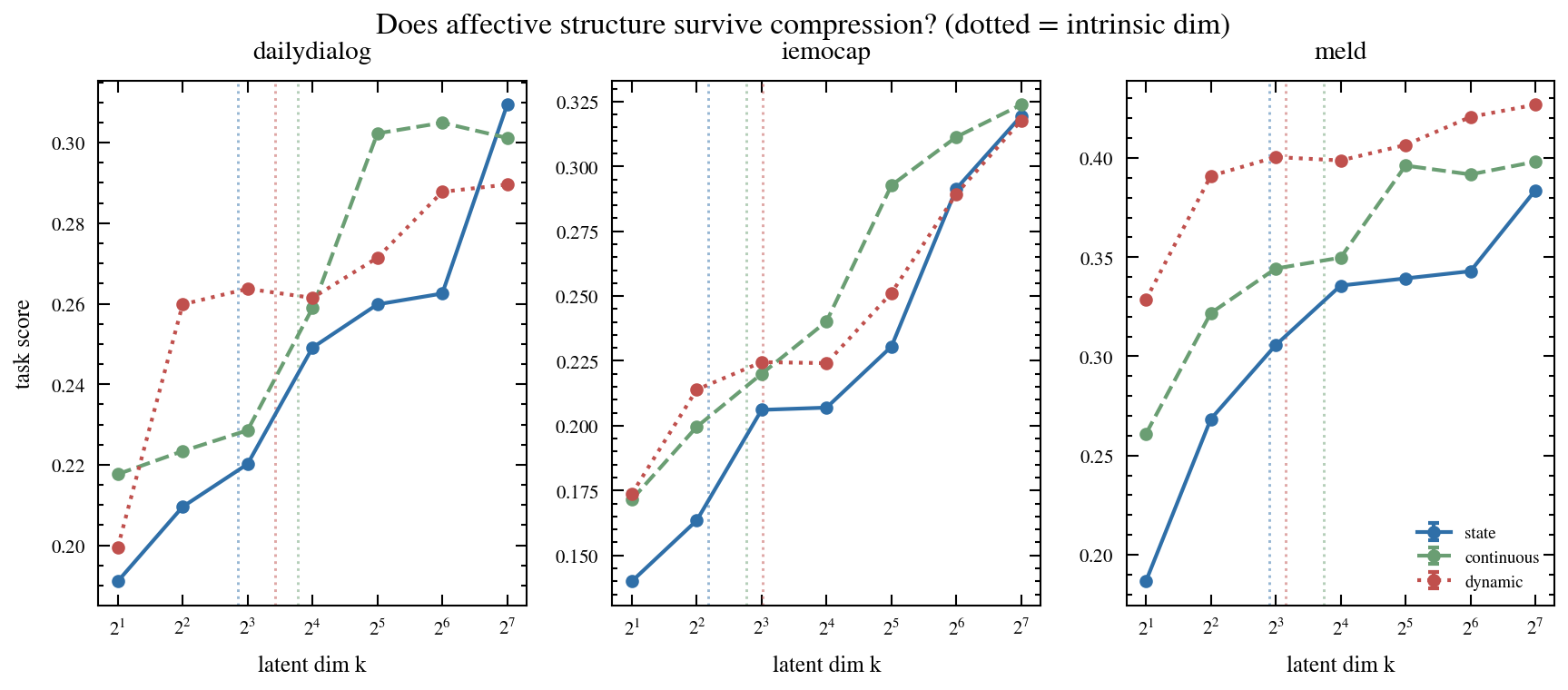}
    \caption{\textbf{Task performance across retained dimensions.}
    Task performance as the dimensionality of the retained representation increases.}
    \label{fig:score_sweep}
\end{figure}

\begin{figure}[t]
    \centering
    \includegraphics[width=\linewidth]{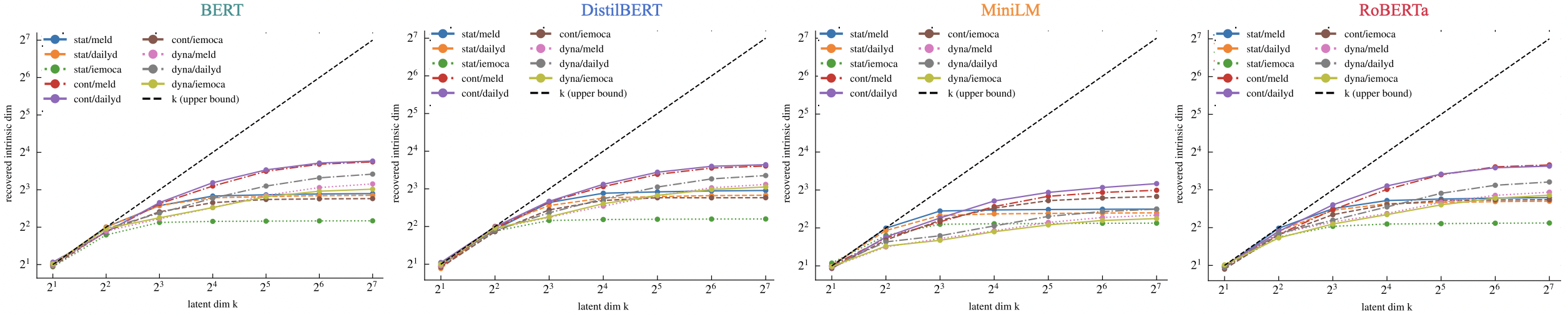}
    \caption{Intrinsic dimensionality for all models. Intrinsic dimension saturates once k exceeds it.}
    \label{fig:app_id_sweep}
\end{figure}

\begin{figure}[t]
    \centering
    \includegraphics[width=\linewidth]{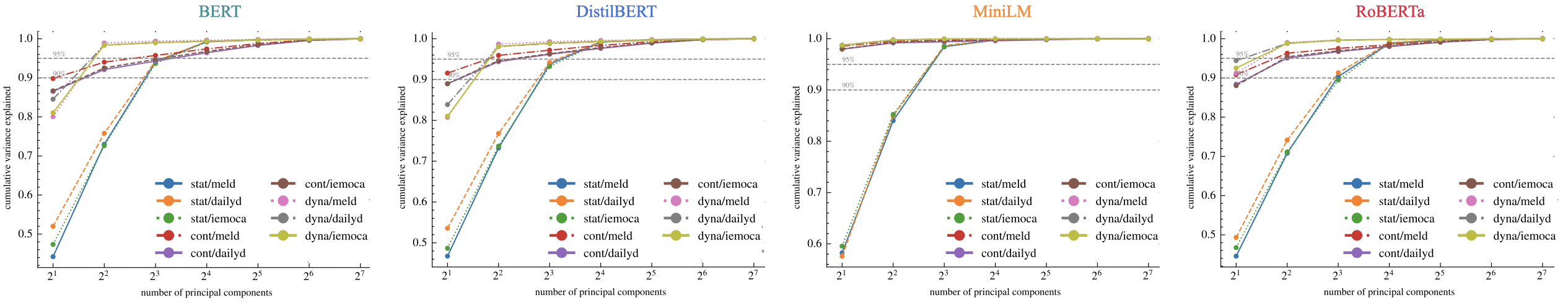}
    \caption{Cumulative variance across all models. This shows how many coordinates does the space actually use?}
    \label{fig:app_variance_sweep}
\end{figure}

We vary the retained dimensionality over
$k \in \{2,4,8,16,32,64,128\}$ to characterize how intrinsic dimensionality and variance evolve with representation size. Figure~\ref{fig:app_id_sweep} and Figure\ref{fig:app_variance_sweep} reports the corresponding trends for all models.
Intrinsic dimensionality rises rapidly at low $k$ and then saturates. At $k=128$, State reaches approximately $7.2$--$7.5$ dimensions on MELD and DailyDialog and $4.5$ on IEMOCAP. Dynamic reaches $8.9$--$10.7$ dimensions on MELD and DailyDialog, while Continuous reaches $13.4$ and $13.6$, respectively.
Variance is similarly concentrated in a small number of dimensions. State exceeds $94\%$ cumulative variance by $k=8$ on MELD and DailyDialog, while Dynamic exceeds $98\%$ on MELD by $k=4$. Continuous is more distributed, reaching approximately $99\%$ on MELD at $k=32$ and $98.3\%$ on DailyDialog. Thus, both intrinsic dimensionality and variance stabilize substantially before the full 128-dimensional representation is retained.

\begin{comment}
\begin{figure}[t]
    \centering
    \begin{subfigure}[t]{0.48\columnwidth}
        \centering
        \includegraphics[width=\linewidth]{figs/dim_sweep_intrinsic_bert.png}
        \caption{Intrinsic dimensionality.}
        \label{fig:app_id_sweep}
    \end{subfigure}
    \hfill
    \begin{subfigure}[t]{0.48\columnwidth}
        \centering
        \includegraphics[width=\linewidth]{figs/variance_explained_bert.png}
        \caption{Cumulative variance.}
        \label{fig:app_variance_sweep}
    \end{subfigure}
    \caption{\textbf{Dimensionality and variance compression.}
    Intrinsic dimensionality and cumulative explained variance as the retained dimensionality increases for BERT representations.}
    \label{fig:app_geometry_sweeps}
\end{figure}
\end{comment}

\subsection{Detailed Temporal Direction Analysis}
\label{app:temporal}

We evaluate temporal direction using chronological-direction accuracy relative to a within-dialogue-shuffled control. $\Delta$ denotes the paired difference between chronological and shuffled accuracy. Confidence intervals are computed over the evaluated representation types. For the controlled cross-backbone comparison, all results are reported using seed 42. %the three-seed BERT results are used separately for seed-sensitivity analysis.
%CHECK FOR SEEDS
\begin{table}[t]
\centering
\scriptsize
\caption{Recoverability of temporal direction across datasets and encoder backbones. $\Delta$ is the paired difference between chronological and within-dialogue-shuffled accuracy. Chance is $0.500$ by construction. Intervals are 95\% CIs over the three representations.}
\label{tab:temporal_detailed}
\begin{tabular}{llcc}
\toprule
Backbone & Dataset & $\Delta$ & 95\% CI \\
\midrule
BERT       & MELD        & $+0.006$ & $[-0.016,+0.028]$ \\
           & DailyDialog & $+0.086$ & $[+0.055,+0.116]$ \\
           & IEMOCAP     & $+0.012$ & $[-0.013,+0.038]$ \\
\midrule
DistilBERT & MELD        & $+0.001$ & $[-0.052,+0.054]$ \\
           & DailyDialog & $+0.084$ & $[+0.070,+0.097]$ \\
           & IEMOCAP     & $+0.016$ & $[+0.006,+0.026]$ \\
\midrule
MiniLM     & MELD        & $+0.006$ & $[-0.061,+0.073]$ \\
           & DailyDialog & $+0.079$ & $[+0.060,+0.099]$ \\
           & IEMOCAP     & $+0.007$ & $[-0.009,+0.023]$ \\
\midrule
RoBERTa    & MELD        & $+0.027$ & $[-0.029,+0.083]$ \\
           & DailyDialog & $+0.077$ & $[+0.060,+0.094]$ \\
           & IEMOCAP     & $+0.005$ & $[-0.024,+0.034]$ \\
\bottomrule
\end{tabular}
\end{table}

Across datasets, the temporal-direction effect is concentrated on DailyDialog. All four backbones show positive $\Delta$ values whose 95\% CIs exclude zero, whereas MELD shows no significant effect and IEMOCAP shows only a single uncorrected significant cell (DistilBERT, $p=0.019$), which does not survive correction across the 12 backbone--dataset tests. The consistency across four independently trained encoder architectures supports the reproducibility of the DailyDialog effect.
We do not interpret this result as evidence that affect is temporally organized. DailyDialog contains scripted dialogues with strong positional conventions, such as greetings, exchanges, and closings, so recoverable direction may reflect discourse position or lexical cues rather than emotional dynamics. Its absence on MELD and IEMOCAP is consistent with this interpretation.

\section{Representation-Level Metrics}
\label{app:metrics}

We further quantify properties of the learned representations that are not captured by downstream task performance or geometric measures alone. These metrics characterize state--process organization, information preservation, representational agreement, and complementarity across the three representation objectives.

\subsection{Complete Representation--Task Evaluation}
\label{app:representation_task}

Table~\ref{tab:representation_task_full} reports the complete downstream evaluation across the four encoder backbones and three representation objectives. The evaluation covers \rev{four} complementary tasks that probe different computational uses of the learned representations. \emph{Classification} tests whether the representation preserves information needed to identify the affective category of an utterance. \emph{Regression} evaluates whether continuous affective properties can be recovered from the representation, using $R^2$ as the primary score. \emph{Forecasting} tests whether the representation contains information useful for predicting the affective state of a subsequent utterance. \emph{Editing} evaluates whether the representation can support controlled changes to the affective content\rev{, measured by steerability. Each test latent is moved along the straight path to the centroid of a randomly chosen different class (centroids from training latents); with $s^{*}\in[0,1]$ the first step at which a frozen linear probe predicts the target class, steerability is the mean of $1-s^{*}$ over test points (0 if the target is never reached). Endpoint target attainment is not used because the endpoint coincides with the target centroid, so it mainly reflects whether the probe classifies class centroids correctly. An explainability score (probe faithfulness) is also omitted: under our implementation it reproduced the regression scores on EmoBank and the classification scores on MELD, and so carried no independent information.} Macro-F1 is used for classification and forecasting, \rev{$R^2$ for regression, and steerability for editing}.

Together, these tasks evaluate complementary properties of the representations: affective recognition, continuous affect recovery, temporal prediction, and controllable manipulation. Table~\ref{tab:representation_task_full} reports the seed-42 results for all four encoder backbones to provide a controlled cross-backbone comparison. The results show that performance remains task- and dataset-dependent, with the State, Continuous, and Dynamic representations exhibiting different computational affordances rather than a single representation consistently dominating across all tasks. Ambiguous entropy is reported separately as an ambiguity analysis rather than as one of the four primary downstream tasks.

\begin{table*}[t]
\centering
\caption{\textbf{Complete representation--task evaluation across encoder backbones.}
Primary scores for State, Continuous, and Dynamic representations \rev{(seed 42)}. Macro-F1 is used for classification and forecasting, $R^2$ for regression, \rev{steerability for editing,} and ambiguous entropy for ambiguity analysis.}
\begin{minipage}[t]{0.49\textwidth}
\centering
\scriptsize
\setlength{\tabcolsep}{2.4pt}
\begin{tabular}{llcccc}
\toprule
Backbone & Task & Dataset & State & Cont. & Dyn. \\
\midrule

\multirow{13}{*}{BERT}
& Classification & GoEmotions & \cellcolor{blue!8}$\mathbf{0.473}$ & 0.244 & 0.158 \\
& Classification & MELD & 0.362 & 0.395 & 0.421 \\
& Classification & DailyDialog & 0.270 & 0.290 & 0.278 \\
& Classification & IEMOCAP & 0.389 & \cellcolor{blue!8}$\mathbf{0.489}$ & 0.384 \\
\cmidrule{2-6}
& Regression & EmoBank & 0.316 & \cellcolor{blue!8}$\mathbf{0.387}$ & 0.319 \\
& Regression & IEMOCAP & 0.192 & \cellcolor{blue!8}$\mathbf{0.231}$ & 0.209 \\
\cmidrule{2-6}
& Forecasting & MELD & 0.105 & 0.125 & \cellcolor{blue!8}$\mathbf{0.129}$ \\
& Forecasting & DailyDialog & 0.143 & \cellcolor{blue!8}$\mathbf{0.151}$ & 0.140 \\
& Forecasting & IEMOCAP & 0.292 & \cellcolor{blue!8}$\mathbf{0.408}$ & 0.320 \\
\cmidrule{2-6}
& Editing & MELD & \rev{0.126} & \rev{0.185} & \rev{\cellcolor{blue!8}$\mathbf{0.291}$} \\
& Editing & GoEmotions & \rev{\cellcolor{blue!8}$\mathbf{0.189}$} & \rev{0.064} & \rev{0.054} \\
\cmidrule{2-6}
& Ambiguity & GoEmotions & 1.132 & 1.719 & 1.922 \\

\midrule

\multirow{13}{*}{DistilBERT}
& Classification & GoEmotions & 0.462 & 0.256 & 0.178 \\
& Classification & MELD & 0.358 & 0.383 & 0.406 \\
& Classification & DailyDialog & 0.264 & 0.303 & 0.276 \\
& Classification & IEMOCAP & 0.349 & \cellcolor{blue!8}$\mathbf{0.449}$ & 0.372 \\
\cmidrule{2-6}
& Regression & EmoBank & 0.306 & 0.363 & 0.293 \\
& Regression & IEMOCAP & 0.190 & 0.216 & 0.191 \\
\cmidrule{2-6}
& Forecasting & MELD & 0.109 & 0.117 & \cellcolor{blue!8}$\mathbf{0.124}$ \\
& Forecasting & DailyDialog & 0.140 & \cellcolor{blue!8}$\mathbf{0.147}$ & 0.139 \\
& Forecasting & IEMOCAP & 0.270 & \cellcolor{blue!8}$\mathbf{0.400}$ & 0.300 \\
\cmidrule{2-6}
& Editing & MELD & \rev{0.127} & \rev{0.170} & \rev{\cellcolor{blue!8}$\mathbf{0.272}$} \\
& Editing & GoEmotions & \rev{\cellcolor{blue!8}$\mathbf{0.176}$} & \rev{0.072} & \rev{0.058} \\
\cmidrule{2-6}
& Ambiguity & GoEmotions & 1.189 & 1.700 & 1.892 \\

\bottomrule
\end{tabular}
\end{minipage}
\hfill
\begin{minipage}[t]{0.49\textwidth}
\centering
\scriptsize
\setlength{\tabcolsep}{2.6pt}
\begin{tabular}{lllrcc}
\toprule
Backbone & Task & Dataset & State & Cont. & Dyn. \\
\midrule

\multirow{13}{*}{MiniLM}
& Classification & GoEmotions & 0.364 & 0.147 & 0.071 \\
& Classification & MELD & 0.328 & 0.347 & 0.363 \\
& Classification & DailyDialog & 0.257 & 0.267 & 0.243 \\
& Classification & IEMOCAP & 0.306 & \cellcolor{blue!8}$\mathbf{0.364}$ & 0.270 \\
\cmidrule{2-6}
& Regression & EmoBank & 0.274 & \cellcolor{blue!8}$\mathbf{0.360}$ & 0.265 \\
& Regression & IEMOCAP & 0.173 & \cellcolor{blue!8}$\mathbf{0.203}$ & 0.160 \\
\cmidrule{2-6}
& Forecasting & MELD & 0.096 & \cellcolor{blue!8}$\mathbf{0.104}$ & 0.096 \\
& Forecasting & DailyDialog & 0.136 & \cellcolor{blue!8}$\mathbf{0.143}$ & 0.131 \\
& Forecasting & IEMOCAP & 0.221 & \cellcolor{blue!8}$\mathbf{0.256}$ & 0.172 \\
\cmidrule{2-6}
& Editing & MELD & \rev{0.116} & \rev{0.158} & \rev{\cellcolor{blue!8}$\mathbf{0.187}$} \\
& Editing & GoEmotions & \rev{\cellcolor{blue!8}$\mathbf{0.146}$} & \rev{0.070} & \rev{0.045} \\
\cmidrule{2-6}
& Ambiguity & GoEmotions & 1.340 & 1.934 & 2.222 \\

\midrule

\multirow{13}{*}{RoBERTa}
& Classification & GoEmotions & \cellcolor{blue!8}$\mathbf{0.474}$ & 0.284 & 0.092 \\
& Classification & MELD & 0.363 & \cellcolor{blue!8}$\mathbf{0.428}$ & 0.417 \\
& Classification & DailyDialog & 0.281 & \cellcolor{blue!8}$\mathbf{0.328}$ & 0.270 \\
& Classification & IEMOCAP & 0.356 & \cellcolor{blue!8}$\mathbf{0.429}$ & 0.341 \\
\cmidrule{2-6}
& Regression & EmoBank & 0.328 & \cellcolor{blue!8}$\mathbf{0.413}$ & 0.318 \\
& Regression & IEMOCAP & 0.161 & \cellcolor{blue!8}$\mathbf{0.230}$ & 0.180 \\
\cmidrule{2-6}
& Forecasting & MELD & 0.107 & 0.121 & 0.116 \\
& Forecasting & DailyDialog & 0.137 & \cellcolor{blue!8}$\mathbf{0.155}$ & 0.140 \\
& Forecasting & IEMOCAP & 0.261 & \cellcolor{blue!8}$\mathbf{0.348}$ & 0.253 \\
\cmidrule{2-6}
& Editing & MELD & \rev{0.130} & \rev{0.187} & \rev{\cellcolor{blue!8}$\mathbf{0.222}$} \\
& Editing & GoEmotions & \rev{\cellcolor{blue!8}$\mathbf{0.193}$} & \rev{0.091} & \rev{0.048} \\
\cmidrule{2-6}
& Ambiguity & GoEmotions & \cellcolor{blue!8}$\mathbf{1.113}$ & 1.661 & 2.042 \\

\bottomrule
\end{tabular}
\end{minipage}

\label{tab:representation_task_full}
\end{table*}

Evaluation on IEMOCAP: In the main experiments, IEMOCAP is used only for evaluation and has no official training split. Therefore, for every encoder and representation, classification and next-turn forecasting probes use stratified 5-fold cross-validation with shuffling seeded by the run seed, and the reported score is the mean macro-F1 across folds. All other datasets are evaluated on fixed train/test splits and involve no cross-validation. Utterances whose IEMOCAP annotation is \texttt{xxx} (no annotator agreement) or \texttt{oth} (emotion outside the label set), 2,510 of 10,039, are excluded from categorical evaluation. Classes with fewer utterances than folds cannot be represented in every fold and are also excluded. This removes only \emph{disgust} ($n=2$), leaving six classes: anger ($n=2,952$), neutral ($n=1,708$), joy ($n=1,636$), sadness ($n=1,084$), surprise ($n=107$), and fear ($n=40$). The same exclusion is applied to next-turn targets in forecasting. VAD regression on IEMOCAP uses all 10,039 utterances with unstratified 5-fold cross-validation.

\begin{comment}
    
\begin{table}[t]
\centering
\small
\setlength{\tabcolsep}{5pt}
\caption{\textbf{Pooled State--Dynamics Index across encoder backbones.}
Positive values indicate more process-like organization under the implemented SDI definition.}
\label{tab:sdi_backbone}
\begin{tabular}{lrrrr}
\toprule
Emotion & BERT & DistilBERT & MiniLM & RoBERTa \\
\midrule
Anger     & 0.050 & 0.019 & -0.017 & -0.003 \\
Disgust   & -0.010 & -0.007 & 0.000 & -0.081 \\
Fear      & -0.009 & 0.000 & 0.000 & 0.000 \\
Happiness & -0.017 & -0.026 & 0.026 & -0.026 \\
Joy       & 0.061 & 0.047 & 0.086 & 0.058 \\
Neutral   & 0.005 & -0.003 & -0.014 & 0.003 \\
Sadness   & 0.058 & -0.032 & -0.012 & -0.018 \\
Surprise  & 0.124 & 0.123 & 0.028 & 0.043 \\
\bottomrule
\end{tabular}
\end{table}

\end{comment}

\subsection{State--Dynamics Index}
\label{app:sdi}

The State--Dynamics Index (SDI) measures whether an emotion is more strongly organized as a conversational process or as a relatively stable state. Rather than using overall classification performance, SDI compares the per-class recall of the Dynamic and State representations, allowing the comparison to be made separately for each emotion. A positive value indicates that the emotion is better recovered from the Dynamic representation, suggesting a more process-like organization, whereas a non-positive value indicates that the State representation provides at least as much class-specific information.
\begin{equation}
\mathrm{SDI}(c)
=
\mathrm{recall}_{\mathrm{Dynamic}}(c)
-
\mathrm{recall}_{\mathrm{State}}(c).
\label{eq:sdi}
\end{equation}
Here, recall is used because it measures how reliably instances of emotion $c$ are recovered, without being affected by predictions made on other emotion classes. Thus, SDI directly captures the relative contribution of dynamic versus state-based representations to recognizing each emotion. Values near zero indicate similar recoverability in the two representations, while larger positive or negative values indicate a stronger association with the Dynamic or State representation, respectively.
Table~\ref{tab:sdi_full} reports the complete SDI results across MELD, DailyDialog, and IEMOCAP for all four encoder backbones. The variation across emotions and datasets shows that state--process organization is not uniform across affective categories or encoder architectures.

\begin{table*}[t]
\centering
\scriptsize
\setlength{\tabcolsep}{1pt}

\caption{\textbf{State--Dynamics Index (SDI) across encoder backbones.}
SDI values for each emotion across MELD, DailyDialog, and IEMOCAP. Positive values indicate more process-like organization under the implemented definition. ``--'' denotes an unavailable emotion--dataset combination.}

\label{tab:sdi_full}

\begin{tabular}{lccc ccc ccc ccc}
\toprule
& \multicolumn{3}{c}{\textbf{BERT}}
& \multicolumn{3}{c}{\textbf{DistilBERT}}
& \multicolumn{3}{c}{\textbf{MiniLM}}
& \multicolumn{3}{c}{\textbf{RoBERTa}} \\
\cmidrule(lr){2-4}
\cmidrule(lr){5-7}
\cmidrule(lr){8-10}
\cmidrule(lr){11-13}
Emotion
& MELD & DailyDialog & IEMOCAP
& MELD & DailyDialog & IEMOCAP
& MELD & DailyDialog & IEMOCAP
& MELD & DailyDialog & IEMOCAP \\
\midrule

Anger
& 0.163 & \cellcolor{purple!8}$\mathbf{0.029}$ & -0.055
& \cellcolor{purple!8}$\mathbf{0.183}$ & -0.114 & \cellcolor{purple!8}$\mathbf{-0.012}$
& 0.077 & -0.114 & \cellcolor{purple!8}$\mathbf{-0.012}$
& \cellcolor{purple!8}$\mathbf{0.183}$ & -0.143 & -0.049 \\

Disgust
& -0.050 & -0.071 & \cellcolor{purple!8}$\mathbf{0.000}$
& \cellcolor{purple!8}$\mathbf{0.050}$ & -0.071 & \cellcolor{purple!8}$\mathbf{0.000}$
& \cellcolor{purple!8}$\mathbf{0.000}$ & \cellcolor{purple!8}$\mathbf{0.000}$ & \cellcolor{purple!8}$\mathbf{0.000}$
& -0.100 & -0.143 & \cellcolor{purple!8}$\mathbf{0.000}$ \\

Fear
& \cellcolor{purple!8}$\mathbf{0.000}$ & \cellcolor{purple!8}$\mathbf{0.000}$ & -0.083
& \cellcolor{purple!8}$\mathbf{0.000}$ & \cellcolor{purple!8}$\mathbf{0.000}$ & \cellcolor{purple!8}$\mathbf{0.000}$
& \cellcolor{purple!8}$\mathbf{0.000}$ & \cellcolor{purple!8}$\mathbf{0.000}$ & \cellcolor{purple!8}$\mathbf{0.000}$
& \cellcolor{purple!8}$\mathbf{0.000}$ & \cellcolor{purple!8}$\mathbf{0.000}$ & \cellcolor{purple!8}$\mathbf{0.000}$ \\

Happiness
& -- & -0.023 & --
& -- & -0.026 & --
& -- & \cellcolor{purple!8}$\mathbf{0.026}$ & --
& -- & -0.026 & -- \\

Joy
& \cellcolor{purple!8}$\mathbf{0.190}$ & -- & \cellcolor{purple!8}$\mathbf{0.000}$
& 0.083 & -- & \cellcolor{purple!8}$\mathbf{0.012}$
& \cellcolor{purple!8}$\mathbf{0.256}$ & -- & -0.084
& 0.182 & -- & -0.065 \\

Neutral
& \cellcolor{purple!8}$\mathbf{-0.008}$ & \cellcolor{purple!8}$\mathbf{-0.002}$ & \cellcolor{purple!8}$\mathbf{0.000}$
& -0.013 & \cellcolor{purple!8}$\mathbf{0.001}$ & \cellcolor{purple!8}$\mathbf{0.004}$
& -0.019 & -0.013 & -0.012
& -0.011 & \cellcolor{purple!8}$\mathbf{-0.002}$ & \cellcolor{purple!8}$\mathbf{0.021}$ \\

Sadness
& \cellcolor{purple!8}$\mathbf{0.065}$ & \cellcolor{purple!8}$\mathbf{0.032}$ & \cellcolor{purple!8}$\mathbf{0.095}$
& -0.145 & 0.000 & 0.049
& 0.048 & 0.000 & -0.083
& \cellcolor{purple!8}$\mathbf{0.081}$ & -0.129 & -0.006 \\

Surprise
& 0.012 & \cellcolor{purple!8}$\mathbf{0.229}$ & 0.062
& \cellcolor{purple!8}$\mathbf{0.071}$ & 0.171 & \cellcolor{purple!8}$\mathbf{0.125}$
& 0.036 & 0.143 & -0.094
& -0.012 & 0.171 & -0.031 \\

\bottomrule
\end{tabular}
\end{table*}

\subsection{Information Preservation Across Representations}
\label{app:ipi}

The Information Preservation Index (IPI) summarizes how much affective information remains linearly accessible from a representation across the affective facets supported by each dataset. It combines categorical emotion information, measured by raw macro-F1, and continuous affect information, measured by $R^2$, into a common bounded score. Higher IPI indicates that more of the evaluated affective information is recoverable from the representation, while lower values indicate less information accessible through the linear probe.
\begin{equation}
\mathrm{IPI}(r,D)
=
\frac{1}{|F_D|}
\sum_{f\in F_D} f(r,D),
\qquad
f(r,D)\in
\left\{
F1_{\mathrm{macro}}(r,D),\,
\max(0,R^2(r,D))
\right\}.
\label{eq:ipi}
\end{equation}
Here, $F_D$ denotes the affective facets available for dataset $D$. IPI therefore averages the affective information recoverable across the facets that can be evaluated for a given dataset, rather than relying on a single task. Table~\ref{tab:ipi} reports the complete IPI results across encoder backbones and representation objectives. Bold values indicate the highest IPI across encoder backbones for each representation objective within a given dataset. The results show that the representation retaining the most affective information varies across datasets and objectives, with no single representation consistently dominating across all settings.

\begin{table*}[t]
\centering
\scriptsize
\setlength{\tabcolsep}{5.2pt}
\caption{\textbf{Information Preservation Index (IPI) across encoder backbones.} IPI values for State, Continuous, and Dynamic representations. Bold values indicate the highest IPI across encoder backbones for each representation objective within each dataset.}
\label{tab:ipi}
\begin{tabular}{lccc ccc ccc ccc}
\toprule
& \multicolumn{3}{c}{\textbf{BERT}}
& \multicolumn{3}{c}{\textbf{DistilBERT}}
& \multicolumn{3}{c}{\textbf{MiniLM}}
& \multicolumn{3}{c}{\textbf{RoBERTa}} \\
\cmidrule(lr){2-4}
\cmidrule(lr){5-7}
\cmidrule(lr){8-10}
\cmidrule(lr){11-13}
Dataset
& State & Cont. & Dyn.
& State & Cont. & Dyn.
& State & Cont. & Dyn.
& State & Cont. & Dyn. \\
\midrule

GoEmotions
& 0.461 & 0.243 & 0.174
& 0.437 & \cellcolor{green!10}$\mathbf{0.305}$ & \cellcolor{green!10}$\mathbf{0.225}$
& 0.392 & 0.173 & 0.085
& \cellcolor{green!10}$\mathbf{0.467}$ & 0.261 & 0.150 \\

MELD
& 0.345 & 0.360 & \cellcolor{green!10}$\mathbf{0.390}$
& 0.348 & 0.380 & 0.375
& 0.301 & 0.341 & 0.344
& \cellcolor{green!10}$\mathbf{0.361}$ & \cellcolor{green!10}$\mathbf{0.394}$ & 0.391 \\

EmoBank
& 0.305 & 0.321 & 0.234
& 0.280 & 0.343 & 0.255
& 0.222 & \cellcolor{green!10}$\mathbf{0.363}$ & 0.235
& \cellcolor{green!10}$\mathbf{0.286}$ & 0.352 & \cellcolor{green!10}$\mathbf{0.277}$ \\

IEMOCAP
& \cellcolor{green!10}$\mathbf{0.270}$ & \cellcolor{green!10}$\mathbf{0.318}$ & \cellcolor{green!10}$\mathbf{0.259}$
& 0.238 & 0.295 & 0.253
& 0.219 & 0.241 & 0.181
& 0.234 & 0.291 & 0.237 \\

\bottomrule
\end{tabular}
\end{table*}

Evaluation on IEMOCAP: For IEMOCAP, the categorical facet is computed only on utterances with a canonical emotion label (7,529 of 10,039; \texttt{xxx} and \texttt{oth} are excluded), while the VAD facet uses all 10,039 utterances. IPI is the mean of the two facets.

\subsection{Representation Agreement and Task Affordance}
\label{app:ras_tas}

The Representation Agreement Score (RAS) measures how consistently the three representations produce the same predictions for the same instances. It therefore captures agreement in their downstream decisions rather than similarity in their latent spaces. With $K=3$ representations, RAS is the average pairwise prediction agreement across all instances.
\begin{equation}
\mathrm{RAS}
=
\frac{2}{K(K-1)}
\sum_{i<j}
\frac{1}{N}
\sum_{n}
\mathbb{I}
\left[
\hat{y}_{n}^{(i)}=\hat{y}_{n}^{(j)}
\right],
\qquad K=3.
\label{eq:ras}
\end{equation}
A higher RAS therefore indicates that different representations lead to more consistent decisions, while a lower value indicates greater disagreement in their downstream predictions. Table~\ref{tab:ras} reports the complete results across encoder backbones. RAS is highest on DailyDialog for all four backbones ($0.922$--$0.942$) and lowest on GoEmotions ($0.521$--$0.571$), indicating that the degree of representational agreement varies across datasets.
For BERT, the three-seed RAS values are $0.544$, $0.570$, and $0.566$ for GoEmotions, $0.728$, $0.742$, and $0.738$ for MELD, $0.925$, $0.936$, and $0.941$ for DailyDialog, and $0.673$, $0.674$, and $0.686$ for IEMOCAP. These values are closely aligned with the seed-42 results, with only small differences across representations and datasets, indicating that the observed representation agreement is not strongly sensitive to the random seed.

The Task Affordance Score (TAS) measures how well each representation supports a particular computational task relative to the other representations. Rather than comparing raw scores across different tasks, TAS normalizes the primary task score by the strongest representation for that task, making the value relative to the best available representation within the same setting.
\begin{equation}
\mathrm{TAS}(r,\tau)
=
\frac{\bar{s}(r,\tau)}
{\max_{r'}\bar{s}(r',\tau)},
\label{eq:tas}
\end{equation}
where $\bar{s}(r,\tau)$ is the mean primary score of representation $r$ over the datasets associated with task $\tau$. Thus, TAS equals $1$ for the representation achieving the highest mean task score, with lower values indicating a relative performance gap within that task. Table~\ref{tab:tas} reports the complete seed-42 results across all four encoder backbones. The scores show clear task-specific structure: Continuous is consistently strongest for regression and forecasting, \rev{State is strongest for classification in all four backbones, and editing favours Dynamic for BERT and DistilBERT and State for MiniLM and RoBERTa.} The three-seed BERT analysis gives mean TAS values of $1.000$, $0.973$, and $0.849$ for classification; $0.821$, $1.000$, and $0.847$ for regression; \rev{and} $0.801$, $1.000$, and $0.887$ for forecasting\rev{; for editing with steerability, TAS computed from the three-seed mean scores is $0.981$, $0.781$, and $1.000$}, respectively for State, Continuous, and Dynamic.

\begin{table}[t]
\centering
\scriptsize
\setlength{\tabcolsep}{4pt}
\caption{\textbf{Representation Agreement Score (RAS) across encoder backbones.}}
\label{tab:ras}
\begin{tabular}{lrrrr}
\toprule
Dataset & BERT & DistilBERT & MiniLM & RoBERTa \\
\midrule
GoEmotions  & 0.544 & \cellcolor{blue!8}$\mathbf{0.571}$ & 0.564 & 0.521 \\
MELD        & 0.707 & \cellcolor{blue!8}$\mathbf{0.743}$ & 0.737 & 0.737 \\
DailyDialog & 0.927 & 0.937 & \cellcolor{blue!8}$\mathbf{0.942}$ & 0.922 \\
IEMOCAP     & 0.669 & 0.673 & \cellcolor{blue!8}$\mathbf{0.685}$ & 0.657 \\
\bottomrule
\end{tabular}
\end{table}

\begin{table*}[t]
\centering
\scriptsize
\setlength{\tabcolsep}{5.2pt}

\caption{\textbf{Task Affordance Score (TAS) across encoder backbones.}
Values are normalized within each task under the implemented definition \rev{(seed 42; editing uses steerability)}.}

\label{tab:tas}

\begin{tabular}{lccc ccc ccc ccc}
\toprule
& \multicolumn{3}{c}{\textbf{BERT}}
& \multicolumn{3}{c}{\textbf{DistilBERT}}
& \multicolumn{3}{c}{\textbf{MiniLM}}
& \multicolumn{3}{c}{\textbf{RoBERTa}} \\
\cmidrule(lr){2-4}
\cmidrule(lr){5-7}
\cmidrule(lr){8-10}
\cmidrule(lr){11-13}
Task
& State & Cont. & Dyn.
& State & Cont. & Dyn.
& State & Cont. & Dyn.
& State & Cont. & Dyn. \\
\midrule

Classification
& \cellcolor{green!10}$\mathbf{1.000}$ & 0.949 & 0.831
& \cellcolor{green!10}$\mathbf{1.000}$ & 0.971 & 0.859
& \cellcolor{green!10}$\mathbf{1.000}$ & 0.895 & 0.754
& \cellcolor{green!10}$\mathbf{1.000}$ & 0.997 & 0.761 \\

Regression
& 0.823 & \cellcolor{green!10}$\mathbf{1.000}$ & 0.855
& 0.855 & \cellcolor{green!10}$\mathbf{1.000}$ & 0.836
& 0.793 & \cellcolor{green!10}$\mathbf{1.000}$ & 0.755
& 0.760 & \cellcolor{green!10}$\mathbf{1.000}$ & 0.773 \\

Forecasting
& 0.788 & \cellcolor{green!10}$\mathbf{1.000}$ & 0.860
& 0.783 & \cellcolor{green!10}$\mathbf{1.000}$ & 0.849
& 0.900 & \cellcolor{green!10}$\mathbf{1.000}$ & 0.792
& 0.808 & \cellcolor{green!10}$\mathbf{1.000}$ & 0.816 \\

\rev{Editing}
& \rev{0.910} & \rev{0.722} & \cellcolor{green!10}\rev{$\mathbf{1.000}$}
& \rev{0.920} & \rev{0.733} & \cellcolor{green!10}\rev{$\mathbf{1.000}$}
& \cellcolor{green!10}\rev{$\mathbf{1.000}$} & \rev{0.867} & \rev{0.884}
& \cellcolor{green!10}\rev{$\mathbf{1.000}$} & \rev{0.858} & \rev{0.835} \\

\bottomrule
\end{tabular}
\end{table*}

\subsection{Representation Complementarity Score}
\label{app:rcs}

The capacity-corrected Representation Complementarity Score ($RCS^*$) measures how much additional label-relevant information becomes linearly accessible when the three representation views are combined, beyond what is available from the strongest individual representation. The correction is important because concatenating the representations increases the probe width and can produce a performance gain even when the added dimensions contain no complementary information. $RCS^*$ therefore subtracts a dimension-matched, label-independent control gain from the observed joint-representation gain.
\begin{equation}
\begin{aligned}
RCS^*
&=
\left[
F1_{\mathrm{macro}}\!\left(z^{(1)} \oplus z^{(2)} \oplus z^{(3)}\right)
-
F1_{\mathrm{macro}}\!\left(z^{(i^*)}\right)
\right] \\
&\quad -
\left[
F1_{\mathrm{macro}}\!\left(z^{(i^*)} \oplus \eta\right)
-
F1_{\mathrm{macro}}\!\left(z^{(i^*)}\right)
\right].
\end{aligned}
\label{eq:rcs_corrected}
\end{equation}
Here, $z^{(i^*)}$ is the strongest individual representation and $\eta$ is a label-independent control block with the same added dimensionality as the remaining representation views. The first bracket measures the gain from combining the representations, while the second estimates the gain that can be attributed to increased probe capacity alone. Thus, positive $RCS^*$ indicates additional linearly accessible information beyond the width-matched null, while values near zero indicate little evidence for complementary information after this correction. \rev{The correction does not control for ensembling, that is, for gains obtained by combining any differently trained models; Table~\ref{tab:rcs_seed} adds that control.}

Table~\ref{tab:rcs} reports the complete capacity-corrected results across the four encoder backbones and four datasets. $RCS^*$ is positive in 15 of the 16 backbone--dataset settings; the only negative value occurs for DistilBERT on GoEmotions ($-0.002$). BERT was used as the primary encoder and was evaluated across three random seeds to assess seed sensitivity, while DistilBERT, MiniLM, and RoBERTa were included for the controlled cross-backbone comparison. The table reports seed-42 values for all four backbones.

\begin{table*}[t]
\centering
\scriptsize
\setlength{\tabcolsep}{7pt}

\caption{\textbf{Capacity-corrected Representation Complementarity Score ($RCS^*$) across encoder backbones.} $RCS^*$ measures the additional linearly accessible information obtained from
the concatenated representations relative to the best single representation after correcting for the gain attributable to the dimension-matched shuffled null. Results use seed 42.}

\label{tab:rcs}

\begin{tabular}{lrrrr}
\toprule
Dataset & BERT & DistilBERT & MiniLM & RoBERTa \\
\midrule
GoEmotions  & \cellcolor{blue!8}$\mathbf{0.025}$ & -0.002 & 0.012 & 0.023 \\
MELD        & 0.004 & \cellcolor{blue!8}$\mathbf{0.062}$ & 0.016 & 0.033 \\
DailyDialog & 0.047 & 0.036 & 0.050 & \cellcolor{blue!8}$\mathbf{0.060}$ \\
IEMOCAP     & 0.043 & 0.048 & 0.040 & \cellcolor{blue!8}$\mathbf{0.058}$ \\
\bottomrule
\end{tabular}
\end{table*}

\begin{revblock}
\textbf{Seed-ensemble control.} To test whether $RCS^*$ reflects distinct information carried by each objective or merely the benefit of combining differently trained models, we compare the three objectives with three BERT models trained with the same objective but different seeds (42, 256, 512), scored with the same procedure on identical rows. Because the seed ensembles require a common split for every view, this comparison fixes one split (seed 42; a 70/30 stratified split for IEMOCAP) and uses row-permuted views as the width-matched block, so the State\,+\,Continuous\,+\,Dynamic values differ from Table~\ref{tab:rcs}. Combining the three objectives never yields more complementarity than the best same-objective ensemble, and yields significantly less on GoEmotions and IEMOCAP (Table~\ref{tab:rcs_seed}). The $RCS^*$ gains therefore reflect combining differently trained models rather than distinct emotional information.

\begin{table}[t]
\centering
\scriptsize
\setlength{\tabcolsep}{3pt}
\caption{\textbf{$RCS^*$ of the three objectives versus same-objective seed ensembles (BERT).} 95\% paired, dialogue-clustered bootstrap intervals.}
\label{tab:rcs_seed}
\begin{tabular}{llll}
\toprule
Dataset & \Sw+\Cw+\Dw & Best 3-seed ensemble & Difference \\
\midrule
GoEmotions  & $-0.005$ [$-0.028$, $+0.017$] & \Cw: $+0.056$ [$+0.030$, $+0.079$] & $-0.060$ [$-0.092$, $-0.027$] \\
MELD        & $+0.007$ [$-0.013$, $+0.029$] & \Sw: $+0.030$ [$+0.007$, $+0.052$] & $-0.023$ [$-0.048$, $+0.005$] \\
DailyDialog & $+0.034$ [$-0.016$, $+0.079$] & \Sw: $+0.056$ [$+0.012$, $+0.094$] & $-0.021$ [$-0.064$, $+0.045$] \\
IEMOCAP     & $+0.067$ [$+0.016$, $+0.123$] & \Dw: $+0.126$ [$+0.060$, $+0.197$] & $-0.059$ [$-0.117$, $-0.003$] \\
\bottomrule
\end{tabular}
\end{table}
\end{revblock}

\begin{comment}

Representation $\times$ Task
        $\downarrow$
What information transfers?
        $\downarrow$
Nonlinear Probe Analysis
        $\downarrow$
Is that information hidden from linear access?
        $\downarrow$
Geometric Analysis
        $\downarrow$
How is the information organized?
        $\downarrow$
SDI / IPI
        $\downarrow$
What structure is preserved and how does it vary?
        $\downarrow$
Cross-Backbone Validation
        $\downarrow$
Which findings are architecture-independent?

\end{comment}

%\textcolor{red}{Maybe add explanatory figure here and tighten written content where possible}

%\clearpage
\begin{revblock}
\section{Controls and Additional Analyses}
\label{app:rebuttal}

This appendix reports the controls and analyses added in the revision. All use the splits, seeds, probes, and evaluation code of the main results, except the same-data comparison (Appendix~\ref{app:rebuttal_samedata}), which trains new models on a session-based IEMOCAP split; before running them, we verified that the pipeline reproduces every previously reported value (all 108 cells of the four representation--task matrices, and the linear, $k$NN, and earlier geodesic probe scores) to within $10^{-7}$.

\subsection{Corrected Geodesic Probe}
\label{app:rebuttal_geo}

The earlier geodesic probe attached each test point to its nearest training point and predicted the label of the training point with the smallest graph distance from that anchor; this is the anchor itself, so the probe is Euclidean 1-NN classification (identical predictions in 48 of 48 settings). The earlier $\Delta_{\mathrm{geo}}$ therefore compared $k=1$ with $k=15$, and its dataset-dependent sign follows from $k$ rather than from geodesic structure. The corrected probe votes over the 15 training points closest in geodesic distance on a 10-NN graph (test points enter the graph through their 10 Euclidean neighbors) and differs from the Euclidean probe only in the metric. Table~\ref{tab:geo_summary} summarizes both definitions; per-setting values are in Table~\ref{tab:geometry_full}.

\begin{table}[!htbp]
\centering
\scriptsize
\caption{\textbf{Earlier and corrected $\Delta_{\mathrm{geo}}$ (mean over 4 encoders $\times$ 3 objectives, seed 42).} Last two columns: settings whose 95\% paired interval for the corrected $\Delta_{\mathrm{geo}}$ lies below / above zero.}
\label{tab:geo_summary}
\begin{tabular}{lcccc}
\toprule
Dataset & Earlier (1-NN $-$ 15-NN) & Corrected (geodesic $-$ Euclidean, $k{=}15$) & CI $<0$ & CI $>0$ \\
\midrule
GoEmotions & $-$0.026 & $-$0.020 & 11/12 & 0/12 \\
MELD & $-$0.046 & $-$0.015 & 4/12 & 0/12 \\
DailyDialog & +0.040 & $-$0.009 & 5/12 & 0/12 \\
IEMOCAP & +0.068 & $-$0.016 & 5/12 & 0/12 \\
\bottomrule
\end{tabular}
\end{table}

\subsection{Tuned Probe Ladder}
\label{app:rebuttal_ladder}

Table~\ref{tab:ladder_tuned} reports per-encoder means over 12 representation--dataset settings (seed 42). Tuning raises the RBF-SVM by $0.094$ macro-F1 on average and the linear probe by $0.022$; with both tuned, the RBF-SVM is the strongest nonlinear probe in 41 of 48 settings but exceeds the tuned linear probe by only $0.004$ on average. The eight settings with a reliably positive gap are BERT State on MELD ($+0.027$) and IEMOCAP ($+0.032$); DistilBERT State on DailyDialog ($+0.080$) and Continuous on IEMOCAP ($+0.051$); MiniLM State ($+0.043$), Continuous ($+0.024$), and Dynamic ($+0.103$) on IEMOCAP; and RoBERTa Continuous on IEMOCAP ($+0.071$). Tuning most often selects large $C$ (10$^3$ or 10$^4$ in 28 of 48 settings) and the smallest $\gamma$ in 21, i.e., a wide kernel with weak regularization, where the RBF-SVM approaches a linear decision boundary.

\begin{table}[!htbp]
\centering
\scriptsize
\setlength{\tabcolsep}{3pt}
\caption{\textbf{Probe ladder with fixed and tuned hyperparameters (mean macro-F1 over 12 settings, seed 42).} Lin./RBF: fixed hyperparameters; Lin.$^{t}$/RBF$^{t}$: tuned by inner cross-validation. $\Delta_{\mathrm{NL}}$ (fixed) uses the fixed probes; $\Delta_{\mathrm{NL}}$ (tuned) uses the tuned RBF-SVM, the MLPs, and the tuned linear probe. CI: settings whose 95\% paired interval for the tuned gap lies above / below zero.}
\label{tab:ladder_tuned}
\begin{tabular}{lccccccccc}
\toprule
Backbone & Lin. & Lin.$^{t}$ & RBF & RBF$^{t}$ & MLP-S & MLP-D & $\Delta_{\mathrm{NL}}$ (fixed) & $\Delta_{\mathrm{NL}}$ (tuned) & CI $>$/$<$ 0 \\
\midrule
BERT & 0.340 & 0.359 & 0.264 & 0.366 & 0.310 & 0.314 & $-$0.0200 & +0.0077 & 2/0 \\
DistilBERT & 0.329 & 0.349 & 0.256 & 0.349 & 0.288 & 0.304 & $-$0.0192 & +0.0019 & 2/2 \\
MiniLM & 0.268 & 0.303 & 0.214 & 0.307 & 0.224 & 0.239 & $-$0.0270 & +0.0041 & 3/3 \\
RoBERTa & 0.331 & 0.346 & 0.263 & 0.352 & 0.302 & 0.295 & $-$0.0204 & +0.0083 & 1/3 \\
\bottomrule
\end{tabular}
\end{table}

\subsection{Non-Affective Probing Controls}
\label{app:rebuttal_controls}

\begin{table}[!htbp]

\centering
\caption{\textbf{Affective versus non-affective supervision (BERT, seed 42).} DD-emotion and DD-act share architecture, protocol, seed, and the same 43{,}390 DailyDialog training utterances; only the target differs. ID is computed on each evaluation dataset; the last column is linear emotion macro-F1 on DailyDialog. Intervals are in Table~\ref{tab:trained_control}.}
\label{tab:controls}
\resizebox{\textwidth}{!}{%
\begin{tabular}{llccccc}
\toprule
Model & Trained on & ID GoEmo & ID MELD & ID DailyD & ID IEMO & Emotion F1 (DailyD) \\
\midrule
State \Sw & GoEmotions emotions & 7.15 & 7.45 & 7.22 & 5.15 & 0.266 \\
DD-emotion & DailyDialog emotions & 8.64 & 7.67 & 8.09 & 6.45 & 0.345 \\
DD-act & DailyDialog acts & 9.85 & 7.94 & 7.53 & 6.63 & 0.220 \\
Continuous \Cw & EmoBank VAD & 15.76 & 13.41 & 13.63 & 8.12 & 0.340 \\
\bottomrule
\end{tabular}%
}

\end{table}

Table~\ref{tab:controls} summarizes the comparison of affective and non-affective supervision. Table~\ref{tab:controls_summary} applies the probe ladder, $k$NN, and corrected geodesic probes to emotion and non-affective targets on identical rows (all four encoders, seed 42). Table~\ref{tab:selectivity} reports selectivity (emotion minus control-task macro-F1) for each probe, and Table~\ref{tab:dd_emo_act} compares emotion and dialogue act on the same DailyDialog utterances. Table~\ref{tab:trained_control} gives the full results for the models trained on DailyDialog acts and emotions.

\begin{table}[!htbp]
\centering
\scriptsize

\begin{minipage}[t]{0.61\columnwidth}
\centering
\caption{\textbf{Probing results by target (means over settings; fixed-hyperparameter probes).} $\Delta_{\mathrm{NL}}>0$: settings whose 95\% interval for the gap lies above zero. $\Delta_{\mathrm{geo}}$: corrected definition.}
\label{tab:controls_summary}
\resizebox{\linewidth}{!}{%
\begin{tabular}{lccccc}
\toprule
Target & Settings & Linear F1 & $\Delta_{\mathrm{NL}}$ & $\Delta_{\mathrm{NL}}>0$ & $\Delta_{\mathrm{geo}}$ \\
\midrule
Emotion & 48 & 0.317 & $-$0.022 & 3 & $-$0.015 \\
Dialogue act (DailyDialog) & 12 & 0.593 & +0.001 & 4 & $-$0.033 \\
Speaker (MELD, IEMOCAP) & 24 & 0.381 & +0.021 & 9 & $-$0.018 \\
Control task & 48 & 0.109 & +0.002 & 13 & $-$0.021 \\
Permuted labels & 48 & 0.084 & -- & -- & $-$0.001 \\
\bottomrule
\end{tabular}%
}
\end{minipage}
\hfill
\begin{minipage}[t]{0.35\columnwidth}
\centering
\caption{\textbf{Selectivity: emotion minus control-task macro-F1 (48 settings).} Last column: settings whose 95\% interval lies above zero.}
\label{tab:selectivity}
\begin{tabular}{lcc}
\toprule
Probe & Mean selectivity & CI $>0$ \\
\midrule
Linear & +0.207 & 48/48 \\
RBF-SVM & +0.158 & 48/48 \\
MLP-S & +0.175 & 48/48 \\
MLP-D & +0.179 & 48/48 \\
$k$NN ($k{=}15$) & +0.120 & 42/48 \\
Geodesic $k$NN & +0.126 & 47/48 \\
\bottomrule
\end{tabular}
\end{minipage}
\end{table}

\begin{table}[!htbp]
\centering
\scriptsize
\caption{\textbf{Emotion versus dialogue act on the same DailyDialog utterances (seed 42).} Linear macro-F1 and $\Delta_{\mathrm{NL}}$ (fixed probes) with 95\% intervals.}
\label{tab:dd_emo_act}
\begin{tabular}{lllcc}
\toprule
Backbone & Rep. & Target & Linear F1 & $\Delta_{\mathrm{NL}}$ \\
\midrule
BERT & \Sw & Emotion & 0.266 [0.246, 0.283] & $-$0.015 [$-$0.032, 0.002] \\
BERT & \Sw & Act & 0.617 [0.604, 0.630] & 0.008 [$-$0.004, 0.020] \\
BERT & \Cw & Emotion & 0.340 [0.301, 0.388] & $-$0.078 [$-$0.125, $-$0.038] \\
BERT & \Cw & Act & 0.656 [0.641, 0.670] & 0.011 [0.001, 0.022] \\
BERT & \Dw & Emotion & 0.284 [0.266, 0.303] & $-$0.011 [$-$0.028, 0.006] \\
BERT & \Dw & Act & 0.614 [0.600, 0.627] & $-$0.002 [$-$0.012, 0.009] \\
DistilBERT & \Sw & Emotion & 0.248 [0.229, 0.266] & $-$0.030 [$-$0.046, $-$0.012] \\
DistilBERT & \Sw & Act & 0.618 [0.604, 0.631] & 0.011 [$-$0.001, 0.022] \\
DistilBERT & \Cw & Emotion & 0.294 [0.260, 0.333] & $-$0.021 [$-$0.058, 0.008] \\
DistilBERT & \Cw & Act & 0.630 [0.617, 0.644] & 0.012 [0.001, 0.023] \\
DistilBERT & \Dw & Emotion & 0.270 [0.253, 0.290] & $-$0.005 [$-$0.020, 0.008] \\
DistilBERT & \Dw & Act & 0.600 [0.587, 0.613] & 0.008 [$-$0.003, 0.019] \\
MiniLM & \Sw & Emotion & 0.221 [0.208, 0.234] & 0.002 [$-$0.009, 0.011] \\
MiniLM & \Sw & Act & 0.533 [0.521, 0.546] & 0.013 [0.002, 0.023] \\
MiniLM & \Cw & Emotion & 0.260 [0.239, 0.282] & $-$0.045 [$-$0.066, $-$0.024] \\
MiniLM & \Cw & Act & 0.593 [0.580, 0.606] & $-$0.005 [$-$0.016, 0.006] \\
MiniLM & \Dw & Emotion & 0.243 [0.230, 0.256] & $-$0.023 [$-$0.031, $-$0.014] \\
MiniLM & \Dw & Act & 0.489 [0.480, 0.498] & $-$0.060 [$-$0.068, $-$0.052] \\
RoBERTa & \Sw & Emotion & 0.273 [0.251, 0.292] & 0.009 [$-$0.004, 0.022] \\
RoBERTa & \Sw & Act & 0.578 [0.566, 0.591] & 0.036 [0.025, 0.049] \\
RoBERTa & \Cw & Emotion & 0.325 [0.293, 0.367] & $-$0.059 [$-$0.098, $-$0.027] \\
RoBERTa & \Cw & Act & 0.654 [0.639, 0.667] & $-$0.021 [$-$0.034, $-$0.010] \\
RoBERTa & \Dw & Emotion & 0.269 [0.250, 0.289] & $-$0.017 [$-$0.035, $-$0.000] \\
RoBERTa & \Dw & Act & 0.530 [0.519, 0.541] & $-$0.005 [$-$0.014, 0.004] \\
\bottomrule
\end{tabular}
\end{table}

\begin{table*}[!htbp]
\centering
\scriptsize
\caption{\textbf{Models trained on affective and non-affective targets (BERT, seed 42).} ID with 95\% subsample interval, local linearity, and linear macro-F1 for emotion (and, on DailyDialog, dialogue act) with 95\% intervals. DD-emotion and DD-act use the same 43{,}390 DailyDialog training utterances (identical subsample), architecture, protocol, and seed; each decodes its own training target better than the other does (emotion 0.345 vs.\ 0.220; act 0.756 vs.\ 0.610).}
\label{tab:trained_control}
\resizebox{\textwidth}{!}{%
\begin{tabular}{lllcccc}
\toprule
Model & Trained on & Dataset & ID & Local lin. & Emotion F1 & Act F1 \\
\midrule
State \Sw & GoEmotions emotions & GoEmotions & 7.15 [6.90, 7.39] & 0.607 & 0.444 [0.419, 0.463] & -- \\
 &  & MELD & 7.45 [7.09, 7.78] & 0.628 & 0.354 [0.332, 0.376] & -- \\
 &  & DailyDialog & 7.22 [6.92, 7.50] & 0.605 & 0.266 [0.246, 0.283] & 0.617 [0.604, 0.630] \\
 &  & IEMOCAP & 5.15 [4.95, 5.41] & 0.638 & 0.352 [0.311, 0.444] & -- \\
\midrule
DD-emotion & DailyDialog emotions & GoEmotions & 8.64 [8.48, 8.86] & 0.642 & 0.239 [0.225, 0.251] & -- \\
 &  & MELD & 7.67 [7.37, 7.98] & 0.693 & 0.388 [0.369, 0.410] & -- \\
 &  & DailyDialog & 8.09 [7.74, 8.38] & 0.652 & 0.345 [0.317, 0.374] & 0.610 [0.597, 0.625] \\
 &  & IEMOCAP & 6.45 [6.12, 6.67] & 0.682 & 0.347 [0.325, 0.426] & -- \\
\midrule
DD-act & DailyDialog acts & GoEmotions & 9.85 [9.45, 10.38] & 0.596 & 0.183 [0.170, 0.196] & -- \\
 &  & MELD & 7.94 [7.75, 8.20] & 0.678 & 0.341 [0.320, 0.361] & -- \\
 &  & DailyDialog & 7.53 [7.24, 7.77] & 0.678 & 0.220 [0.205, 0.234] & 0.756 [0.743, 0.770] \\
 &  & IEMOCAP & 6.63 [6.34, 6.95] & 0.691 & 0.329 [0.302, 0.409] & -- \\
\midrule
Continuous \Cw & EmoBank VAD & GoEmotions & 15.76 [15.08, 16.14] & 0.430 & 0.292 [0.269, 0.312] & -- \\
 &  & MELD & 13.41 [12.76, 13.74] & 0.489 & 0.393 [0.369, 0.418] & -- \\
 &  & DailyDialog & 13.63 [13.11, 14.08] & 0.437 & 0.340 [0.301, 0.388] & 0.656 [0.641, 0.670] \\
 &  & IEMOCAP & 8.12 [7.69, 8.54] & 0.486 & 0.412 [0.343, 0.537] & -- \\
\midrule
Dynamic \Dw & MELD emotions (GRU) & GoEmotions & 10.45 [10.04, 10.88] & 0.575 & 0.216 [0.202, 0.228] & -- \\
 &  & MELD & 8.92 [8.60, 9.25] & 0.642 & 0.410 [0.382, 0.440] & -- \\
 &  & DailyDialog & 10.69 [10.32, 11.26] & 0.545 & 0.284 [0.266, 0.303] & 0.614 [0.600, 0.627] \\
 &  & IEMOCAP & 8.37 [8.12, 8.68] & 0.617 & 0.317 [0.293, 0.390] & -- \\
\bottomrule
\end{tabular}%
}
\end{table*}

\subsection{Pretrained Baseline by Dataset}
\label{app:rebuttal_inherited}

\begin{table}[!htbp]
\centering
\scriptsize
\setlength{\tabcolsep}{2pt}
\renewcommand{\arraystretch}{0.9}
\caption{\textbf{Inherited versus induced geometry.} Intrinsic dimensionality of the same test utterances in the pretrained encoder, width-matched baselines, the fine-tuned encoder ($h$), and the latent space ($z$), averaged over five datasets (seed 42). Protocol: test split with a 70/30 split stratified by emotion, so values are comparable within this table. The pretrained columns are identical for all three objectives. Encoder width is 768 (384 for MiniLM).}
\label{tab:inherited}

\begin{adjustbox}{max width=0.9\columnwidth}
\begin{tabular}{l cccc ccc ccc}
\toprule
& \multicolumn{4}{c}{Pretrained encoder} & \multicolumn{3}{c}{Fine-tuned $h$} & \multicolumn{3}{c}{Latent $z$} \\
\cmidrule(lr){2-5}\cmidrule(lr){6-8}\cmidrule(lr){9-11}
Backbone & [CLS] & Mean & PCA-128 & Random proj. & \Sw & \Cw & \Dw & \Sw & \Cw & \Dw \\
\midrule
BERT & 19.4 & 20.8 & 15.6 & 17.9 & 11.3 & 16.0 & 18.1 & 6.9 & 13.2 & 9.8 \\
DistilBERT & 16.8 & 17.7 & 14.6 & 16.3 & 11.0 & 15.0 & 16.3 & 7.0 & 12.2 & 9.6 \\
MiniLM & 18.2 & 17.3 & 17.8 & 17.0 & 7.6 & 13.8 & 10.8 & 5.3 & 7.8 & 4.8 \\
RoBERTa & 20.2 & 20.1 & 17.0 & 18.3 & 10.3 & 14.8 & 15.6 & 6.4 & 11.7 & 8.1 \\
\midrule
Mean & 18.6 & 19.0 & 16.3 & 17.4 & 10.0 & 14.9 & 15.2 & 6.4 & 11.2 & 8.1 \\
\bottomrule
\end{tabular}
\end{adjustbox}
\end{table}

Table~\ref{tab:inherited_ds} reports the inherited-versus-induced comparison per dataset (mean over the four encoders), and Table~\ref{tab:inherited_f1} reports linear emotion decoding in each space for BERT. In-domain, training adds substantial emotion information (State on GoEmotions improves over pretrained [CLS] by $0.19$--$0.26$ macro-F1 across the four encoders); on held-out IEMOCAP, every fine-tuned latent decodes emotion worse than pretrained [CLS] (by $0.04$--$0.20$).

\begin{table}[!htbp]
\centering
\scriptsize
\setlength{\tabcolsep}{2.5pt}
\caption{\textbf{Intrinsic dimensionality by dataset (mean over four encoders, seed 42; same protocol as Table~\ref{tab:inherited}).}}
\label{tab:inherited_ds}
\begin{tabular}{l cccc ccc ccc}
\toprule
& \multicolumn{4}{c}{Pretrained encoder} & \multicolumn{3}{c}{Fine-tuned $h$} & \multicolumn{3}{c}{Latent $z$} \\
\cmidrule(lr){2-5}\cmidrule(lr){6-8}\cmidrule(lr){9-11}
Dataset & [CLS] & Mean & PCA-128 & Rand. & \Sw & \Cw & \Dw & \Sw & \Cw & \Dw \\
\midrule
GoEmotions & 26.8 & 30.2 & 23.0 & 23.8 & 11.8 & 21.0 & 20.4 & 6.7 & 13.6 & 8.5 \\
MELD & 20.2 & 19.9 & 17.9 & 18.9 & 10.1 & 15.3 & 14.9 & 6.4 & 11.1 & 6.9 \\
DailyDialog & 19.3 & 18.1 & 17.1 & 18.6 & 10.5 & 14.9 & 15.8 & 6.8 & 11.8 & 8.9 \\
IEMOCAP & 7.5 & 6.5 & 7.3 & 8.0 & 5.1 & 6.3 & 7.6 & 5.0 & 7.7 & 7.3 \\
EmoBank & 19.4 & 20.2 & 16.1 & 17.5 & 12.7 & 16.9 & 17.3 & 7.1 & 11.9 & 8.8 \\
\bottomrule
\end{tabular}
\end{table}

\begin{table}[!htbp]
\centering
\scriptsize
\setlength{\tabcolsep}{3pt}
\caption{\textbf{Linear emotion macro-F1 in each space (BERT, seed 42; same rows and protocol as Table~\ref{tab:inherited}).}}
\label{tab:inherited_f1}
\begin{tabular}{l cc ccc ccc}
\toprule
& \multicolumn{2}{c}{Pretrained} & \multicolumn{3}{c}{Fine-tuned $h$} & \multicolumn{3}{c}{Latent $z$} \\
\cmidrule(lr){2-3}\cmidrule(lr){4-6}\cmidrule(lr){7-9}
Dataset & [CLS] & Mean & \Sw & \Cw & \Dw & \Sw & \Cw & \Dw \\
\midrule
GoEmotions & 0.200 & 0.204 & 0.442 & 0.245 & 0.251 & 0.461 & 0.243 & 0.174 \\
MELD & 0.314 & 0.327 & 0.344 & 0.358 & 0.360 & 0.345 & 0.360 & 0.390 \\
DailyDialog & 0.343 & 0.373 & 0.400 & 0.410 & 0.401 & 0.288 & 0.364 & 0.318 \\
IEMOCAP & 0.453 & 0.464 & 0.439 & 0.447 & 0.428 & 0.352 & 0.412 & 0.317 \\
\bottomrule
\end{tabular}
\end{table}

\subsection{Drift Direction and Conversational Position}
\label{app:rebuttal_drift}

Table~\ref{tab:drift} reports the drift-direction analysis on DailyDialog (seed 42). $\rho$ is the mean within-dialogue Spearman correlation between the projection on the drift direction and turn index (interval over dialogues); neutral-only uses only neutral utterances; partial $\rho$ residualizes both quantities on emotion and dialogue-act indicators; $\Delta R^2$ is the gain in explained variance of normalized position from adding the projection to emotion and act indicators (dialogue-clustered interval); shuffled is the same analysis with a direction fitted on within-dialogue-shuffled training trajectories; $|\cos|$ is the alignment with the transferred EmoBank valence axis (a random direction gives about $0.07$).

\begin{table*}[!htbp]
\centering
\scriptsize
\caption{\textbf{Drift direction versus turn position on DailyDialog (seed 42).}}
\label{tab:drift}
\begin{tabular}{llcccccc}
\toprule
Backbone & Rep. & $\rho$ & Neutral-only $\rho$ & Partial $\rho$ & $\Delta R^2$ & Shuffled $\rho$ & $|\cos|$ valence \\
\midrule
BERT & \Sw & 0.426 [0.403, 0.450] & 0.406 & 0.318 & 0.097 [0.086, 0.112] & 0.070 & 0.030 \\
 & \Cw & 0.468 [0.444, 0.491] & 0.441 & 0.366 & 0.134 [0.122, 0.150] & 0.010 & 0.057 \\
 & \Dw & 0.457 [0.434, 0.480] & 0.428 & 0.334 & 0.106 [0.094, 0.122] & 0.017 & 0.069 \\
DistilBERT & \Sw & 0.406 [0.383, 0.429] & 0.391 & 0.301 & 0.089 [0.078, 0.102] & 0.043 & 0.051 \\
 & \Cw & 0.413 [0.388, 0.438] & 0.396 & 0.308 & 0.096 [0.084, 0.110] & 0.024 & 0.157 \\
 & \Dw & 0.409 [0.385, 0.432] & 0.388 & 0.293 & 0.083 [0.073, 0.095] & 0.012 & 0.067 \\
MiniLM & \Sw & 0.373 [0.350, 0.396] & 0.353 & 0.245 & 0.061 [0.051, 0.073] & 0.077 & 0.054 \\
 & \Cw & 0.440 [0.416, 0.463] & 0.417 & 0.314 & 0.095 [0.084, 0.108] & 0.050 & 0.068 \\
 & \Dw & 0.365 [0.340, 0.388] & 0.342 & 0.225 & 0.048 [0.040, 0.057] & 0.037 & 0.150 \\
RoBERTa & \Sw & 0.382 [0.358, 0.406] & 0.368 & 0.269 & 0.072 [0.062, 0.087] & 0.079 & 0.134 \\
 & \Cw & 0.439 [0.416, 0.465] & 0.410 & 0.334 & 0.110 [0.096, 0.125] & 0.038 & 0.119 \\
 & \Dw & 0.355 [0.332, 0.380] & 0.343 & 0.226 & 0.047 [0.039, 0.056] & 0.067 & 0.145 \\
\bottomrule
\end{tabular}
\end{table*}

\subsection{Two-Dimensional Views: Quantitative Counterpart}
\label{app:rebuttal_2d}

Table~\ref{tab:2d} quantifies what the two-dimensional views of Figure~\ref{fig:manifold_density_bert} retain. Energy is the share of the unit valence direction (EmoBank ridge gradient in raw latent coordinates) lying in the top-2 and top-8 principal components of each dataset's latents; a random direction gives 1.6\% and 6.3\%. AUROC separates positive (joy, happiness) from negative (sadness, anger, fear, disgust) utterances along the valence direction in the full space. F1 and $R^2$ compare linear probes on 128 dimensions with probes on PC1--2 (70/30 split of the test latents).

\begin{table*}[!htbp]
\centering
\scriptsize
\caption{\textbf{What two-dimensional PCA views retain (seed 42).}}
\label{tab:2d}
\resizebox{\textwidth}{!}{%
\begin{tabular}{lllccccccc}
\toprule
Backbone & Dataset & Rep. & Val.\ PC1--2 (\%) & Val.\ PC1--8 (\%) & Val.\ AUROC & F1 128-d & F1 2-d & Pos.\ $R^2$ 128-d & Pos.\ $R^2$ 2-d \\
\midrule
BERT & MELD & \Sw & 0.0 & 0.1 & 0.831 & 0.342 & 0.192 & 0.005 & -0.000 \\
BERT & MELD & \Cw & 1.8 & 2.3 & 0.847 & 0.360 & 0.265 & 0.013 & -0.000 \\
BERT & MELD & \Dw & 0.3 & 1.2 & 0.856 & 0.390 & 0.249 & 0.008 & -0.000 \\
BERT & DailyDialog & \Sw & 0.0 & 0.1 & 0.959 & 0.288 & 0.193 & 0.174 & 0.067 \\
BERT & DailyDialog & \Cw & 1.8 & 2.1 & 0.965 & 0.364 & 0.234 & 0.202 & 0.013 \\
BERT & DailyDialog & \Dw & 0.3 & 1.3 & 0.951 & 0.318 & 0.196 & 0.170 & 0.007 \\
BERT & IEMOCAP & \Sw & 0.1 & 0.1 & 0.733 & 0.352 & 0.147 & 0.088 & 0.025 \\
BERT & IEMOCAP & \Cw & 1.8 & 2.5 & 0.740 & 0.413 & 0.203 & 0.104 & 0.009 \\
BERT & IEMOCAP & \Dw & 0.3 & 1.2 & 0.730 & 0.316 & 0.205 & 0.093 & 0.003 \\
RoBERTa & MELD & \Sw & 0.1 & 0.1 & 0.835 & 0.362 & 0.142 & 0.007 & 0.000 \\
RoBERTa & MELD & \Cw & 1.4 & 1.6 & 0.866 & 0.394 & 0.284 & 0.013 & -0.000 \\
RoBERTa & MELD & \Dw & 0.1 & 0.3 & 0.858 & 0.390 & 0.288 & -0.002 & -0.001 \\
RoBERTa & DailyDialog & \Sw & 0.1 & 0.1 & 0.963 & 0.333 & 0.188 & 0.142 & 0.073 \\
RoBERTa & DailyDialog & \Cw & 1.4 & 1.8 & 0.967 & 0.345 & 0.231 & 0.184 & 0.008 \\
RoBERTa & DailyDialog & \Dw & 0.1 & 0.3 & 0.947 & 0.271 & 0.197 & 0.104 & 0.002 \\
RoBERTa & IEMOCAP & \Sw & 0.1 & 0.1 & 0.715 & 0.306 & 0.141 & 0.073 & 0.026 \\
RoBERTa & IEMOCAP & \Cw & 1.4 & 1.6 & 0.731 & 0.351 & 0.190 & 0.087 & 0.009 \\
RoBERTa & IEMOCAP & \Dw & 0.1 & 0.3 & 0.710 & 0.293 & 0.198 & 0.063 & 0.000 \\
\bottomrule
\end{tabular}%
}
\end{table*}

\subsection{Confidence Intervals for Main Results}
\label{app:rebuttal_ci}

Table~\ref{tab:id_ci} gives intrinsic dimensionality with 95\% subsample intervals, and Table~\ref{tab:task_ci} gives classification, regression, and forecasting scores with 95\% bootstrap intervals (resampled by dialogue where applicable; IEMOCAP intervals bootstrap the pooled out-of-fold predictions around the fold-mean score). All values are seed 42. For BERT, the main-text results are means over three seeds (42, 256, 512); across these seeds the standard deviation is at most 0.031 for classification, regression, and forecasting scores and at most 0.49 for intrinsic dimensionality. The best representation is the same for all three seeds in 11 of 13 settings; the exceptions are MELD forecasting, already a statistical tie, and which of Continuous and Dynamic has the higher intrinsic dimensionality on IEMOCAP. State has the lowest intrinsic dimensionality on every dataset for every seed.

\begin{table}[!htbp]
\centering
\scriptsize
\caption{\textbf{Intrinsic dimensionality with 95\% intervals (seed 42).}}
\label{tab:id_ci}
\begin{tabular}{llccc}
\toprule
Backbone & Dataset & \Sw & \Cw & \Dw \\
\midrule
BERT & GoEmotions & 7.15 [6.90, 7.39] & 15.76 [15.08, 16.14] & 10.45 [10.04, 10.88] \\
 & MELD & 7.45 [7.09, 7.78] & 13.41 [12.76, 13.74] & 8.92 [8.60, 9.25] \\
 & DailyDialog & 7.22 [6.92, 7.50] & 13.63 [13.11, 14.08] & 10.69 [10.32, 11.26] \\
 & IEMOCAP & 5.15 [4.95, 5.41] & 8.12 [7.69, 8.54] & 8.37 [8.12, 8.68] \\
\midrule
DistilBERT & GoEmotions & 7.68 [7.40, 8.06] & 14.71 [14.15, 15.24] & 10.19 [9.96, 10.42] \\
 & MELD & 7.76 [7.49, 8.07] & 12.19 [11.41, 12.65] & 8.68 [8.48, 9.02] \\
 & DailyDialog & 7.12 [6.88, 7.48] & 12.48 [12.06, 13.11] & 10.22 [9.86, 10.64] \\
 & IEMOCAP & 5.11 [4.85, 5.30] & 7.82 [7.22, 8.20] & 8.69 [8.23, 9.06] \\
\midrule
MiniLM & GoEmotions & 5.43 [5.27, 5.62] & 8.52 [8.22, 8.76] & 4.99 [4.86, 5.21] \\
 & MELD & 5.64 [5.40, 5.86] & 7.96 [7.70, 8.38] & 5.05 [4.92, 5.32] \\
 & DailyDialog & 5.27 [5.11, 5.50] & 8.98 [8.69, 9.33] & 5.64 [5.36, 5.92] \\
 & IEMOCAP & 4.81 [4.56, 5.00] & 7.12 [6.84, 7.32] & 4.82 [4.62, 5.08] \\
\midrule
RoBERTa & GoEmotions & 7.22 [6.88, 7.47] & 14.44 [14.10, 14.77] & 8.17 [7.84, 8.47] \\
 & MELD & 6.93 [6.69, 7.18] & 12.64 [11.97, 13.20] & 7.67 [7.47, 7.93] \\
 & DailyDialog & 6.49 [6.27, 6.74] & 12.37 [11.93, 12.87] & 9.25 [8.86, 9.59] \\
 & IEMOCAP & 4.86 [4.56, 5.11] & 7.59 [7.17, 8.07] & 7.31 [7.10, 7.58] \\
\bottomrule
\end{tabular}
\end{table}

\begin{table*}[!htbp]
\centering
\scriptsize
\caption{\textbf{Representation--task scores with 95\% intervals (seed 42).} Bold: best representation; $^{\circ}$: its interval overlaps the runner-up's.}
\label{tab:task_ci}
\begin{tabular}{lllccc}
\toprule
Backbone & Task & Dataset & \Sw & \Cw & \Dw \\
\midrule
BERT & Classification & GoEmotions & \textbf{0.473 [0.453, 0.489]} & 0.244 [0.225, 0.262] & 0.158 [0.146, 0.170] \\
 & Classification & MELD & 0.362 [0.340, 0.386] & 0.395 [0.370, 0.422] & \textbf{0.421 [0.392, 0.454]}$^{\circ}$ \\
 & Classification & DailyDialog & 0.270 [0.249, 0.289] & \textbf{0.290 [0.270, 0.314]}$^{\circ}$ & 0.278 [0.262, 0.294] \\
 & Classification & IEMOCAP & 0.389 [0.363, 0.415] & \textbf{0.489 [0.450, 0.520]} & 0.385 [0.370, 0.402] \\
 & Regression & EmoBank & 0.316 [0.282, 0.348] & \textbf{0.387 [0.339, 0.432]}$^{\circ}$ & 0.319 [0.282, 0.356] \\
 & Regression & IEMOCAP & 0.192 [0.175, 0.205] & \textbf{0.231 [0.210, 0.247]}$^{\circ}$ & 0.209 [0.191, 0.224] \\
 & Forecasting & MELD & 0.104 [0.097, 0.113] & 0.125 [0.115, 0.135] & \textbf{0.129 [0.118, 0.139]}$^{\circ}$ \\
 & Forecasting & DailyDialog & 0.143 [0.138, 0.148] & \textbf{0.151 [0.146, 0.155]}$^{\circ}$ & 0.140 [0.136, 0.144] \\
 & Forecasting & IEMOCAP & 0.292 [0.272, 0.316] & \textbf{0.408 [0.362, 0.446]} & 0.320 [0.297, 0.348] \\
\midrule
DistilBERT & Classification & GoEmotions & \textbf{0.462 [0.441, 0.478]} & 0.256 [0.239, 0.273] & 0.177 [0.167, 0.188] \\
 & Classification & MELD & 0.358 [0.335, 0.380] & 0.383 [0.358, 0.410] & \textbf{0.406 [0.379, 0.433]}$^{\circ}$ \\
 & Classification & DailyDialog & 0.264 [0.244, 0.282] & \textbf{0.303 [0.260, 0.344]}$^{\circ}$ & 0.276 [0.258, 0.295] \\
 & Classification & IEMOCAP & 0.349 [0.332, 0.368] & \textbf{0.449 [0.420, 0.475]} & 0.372 [0.353, 0.390] \\
 & Regression & EmoBank & 0.306 [0.268, 0.343] & \textbf{0.363 [0.321, 0.405]}$^{\circ}$ & 0.293 [0.253, 0.331] \\
 & Regression & IEMOCAP & 0.190 [0.171, 0.203] & \textbf{0.216 [0.196, 0.231]}$^{\circ}$ & 0.191 [0.174, 0.204] \\
 & Forecasting & MELD & 0.109 [0.102, 0.117] & 0.117 [0.107, 0.127] & \textbf{0.124 [0.114, 0.133]}$^{\circ}$ \\
 & Forecasting & DailyDialog & 0.140 [0.136, 0.145] & \textbf{0.147 [0.142, 0.151]}$^{\circ}$ & 0.139 [0.135, 0.143] \\
 & Forecasting & IEMOCAP & 0.270 [0.257, 0.282] & \textbf{0.400 [0.351, 0.444]} & 0.300 [0.280, 0.321] \\
\midrule
MiniLM & Classification & GoEmotions & \textbf{0.364 [0.351, 0.377]} & 0.147 [0.137, 0.156] & 0.071 [0.066, 0.075] \\
 & Classification & MELD & 0.328 [0.308, 0.347] & 0.347 [0.329, 0.365] & \textbf{0.363 [0.345, 0.381]}$^{\circ}$ \\
 & Classification & DailyDialog & 0.257 [0.235, 0.278] & \textbf{0.267 [0.247, 0.285]}$^{\circ}$ & 0.243 [0.230, 0.256] \\
 & Classification & IEMOCAP & 0.306 [0.290, 0.325] & \textbf{0.364 [0.343, 0.383]} & 0.270 [0.252, 0.292] \\
 & Regression & EmoBank & 0.274 [0.239, 0.309] & \textbf{0.360 [0.318, 0.403]} & 0.265 [0.231, 0.302] \\
 & Regression & IEMOCAP & 0.173 [0.156, 0.186] & \textbf{0.203 [0.183, 0.219]}$^{\circ}$ & 0.160 [0.143, 0.172] \\
 & Forecasting & MELD & 0.096 [0.091, 0.101] & \textbf{0.104 [0.097, 0.112]}$^{\circ}$ & 0.096 [0.091, 0.100] \\
 & Forecasting & DailyDialog & 0.136 [0.133, 0.139] & \textbf{0.143 [0.139, 0.147]}$^{\circ}$ & 0.131 [0.129, 0.134] \\
 & Forecasting & IEMOCAP & 0.221 [0.210, 0.232] & \textbf{0.256 [0.243, 0.267]} & 0.172 [0.161, 0.180] \\
\midrule
RoBERTa & Classification & GoEmotions & \textbf{0.473 [0.452, 0.490]} & 0.284 [0.261, 0.305] & 0.092 [0.084, 0.101] \\
 & Classification & MELD & 0.363 [0.338, 0.387] & \textbf{0.428 [0.398, 0.457]}$^{\circ}$ & 0.417 [0.388, 0.448] \\
 & Classification & DailyDialog & 0.281 [0.260, 0.300] & \textbf{0.328 [0.291, 0.366]}$^{\circ}$ & 0.270 [0.253, 0.288] \\
 & Classification & IEMOCAP & 0.356 [0.337, 0.373] & \textbf{0.429 [0.403, 0.453]} & 0.341 [0.322, 0.361] \\
 & Regression & EmoBank & 0.328 [0.290, 0.363] & \textbf{0.413 [0.370, 0.452]} & 0.318 [0.275, 0.355] \\
 & Regression & IEMOCAP & 0.161 [0.144, 0.175] & \textbf{0.231 [0.211, 0.245]} & 0.180 [0.162, 0.193] \\
 & Forecasting & MELD & 0.106 [0.100, 0.114] & \textbf{0.121 [0.112, 0.131]}$^{\circ}$ & 0.116 [0.107, 0.125] \\
 & Forecasting & DailyDialog & 0.137 [0.134, 0.141] & \textbf{0.155 [0.148, 0.163]} & 0.140 [0.137, 0.144] \\
 & Forecasting & IEMOCAP & 0.261 [0.249, 0.271] & \textbf{0.348 [0.317, 0.387]} & 0.253 [0.242, 0.261] \\
\bottomrule
\end{tabular}
\end{table*}

\subsection{Same Training Data for All Objectives}
\label{app:rebuttal_samedata}

In the main experiments each objective is trained on its own corpus, so differences between objectives could reflect the training data rather than the form of supervision. Here all objectives are trained on the same IEMOCAP utterances: the 7,527 turns that carry one of six emotions (anger, fear, joy, neutral, sadness, surprise) and valence, arousal, and dominance annotations (\texttt{xxx}/\texttt{oth} and the two \texttt{disgust} turns removed, as elsewhere). Sessions 1--4 are used for training (5,877 utterances, of which 587 from 12 held-out dialogues select the checkpoint) and Session 5 for testing (1,650 utterances in 31 dialogues, unseen speakers). Four BERT models are trained with seed 42 and the protocol of Appendix~\ref{app:rep-details}: State (binary cross-entropy over one-hot emotions), Continuous (mean squared error on V, A, D), Dynamic (a GRU over the same utterances in dialogue order, cross-entropy), and a control, VAD-binned, which uses the State architecture and loss on nine classes formed from valence and arousal tertiles (cut points from the training sessions). VAD-binned carries the same information as Continuous but has a categorical output and loss.

Linear probes (logistic regression for emotion; ridge regression, $\alpha=1$, for V, A, D) are fitted on the Session 1--4 latents and evaluated on Session 5, with 95\% intervals from 1{,}000 bootstrap resamples of whole dialogues; differences use paired resamples. $\Delta_{\mathrm{NL}}$ is the better of the two MLPs minus the linear probe (fixed hyperparameters). ID and local linearity are computed on the Session 5 latents; ID is also computed on identical test subsets of GoEmotions (5,000 utterances), MELD (2,610), and DailyDialog (5,000) for every model. The paper's models are evaluated on the same rows for reference. Because these rows differ from those of Table~\ref{tab:id_ci}, values are comparable only within Table~\ref{tab:same_data}.

\begin{table*}[!htbp]
\centering
\scriptsize
\caption{\textbf{Objectives trained on the same data (BERT, seed 42).} Top: the paper's models, each trained on its own corpus. Bottom: all objectives trained on IEMOCAP Sessions 1--4. All rows are evaluated on IEMOCAP Session 5 and on identical test subsets of GoEmotions, MELD, and DailyDialog. Intervals are 95\%.}
\label{tab:same_data}
\resizebox{\textwidth}{!}{%
\begin{tabular}{llcccccccc}
\toprule
Model & Trained on & ID IEMOCAP S5 & ID GoEmo & ID MELD & ID DailyD & Local lin. & Emotion F1 & $\Delta_{\mathrm{NL}}$ & VAD $R^2$ \\
\midrule
\Sw\ (paper) & GoEmotions, 28 cat. & 4.79 [4.37, 5.22] & 7.29 & 7.11 & 7.04 & 0.640 & 0.366 [0.313, 0.423] & $+0.025$ & 0.219 [0.161, 0.237] \\
\Cw\ (paper) & EmoBank, VAD & 8.56 [8.03, 9.11] & 16.77 & 13.03 & 14.08 & 0.492 & 0.397 [0.340, 0.449] & $+0.031$ & 0.227 [0.160, 0.252] \\
\Dw\ (paper) & MELD, 7 cat.\ + GRU & 7.26 [6.92, 7.60] & 10.83 & 8.39 & 10.58 & 0.629 & 0.382 [0.333, 0.426] & $-0.020$ & 0.214 [0.155, 0.236] \\
\midrule
\Sw\ (IEMOCAP) & IEMOCAP, 6 cat. & 7.22 [7.02, 7.53] & 11.71 & 9.82 & 10.92 & 0.663 & 0.518 [0.435, 0.594] & $-0.004$ & 0.308 [0.234, 0.346] \\
VAD-binned & IEMOCAP, VAD in 9 cl. & 7.80 [7.34, 8.26] & 12.38 & 10.95 & 11.79 & 0.624 & 0.433 [0.379, 0.481] & $-0.026$ & 0.272 [0.194, 0.315] \\
\Dw\ (IEMOCAP) & IEMOCAP, 6 cat.\ + GRU & 9.38 [8.79, 9.94] & 18.25 & 14.54 & 15.64 & 0.489 & 0.444 [0.376, 0.541] & $-0.041$ & 0.279 [0.212, 0.313] \\
\Cw\ (IEMOCAP) & IEMOCAP, VAD & 9.64 [9.06, 10.30] & 19.94 & 16.04 & 16.88 & 0.468 & 0.454 [0.398, 0.502] & $-0.000$ & 0.302 [0.217, 0.354] \\
\bottomrule
\end{tabular}%
}
\end{table*}

Four results follow. First, the training corpus does not produce the ordering: with identical data, ID is lowest for State, intermediate for Dynamic, and highest for Continuous on every evaluation set, and Continuous and Dynamic exceed State with non-overlapping intervals on all four (Dynamic and Continuous overlap only on IEMOCAP). Second, the output format, not the affective content of the labels, sets compactness: VAD-binned, which carries the same valence--arousal information as Continuous, has an ID within 0.6--1.1 of State and 1.8--7.6 below Continuous on every evaluation set, and a local linearity (0.624) close to State (0.663) rather than Continuous (0.468). Third, Dynamic, trained on the same labels and data as State, has a higher ID on every evaluation set (e.g., 9.38 vs.\ 7.22 on IEMOCAP and 18.25 vs.\ 11.71 on GoEmotions); because State and Dynamic also differ in loss (binary cross-entropy over one-hot labels vs.\ cross-entropy over turns), this difference combines the effects of context and loss. Fourth, emotional content follows the target: State decodes categorical emotion best, above VAD-binned by $0.085$ [$0.032$, $0.144$] and Continuous by $0.063$ [$0.016$, $0.115$] (the difference from Dynamic, $0.074$ [$-0.068$, $0.139$], is not significant), whereas VAD is decoded comparably by all four models ($R^2$ 0.27--0.31, overlapping intervals), so with the data fixed the dimensional objective confers no clear advantage in VAD decoding. The nonlinearity gap includes zero for every model. Compared with the paper's models on the same rows, training on IEMOCAP raises ID on every evaluation set and improves in-domain emotion decoding, but leaves the ordering unchanged.
\end{revblock}

\section{Qualitative Latent Density Structure}
\label{app:manifold_density}

To complement the quantitative geometric analyses, we visualize the distribution of latent samples within the learned representation spaces. For each representation, the 128-dimensional vectors are projected onto their first two principal components, followed by density estimation in the resulting two-dimensional space. The plots therefore show sample concentration rather than individual latent points: brighter regions indicate higher density, darker regions indicate lower density, and nested contours trace density levels. This provides a qualitative view of how the State, Continuous, and Dynamic objectives organize the same underlying data. \rev{As quantified in Section~\ref{sec:manifold_density} and Appendix~\ref{app:rebuttal_2d}, the first two principal components retain little emotion-relevant structure (e.g., the transferred valence axis has no more energy in them than a random direction), so these plots describe the leading variance directions of each space, not its affective organization.}
The interpretation is structural. Compact contours indicate concentrated representations, broader contours indicate greater spatial dispersion, multiple local maxima indicate multimodality, and elongated or curved density ridges indicate anisotropic structure. The principal-component axes are data-derived and do not represent predefined affective dimensions. Apparent gaps between density regions should also not be interpreted as disconnected manifolds, since PCA can distort distances and topology. Accordingly, these plots are used to characterize qualitative organization, while quantitative claims about dimensionality and local geometry are based on the analyses reported elsewhere.

\begin{figure*}[p]
    \centering

    \includegraphics[width=0.72\textwidth]{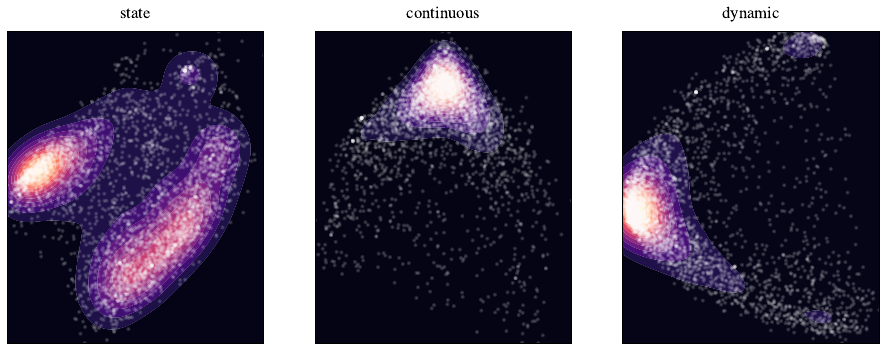}

    \textit{BERT}

    \includegraphics[width=0.72\textwidth]{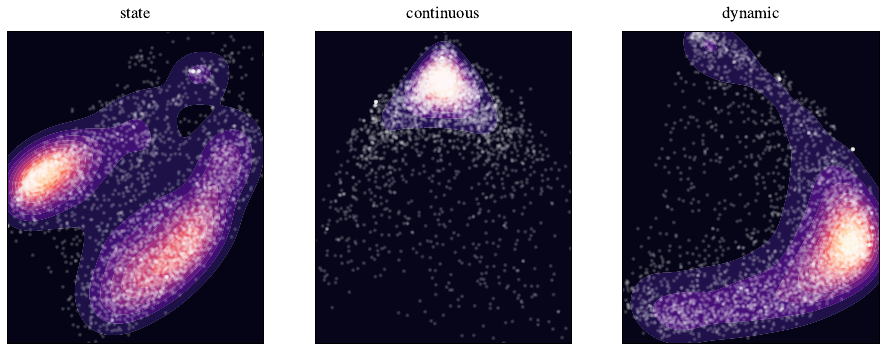}

    \textit{DistilBERT}

    \includegraphics[width=0.72\textwidth]{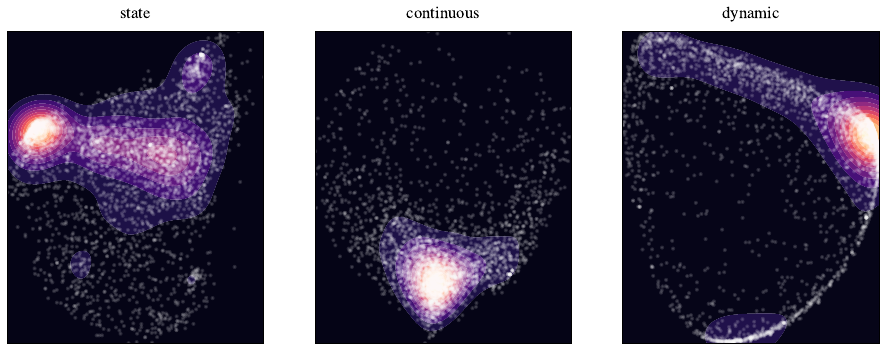}

    \textit{MiniLM}

    \includegraphics[width=0.72\textwidth]{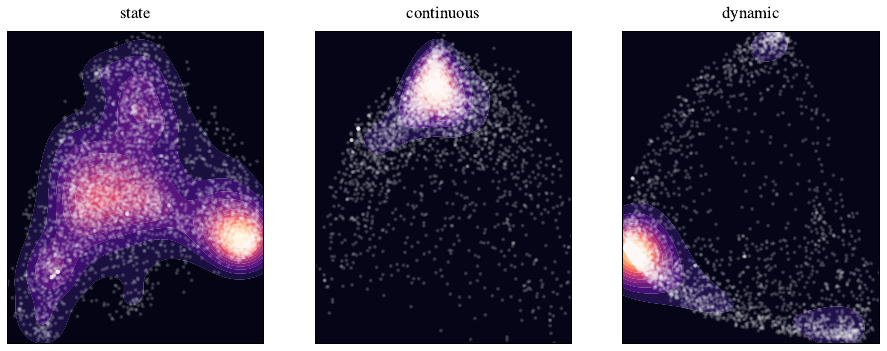}

    \textit{RoBERTa}

    \caption{\textbf{Latent density surfaces for DailyDialog.}
    PCA-2D density visualizations of State, Continuous, and Dynamic representations across four encoder backbones.}
    \label{fig:manifold_dailydialog}
\end{figure*}

\begin{figure*}[p]
    \centering

    \includegraphics[width=0.72\textwidth]{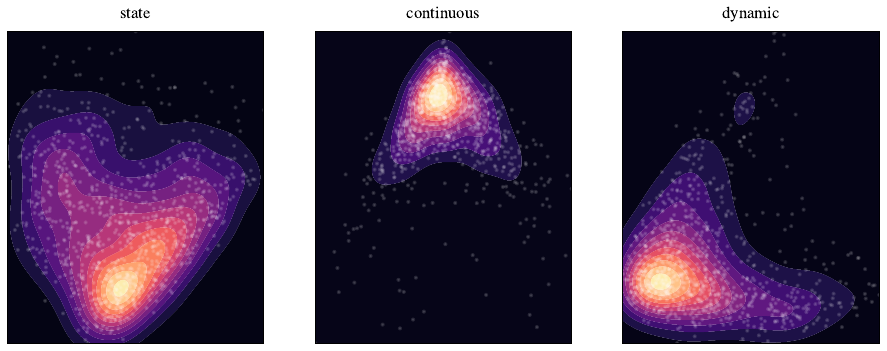}

    \textit{BERT}

    \includegraphics[width=0.72\textwidth]{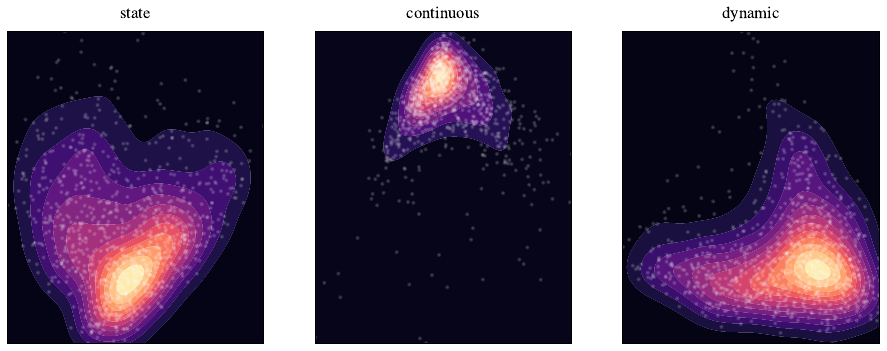}

    \textit{DistilBERT}

    \includegraphics[width=0.72\textwidth]{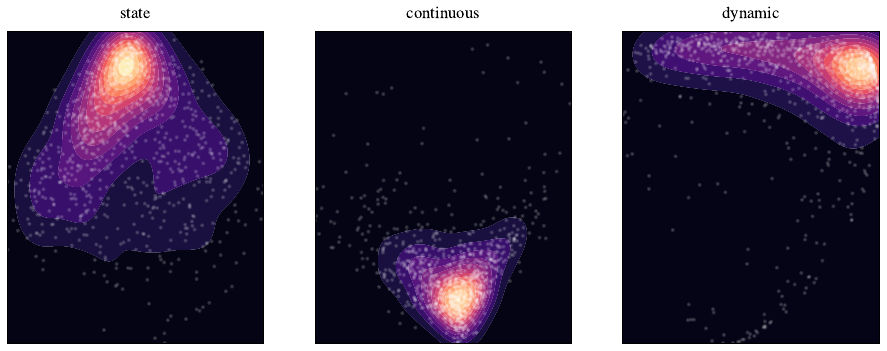}

    \textit{MiniLM}

    \includegraphics[width=0.72\textwidth]{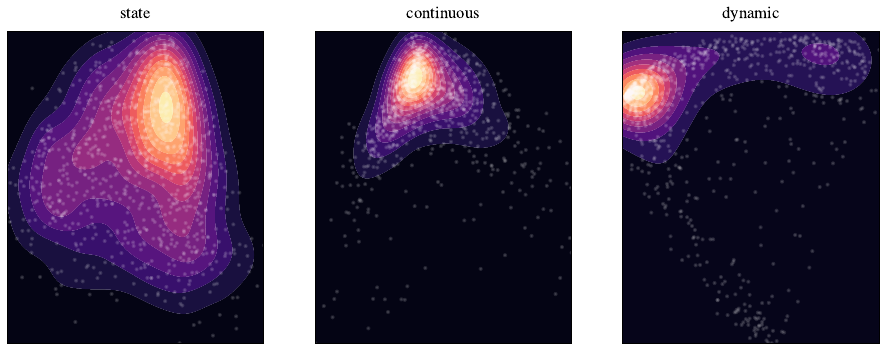}

    \textit{RoBERTa}

    \caption{\textbf{Latent density surfaces for EmoBank.}
    PCA-2D density visualizations of State, Continuous, and Dynamic representations across four encoder backbones.}
    \label{fig:manifold_emobank}
\end{figure*}

Figure~\ref{fig:manifold_dailydialog} shows DailyDialog across the four encoder backbones. A consistent objective-level pattern is visible: State representations occupy broader but relatively compact regions with concentrated density cores, Continuous representations are more localized, and Dynamic representations tend to form elongated or curved structures with greater spatial extension. Despite changes in orientation and contour shape across backbones, this relative organization remains visible.
A similar pattern appears in EmoBank (Fig.~\ref{fig:manifold_emobank}), although the density structures are more varied. State representations generally occupy broader regions, Continuous representations remain more localized, and Dynamic representations tend to exhibit elongated or curved structure. The precise locations and orientations of the density modes vary across encoders, while the broader objective-level organization remains apparent.

\begin{figure*}[p]
    \centering

    \includegraphics[width=0.72\textwidth]{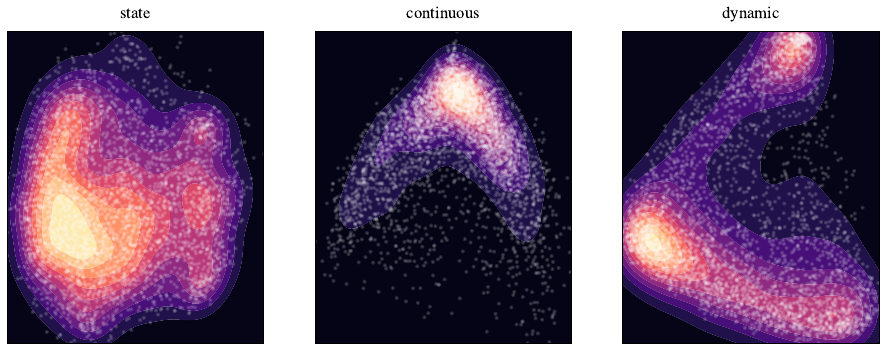}

    \textit{BERT}

    \includegraphics[width=0.72\textwidth]{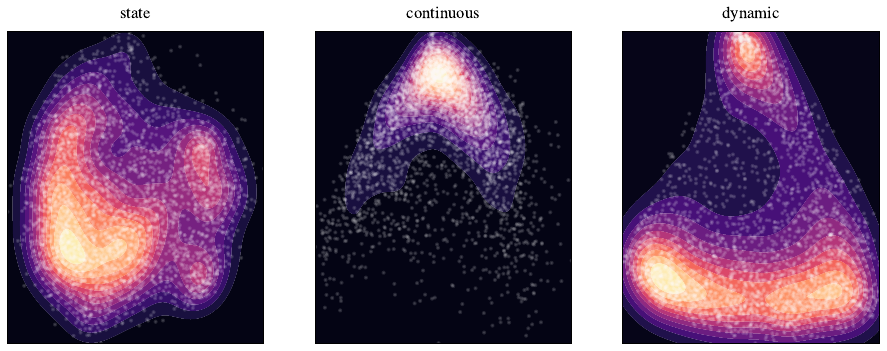}

    \textit{DistilBERT}

    \includegraphics[width=0.72\textwidth]{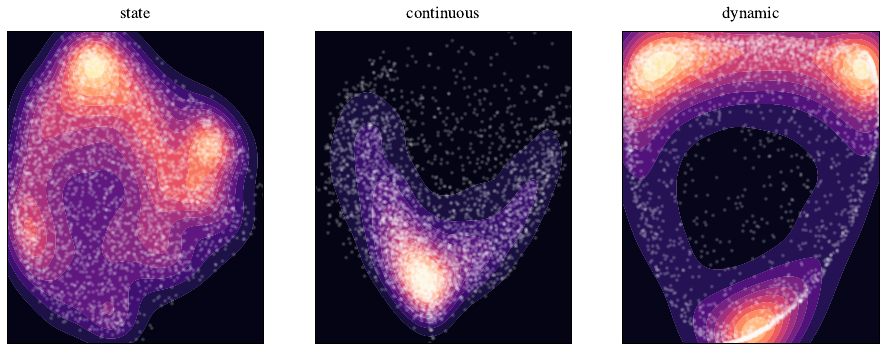}

    \textit{MiniLM}

    \includegraphics[width=0.72\textwidth]{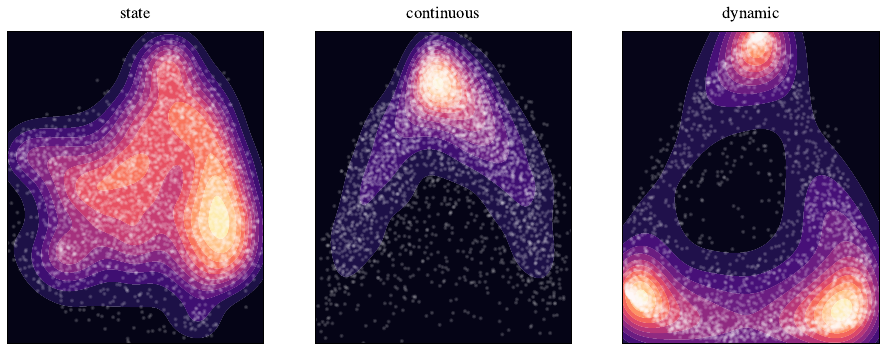}

    \textit{RoBERTa}

    \caption{\textbf{Latent density surfaces for GoEmotions.}
    PCA-2D density visualizations of State, Continuous, and Dynamic representations across four encoder backbones.}
    \label{fig:manifold_goemotions}
\end{figure*}

\begin{figure*}[p]
    \centering

    \includegraphics[width=0.72\textwidth]{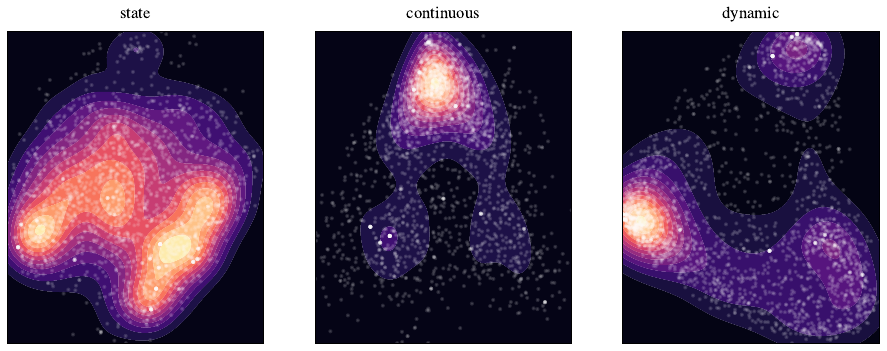}

    \textit{BERT}

    \includegraphics[width=0.72\textwidth]{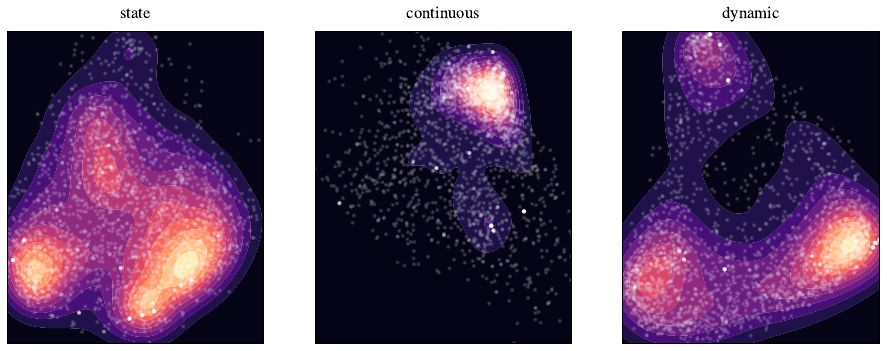}

    \textit{DistilBERT}

    \includegraphics[width=0.72\textwidth]{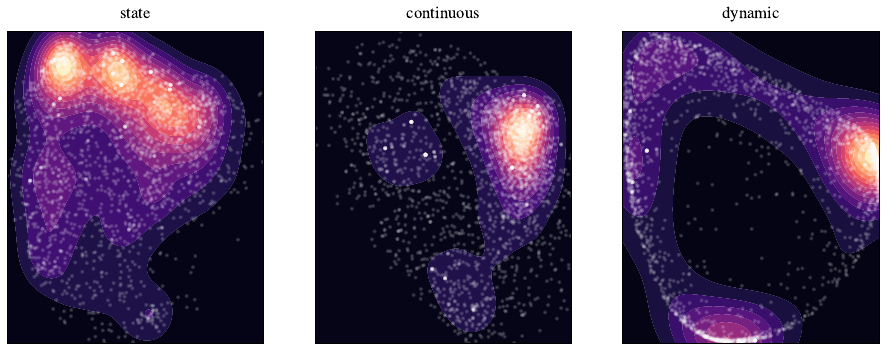}

    \textit{MiniLM}

    \includegraphics[width=0.72\textwidth]{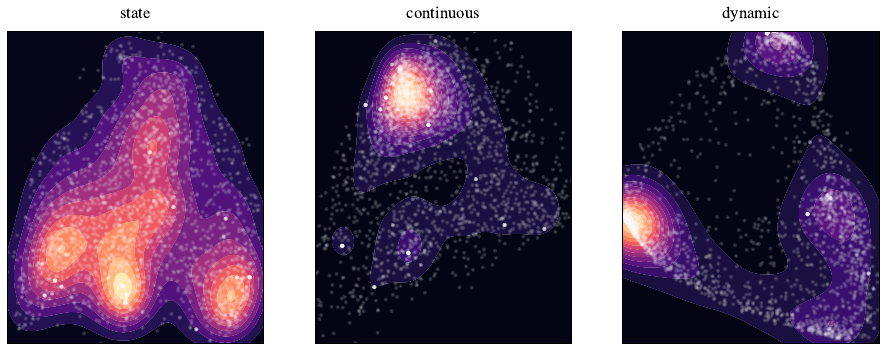}

    \textit{RoBERTa}

    \caption{\textbf{Latent density surfaces for MELD.}
    PCA-2D density visualizations of State, Continuous, and Dynamic representations across four encoder backbones.}
    \label{fig:manifold_meld}
\end{figure*}

GoEmotions exhibits richer and more multimodal structure (Fig.~\ref{fig:manifold_goemotions}). State representations frequently contain multiple high-density regions, Continuous representations are comparatively localized but can form curved or arch-like contours, and Dynamic representations show stronger elongated and curved configurations, including separated or partially enclosed high-density regions in several backbones. These differences illustrate that representations with similar overall extent can nevertheless differ substantially in how their density is organized.
MELD provides another clear separation among the objectives (Fig.~\ref{fig:manifold_meld}). State representations generally form broad, high-density regions with multiple localized maxima, Continuous representations are more spatially concentrated, and Dynamic representations more often exhibit elongated or separated structures. Several Dynamic representations contain multiple density regions connected by lower-density areas. The detailed geometry of Dynamic representations also varies more across backbones than that of State or Continuous representations.

\begin{figure*}[p]
    \centering

    \includegraphics[width=0.72\textwidth]{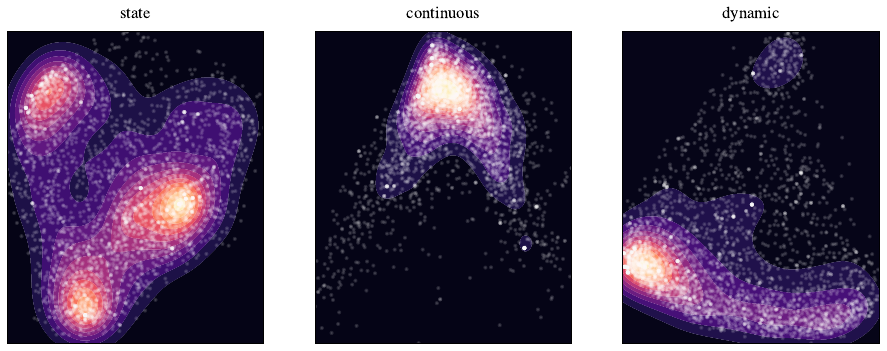}

    \textit{BERT}

    \includegraphics[width=0.72\textwidth]{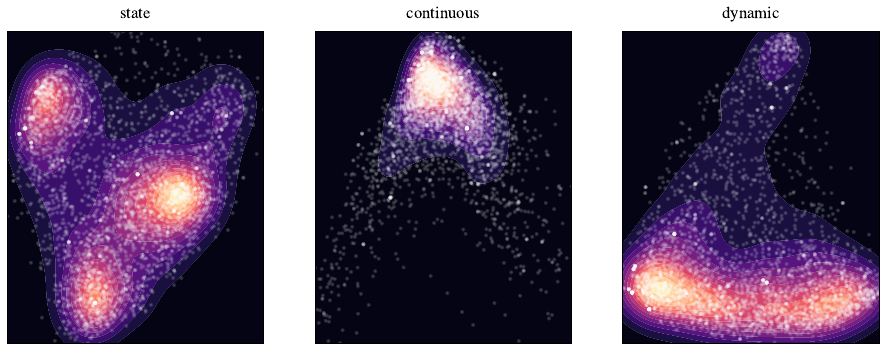}

    \textit{DistilBERT}

    \includegraphics[width=0.72\textwidth]{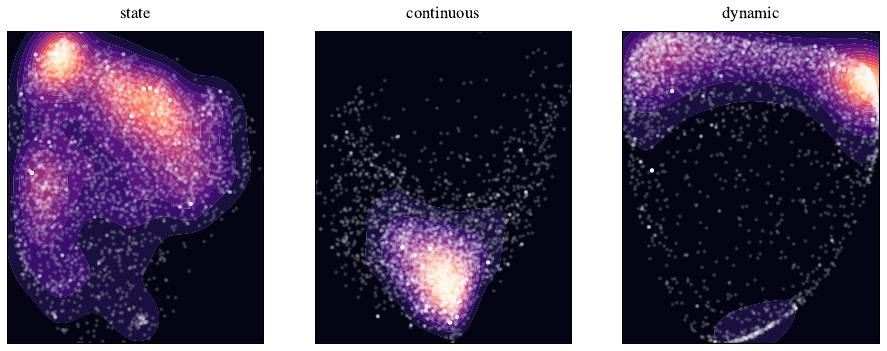}

    \textit{MiniLM}

    \includegraphics[width=0.72\textwidth]{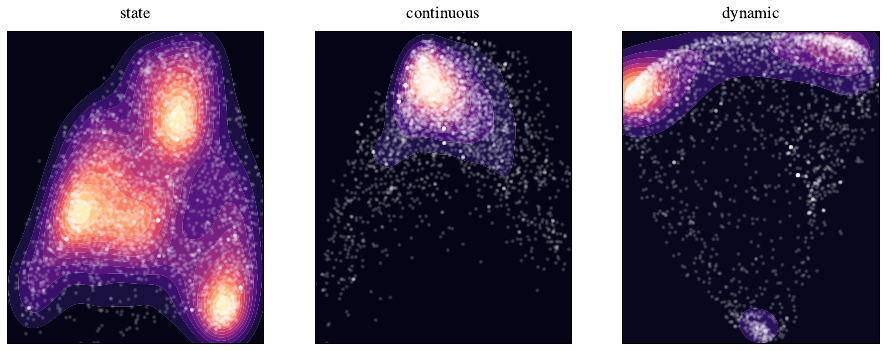}

    \textit{RoBERTa}

    \caption{\textbf{Latent density surfaces for IEMOCAP.}
    PCA-2D density visualizations of State, Continuous, and Dynamic representations across four encoder backbones.}
    \label{fig:manifold_iemocap}
\end{figure*}

IEMOCAP shows a similarly multimodal organization (Fig.~\ref{fig:manifold_iemocap}). State representations frequently contain several distinct density modes, Continuous representations are generally more compact and localized, and Dynamic representations again tend toward elongated or curved structures. Although the precise modes and orientations differ across encoders, the relative organization of the three objectives is recurrent.

Across datasets, the density surfaces therefore reveal a recurring qualitative organization rather than a single universal geometry. Continuous representations tend to be more localized, State representations tend to be broader or more multimodal, and Dynamic representations more often exhibit elongated, curved, or spatially separated structures. The strength of these patterns varies by dataset: Dynamic extensions are particularly visible in DailyDialog and MELD, while GoEmotions and IEMOCAP show stronger multimodality and EmoBank exhibits smoother but still distinct objective-dependent structure. Across backbones, orientations and local density patterns vary, but the broader objective-level organization is repeatedly preserved. These visualizations therefore provide qualitative evidence complementary to the quantitative analyses of intrinsic dimensionality \rev{and local linearity}.

\end{document}

%% file: math_commands.tex
\usepackage{amsmath,amsfonts,bm}

\def\eqref#1{equation~\ref{#1}}
\def\1{\bm{1}}

\DeclareMathAlphabet{\mathsfit}{\encodingdefault}{\sfdefault}{m}{sl}
\SetMathAlphabet{\mathsfit}{bold}{\encodingdefault}{\sfdefault}{bx}{n}